\documentclass[10pt,twocolumn,letterpaper]{article}
\usepackage[T1]{fontenc}
\usepackage{times,microtype,graphicx,booktabs}
\usepackage{amsmath,amssymb,array}
\usepackage{xcolor,placeins}
\usepackage[authoryear,round]{natbib}
\usepackage[letterpaper,textwidth=6.75in,textheight=9in,columnsep=.25in]{geometry}
\usepackage[hidelinks]{hyperref}
\usepackage{url}
\makeatletter
\g@addto@macro\UrlBreaks{\do\0\do\1\do\2\do\3\do\4\do\5\do\6\do\7\do\8\do\9}
\makeatother
\definecolor{PStrong}{HTML}{80ACD5}
\definecolor{PMiddle}{HTML}{B6D4ED}
\definecolor{PLight}{HTML}{E4EFF8}
\newcommand{\pscore}[2]{{\setlength{\fboxsep}{0.65pt}\colorbox{#1}{#2}}}
\newcommand{\pbandlegend}{Holm-adjusted $p$: \pscore{PStrong}{$p<0.01$}, \pscore{PMiddle}{$0.01\leq p<0.05$}, \pscore{PLight}{$0.05\leq p<0.10$}.}

\title{When Can Pseudo Anomalies Replace Real Ones? The AnomSwap Benchmark for Visual Anomaly Detection and Localization}
\author{Baizhi Wang\textsuperscript{1,2}
\and Rui Yan\textsuperscript{1,2,3,4,*}
\and Shaohua Kevin Zhou\textsuperscript{1,2,3,4,5}\thanks{Corresponding authors: Rui Yan and Shaohua Kevin Zhou.\newline
\textsuperscript{1}School of Biomedical Engineering, Division of Life Sciences and Medicine, University of Science and Technology of China (USTC), Hefei, Anhui, China\newline
\textsuperscript{2}Center for Medical Imaging, Robotics, Analytic Computing and Learning (MIRACLE), Suzhou Institute for Advanced Research, USTC, Suzhou, Jiangsu, China\newline
\textsuperscript{3}Jiangsu Key Laboratory of Multimodal Digital Twin Technology, Suzhou, Jiangsu, China\newline
\textsuperscript{4}Biomedical Basic Research Center (BBRC) of Jiangsu, Suzhou, Jiangsu, China\newline
\textsuperscript{5}State Key Laboratory of Precision and Intelligent Chemistry, Hefei, Anhui, China}}
\date{}
\hypersetup{pdftitle={When Can Pseudo Anomalies Replace Real Ones? The AnomSwap Benchmark for Visual Anomaly Detection and Localization},pdfauthor={Baizhi Wang, Rui Yan, Shaohua Kevin Zhou}}
\begin{document}
\maketitle
\begin{abstract}
Real defects and lesions are costly to collect, and the value of using them to train a detector depends on the task it must perform. AnomSwap tests when pseudo anomalies can replace real anomalous examples at a fixed budget, using the same real images to evaluate every condition. Across industrial inspection, CT and endoscopy, many few-shot and multi-sample comparisons show no significant difference in either image-level detection or pixel-level localization. On some datasets, however, replacing real anomalies significantly reduces localization accuracy even when image-level detection shows no significant change. To examine why models respond differently, we also vary the examples used to train a localization head while holding its normal features fixed, and independently vary the references supplied to frozen detectors. With the normal features fixed, real anomalous examples can still improve localization over training with pseudo anomalies. In the frozen detectors tested, real test-image rankings are more sensitive to a change of normal reference than to a change of anomalous reference.

\end{abstract}

\section{Introduction}
\label{sec:introduction}

A production line can supply thousands of images of acceptable parts before a particular defect appears. A hospital can archive scans and endoscopy videos at scale, while a lesion outline still takes specialist time to obtain \citep{mvtec,lidc,polypgen}. In both settings, it is possible to mark a region of a normal image, edit its appearance and produce a positive training example with a known mask. The practical question is what is lost when that constructed example takes the place of a real one. A production engineer may need to flag a defective part. An inspector tracing the defect on its surface needs an accurate location as well. The same replacement can serve those purposes differently.

The answer also depends on how a model uses an anomalous example. A detector that scores departures from normal features can draw much of its information from normal training images or a normal reference \citep{patchcore,bgad}. A detector that fits scoring heads to anomalous examples has a more direct route for their appearance to influence its predictions \citep{dra}. Segmentation adds a further distinction. A positive training image supplies both visual content and a spatial label. If a synthetic defect yields the same test score as a real one, that observation alone tells us little about which of these signals the model used.

Existing benchmarks establish how detectors compare under different supervision budgets \citep{imiad} and how the choice, proportion and combination of synthetic anomalies affect downstream performance \citep{asbench}. Substitution introduces a different experimental requirement. Each detector needs its own real-anomaly baseline at the same positive-example budget. Comparing two synthetic appearances also requires controlling where the edit is placed and which normal image receives it. Otherwise, a performance change attributed to texture may come from its position, area or background.

\begin{figure*}[!t]
    \centering
    \includegraphics[width=\textwidth]{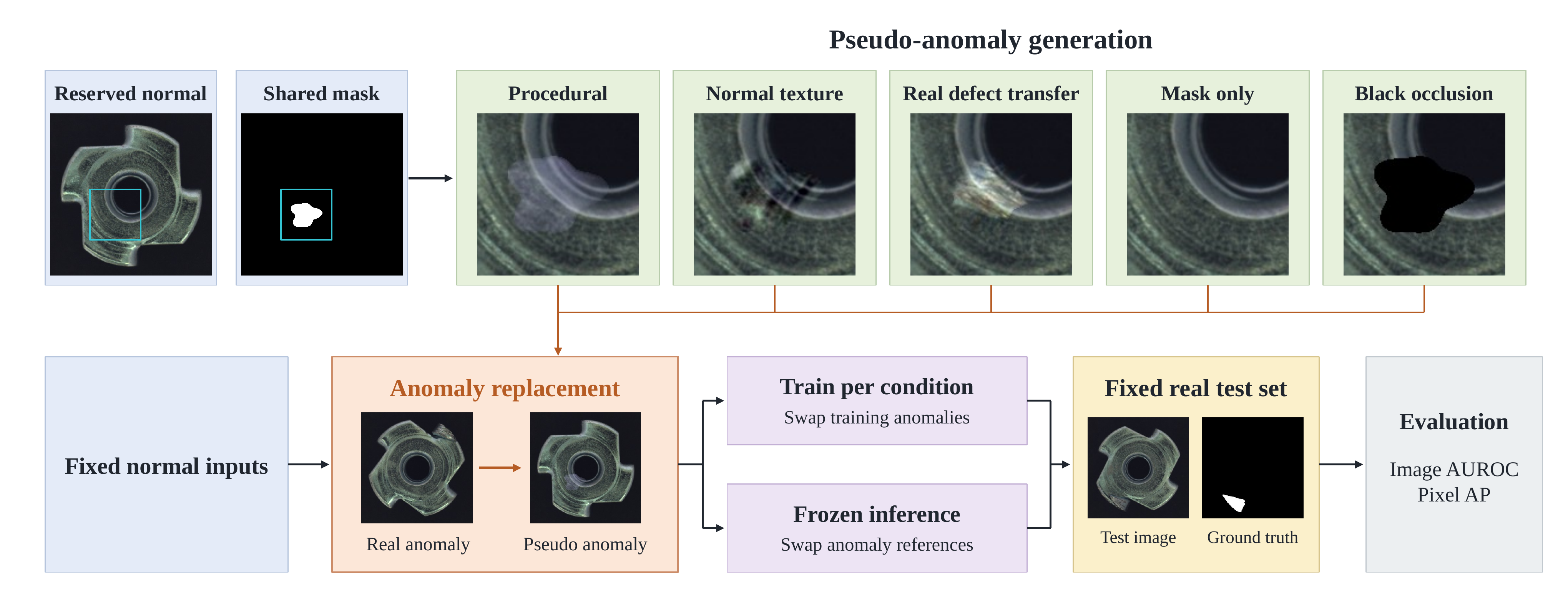}
    \caption{AnomSwap replacement protocol. All five pseudo-anomaly conditions use the same held-out normal image and the same generated mask. For supervised models, we replace the anomalous examples before training. The frozen comparison changes the abnormal reference at inference. All conditions are evaluated on the same real test images and ground-truth masks within a target.}
    \label{fig:workflow}
\end{figure*}

We introduce \emph{AnomSwap} to estimate the value of real anomalous examples to a particular detector (Figure~\ref{fig:workflow}). A matched real-anomaly baseline lets us determine whether substitution changes image screening, pixel localization, or both. We study industrial inspection, CT and endoscopy because they provide real annotated regions for both measurements. Where detectors respond differently to replacement, we examine the part of the model that receives the example. Training can change the weights of a localization head. Changing a reference at inference leaves the weights fixed and lets us measure the influence of each reference on the same predictions.

\subsection*{Contributions}
\begin{enumerate}
    \item \textbf{AnomSwap tests when pseudo anomalies can replace real examples.} Across industrial and medical datasets, we compare each detector with its own real-anomaly baseline at the same sample budget and on the same real test images.
    \item \textbf{The value of real anomalies depends on the task and dataset.} Many few-shot and multi-sample comparisons show no significant difference on either task. On some datasets, replacement significantly reduces pixel AP even when image AUROC shows no significant change.
    \item \textbf{Sensitivity depends on how a detector uses anomalies.} With normal features fixed, training on real anomalies can improve localization over training on pseudo anomalies. In the frozen detectors tested, rankings depend more on the normal reference than on the anomalous reference.
\end{enumerate}

\section{Related Work}
\label{sec:related-work}

\subsection{Anomaly Synthesis and Downstream Evaluation}

MVTec AD and VisA provide real defects with pixel annotations for evaluating industrial inspection systems \citep{mvtec,visa}. LiTS, LIDC-IDRI and PolypGen provide corresponding lesion annotations for CT and colonoscopy \citep{lits,lidc,polypgen}. IM-IAD uses industrial data to evaluate detectors under different learning conditions \citep{imiad}. Studies of anomaly synthesis examine how the choice of generator, the proportion of synthetic examples and mixtures of generators affect downstream performance \citep{asbench}.

In medical imaging, Foreign Patch Interpolation blends a patch from another image to create both a visible change and a known region that a network can learn to locate \citep{fpi}. When two constructions also use different backgrounds, mask sizes or locations, a difference in localization accuracy can reflect any of these changes. A further question is how well either construction replaces the real positive examples available at the same training budget.

\subsection{Anomalous Examples in Training and Inference}

Detectors use positive examples in different ways. PatchCore scores deviations from a memory bank of normal patch features \citep{patchcore}. BGAD uses labeled anomalies to guide separation at a boundary estimated from normal features \citep{bgad}. DRA uses them to fit several anomaly-scoring heads \citep{dra}. A comparison under matched supervision can establish how much each detector gains from seeing a real defect.

Localization introduces a second distinction. FCDD produces a dense map of one-class scores \citep{fcdd}, and DeSTSeg and RealNet localize anomalies using differences between features \citep{destseg,realnet}. Segmentation networks learn from a target label for each pixel \citep{unet,deeplabv3plus,segformer,segnext}. Medical models also span mask-supervised segmentation \citep{ege_unet,ukan,simple_unet} and few-shot adaptation of pretrained features \citep{spatial_fad}. Two models can agree that an image is anomalous while highlighting different regions. An image-level score alone leaves open what real supervision contributes to localization.

An anomalous example can also enter the model after training. NAGL and IDEAL use both normal and anomalous target-domain references to score a query image \citep{nagl,ideal}. If two anomalous references give similar AUROC, the detector may still rank individual test images differently. The aggregate score also leaves open how much the ranking depends on the normal reference held in common.

AnomSwap compares detectors trained on real anomalies with those trained on an equal number of substitutes, evaluating both detection and localization on the same real test images. Within each set of five substitutes, the held-out normal image and mask are fixed to isolate the effect of appearance. We also vary the anomaly supervision for localization heads while keeping normal features fixed. In frozen detectors, we change the normal and anomalous references one at a time to measure how each affects the ranking of test images.

\section{The AnomSwap Benchmark}
\label{sec:benchmark}

The primary comparison is between two conditions for the same detector on the same dataset. One uses real anomalous examples and the other uses an equal number of substitutes. Each substitute is compared with the real baseline separately. Sharing a background and mask across the pseudo conditions provides an additional control for interpreting the role of appearance.

\subsection{Every Replacement Uses the Same Real Test Images}
\label{sec:paired-comparison}

Let $d$ denote a dataset, $m$ a method and its protocol, $s\in\{17,43,79\}$ a paired seed, $c$ an anomaly condition, and $k$ an evaluation metric. We express a test score $S_{dmsck}$ on the $0$--$100$ scale. For each pseudo-anomaly condition the paired effect, in percentage points (pp), is
\begin{equation}
\Delta_{dmck}=\frac{1}{3}\sum_{s\in\{17,43,79\}}
\left(S_{dmsck}-S_{dms,\mathrm{real},k}\right).
\label{eq:paired-delta}
\end{equation}
We report the signed effect, its magnitude $|\Delta_{dmck}|$, and the absolute scores. Descriptive aggregates use one value per method--dataset setting. Where indicated, we compare industrial and medical datasets using the same methods.

The industrial suite includes MVTec AD, BTAD, VisA, MPDD, MTD, Severstal, and KolektorSDD2 \citep{mvtec,btad,visa,mpdd,mtd,severstal,kolektor}. The medical suite comprises two-dimensional CT slices for liver tumors in LiTS and pulmonary nodules in LIDC-IDRI, and colonoscopy frames with polyp annotations in PolypGen \citep{lits,lidc,polypgen}. The fixed splits contain 9,440 test images, including 4,830 with real abnormalities. Table~\ref{tab:benchmark-data} gives the counts for the benchmark splits. KolektorSDD2 retains all 1,004 images of its official test split. Training and reference replacements share test images, labels, and masks within each dataset. We compare hashes of the standardized RGB images to check for duplicates between held-out normal images and the other splits. Medical splits also separate held-out normal images and test images from the corresponding training cases or video groups.

\begin{table}[t]
    \caption{AnomSwap split sizes. Training pairs contain one real anomaly and one reserved normal background. The same background supports all five pseudo-anomaly conditions.}
    \label{tab:benchmark-data}
    \centering
    \footnotesize
    \setlength{\tabcolsep}{3pt}
    \begin{tabular}{lrrrrr}
        \toprule
        Dataset & Classes & \shortstack[r]{Train\\normal} & Pairs & \shortstack[r]{Test\\normal} & \shortstack[r]{Test\\abnormal} \\
        \midrule
        MVTec AD & 15 & 240 & 291 & 467 & 922 \\
        BTAD & 3 & 48 & 55 & 451 & 224 \\
        VisA & 12 & 192 & 240 & 962 & 924 \\
        MPDD & 6 & 96 & 102 & 176 & 180 \\
        MTD & 1 & 16 & 20 & 50 & 368 \\
        Severstal & 1 & 512 & 256 & 1,100 & 1,100 \\
        KolektorSDD2 & 1 & 64 & 64 & 894 & 110 \\
        \midrule
        LiTS & 1 & 72 & 48 & 306 & 175 \\
        LIDC-IDRI & 1 & 53 & 38 & 44 & 658 \\
        PolypGen & 1 & 26 & 39 & 160 & 169 \\
        \midrule
        Total & 42 & 1,319 & 1,153 & 4,610 & 4,830 \\
        \bottomrule
    \end{tabular}
\end{table}

\subsection{Five Appearance Conditions Share a Normal Image and a Mask}
\label{sec:appearance-conditions}

Figure~\ref{fig:workflow} summarizes the construction. The real condition uses a development anomaly and its annotation. Each pseudo-anomaly condition uses the paired reserved normal image and a generated mask whose area and bounding-box aspect ratio are guided by the real training mask. We place the mask within the foreground region allowed for each image. On the canonical grid, 1,119 of the 1,153 pairs have exactly equal areas and 30 differ in area by more than 10\%. The five pseudo-anomaly conditions change the information within the shared mask as follows.
\begin{enumerate}
    \item \emph{Procedural synthesis} applies a local texture or intensity perturbation.
    \item \emph{Normal texture transfer} inserts content from another reserved normal image.
    \item \emph{Real appearance transfer} inserts content from the paired real training anomaly. This condition uses real defect pixels.
    \item \emph{Mask only} leaves the normal image unchanged and assigns it a positive label. Models trained with pixel annotations also receive the mask.
    \item \emph{Black occlusion} sets the pixels within the mask to zero.
\end{enumerate}
In the four conditions that use only normal images, real training annotations still guide mask size and shape. A comparison with the real baseline estimates the effect of replacing the entire positive example, including its original background. A comparison between two pseudo conditions holds the background, mask and all pixels outside the mask fixed. For example, comparing real appearance transfer with normal texture transfer tests the value of the source pixels given the same geometry. Comparing a visible edit with mask only tests what the edit adds to the label and, where used, its location. Reserved backgrounds appear as positive examples only in the pseudo conditions and are held out of the normal training set and test set.

\subsection{Anomalous Examples Are Replaced During Training or Reference-Based Inference}
\label{sec:benchmark-regimes}

\textit{Few-shot and multi-sample training.} Few-shot training uses four anomalous examples per category or clinical task. Multi-sample training uses all selected positive training examples. Within a method, dataset, and seed, the normal examples, positive count, initialization rule, and optimization budget are common across the six conditions. The benchmark contains 92 few-shot and 56 multi-sample settings, producing 2,664 condition-specific runs across the three seeds. The former include nine common detectors plus Spatial-FAD on LiTS and PolypGen. The latter include five common segmentation models plus EGE-UNet and SimpleUNet on the medical datasets. Where necessary, we adapt the implementation so that the same replacement protocol can be applied to each method. The fitted implementations use controlled budgets and, for several methods, compact adaptations of the published architecture or objective. Section~\ref{sec:supp-reproduction} identifies these changes. Within-method comparisons use the same implementation in both arms. Differences between regimes also reflect different model families and supervision formats.

\textit{Frozen reference replacement.} IDEAL is evaluated on all ten targets and NAGL on the seven industrial targets \citep{ideal,nagl}. For each category and reference seed, both keep one normal reference fixed and use one annotated anomaly reference from the selected condition. A seventh condition uses the normal reference alone. In shared industrial experiments, the models receive matched support images and masks. VisA supplies the source domain for the MVTec AD target. MVTec AD supplies the source domain for the other targets. IDEAL uses author-released checkpoints and NAGL uses checkpoints trained on the corresponding source domain. The seven reference conditions yield 357 frozen runs. For the crossed-reference analysis we additionally evaluate all six off-diagonal combinations of the existing normal and real anomalous reference images on each of the 17 method--target pairs.

\textit{Normal-only training.} PatchCore provides an independent baseline trained only on normal images \citep{patchcore}. DeSTSeg and RealNet provide matched normal branches for comparing against their anomaly-supervised variants \citep{destseg,realnet}. These three normal-only settings contribute 90 runs. We present these controls and the frozen normal-reference condition separately from the six supervised anomaly conditions.

\subsection{Paired Tests Measure Changes in Screening and Localization}
\label{sec:benchmark-inference}

We evaluate image-level detection using the area under the receiver operating characteristic curve (AUROC) and pixel-level localization using average precision (AP). Image AUROC measures how well the model ranks anomalous images above normal images. Pixel AP summarizes the precision--recall curve for annotated foreground pixels and depends on foreground prevalence \citep{saito}. We also report area under the per-region overlap curve (AU-PRO) over false-positive rates from 0 to 0.30. Pixel metrics are computed on a $128\times128$ grid using 1,024-bin score histograms. The four multi-category industrial datasets use category macro-averaging. DRA localization scores come from Grad-CAM and are marked in method-level results. Aggregate pixel AP for direct anomaly-score maps excludes those scores.

Primary real-to-pseudo comparisons use 5,000 paired bootstrap draws, using the same sampled test blocks and seed indices for both conditions in each replicate. Test blocks are categories for MVTec AD, BTAD, VisA, and MPDD, and images for MTD, Severstal, and KolektorSDD2. The medical blocks follow patient or video groups. We report percentile 95\% confidence intervals and centered two-sided bootstrap tests for the paired differences.

For supervised comparisons, we apply Holm correction within each training protocol, method and metric. Procedural synthesis forms one family over the available datasets. The four other replacements form a joint family across replacements and datasets. For frozen comparisons, the correction covers all 21 unordered condition pairs within a method, target and metric. A change is significant if the adjusted two-sided $p\leq0.05$. We use the sign of the pseudo-minus-real score difference to distinguish increases from decreases. NS denotes $p>0.05$. We report confidence intervals to describe effect sizes and uncertainty. A non-significant comparison records that the paired test found no significant difference. Judging whether a replacement gives useful performance also requires its absolute score on the target task.

The crossed-reference test holds all nine reference-image pairs fixed and resamples the shared test blocks. Holm correction covers all 17 method--target comparisons of the difference in rank agreement (Section~\ref{sec:supp-rank}).

We visualize the same real test image under every applicable condition. Each figure shows the original test image, its binary ground-truth mask and the heatmap overlays. For each method and target, a shared 1st-to-99th percentile scale is estimated from the compared conditions, all three seeds, and the archived test maps. Clipping to $[0,1]$ applies only to the displayed heatmaps. For single-image localization diagnostics we use pixel AP on unscaled scores and overlap between the ground truth and the top $K$ pixels, with $K$ equal to the annotated area. Tied scores at the cutoff contribute their expected overlap. This annotation-dependent diagnostic complements the full-test metrics.
\section{Results and Discussion}
\label{sec:results}

\subsection{Many Replacements Show No Significant Difference from Real-Anomaly Training}
\label{sec:overall-comparison}

For each detector, we first compare training on real anomalies with training on the same number of substitutes. Across the ten datasets, 216 of 410 four-shot comparisons and 215 of 280 multi-sample comparisons show no statistically significant difference on either image AUROC or pixel AP. These counts pair both tests for the same detector, dataset and replacement and include only detectors with direct localization maps. The higher frequency in the multi-sample group describes the models at their tested budgets. Architecture and supervision also differ across the two groups.

Considered separately, image AUROC shows no significant difference in 292 of 460 four-shot and 241 of 280 multi-sample comparisons. Pixel AP shows no significant difference in 281 of 410 and 218 of 280 comparisons, respectively. DRA contributes to the image totals. Its localization maps are obtained with Grad-CAM, so its pixel scores appear in the individual dataset tables and are excluded from direct-map totals.

Tables~\ref{tab:mvtec}, \ref{tab:visa}, \ref{tab:ksdd2}, \ref{tab:ct} and~\ref{tab:endoscopy} report results for each method, dataset and replacement. Each cell shows image AUROC followed by pixel AP. Blue shading distinguishes three ranges of Holm-adjusted $p$-values, from darkest below 0.01 to lightest from 0.05 to below 0.10. Scores with $p\geq0.10$ and real-anomaly baselines are unshaded. Arrows denote statistically significant increases or decreases. Boldface marks the highest score within the method and metric. Dagger, double dagger and superscript M denote Grad-CAM, a controlled adaptation and a method designed for medical images, respectively. The other five targets use the same notation in the supplement.

\begin{table*}[!tp]
\centering
\caption{MVTec AD. Mean image AUROC / pixel AP (\%) over three seeds. The test split contains 1,389 images, including 922 real anomalous images. \pbandlegend{} Arrows mark significant changes ($p\leq0.05$).}
\label{tab:mvtec}
\scriptsize
\renewcommand{\arraystretch}{1.13}
\setlength{\tabcolsep}{3pt}
\begin{tabular*}{\textwidth}{@{\extracolsep{\fill}}lrllcccccc@{}}
\toprule
Method & Year & Venue & Setup & Real & Procedural & \shortstack{Normal\\texture} & \shortstack{Real appearance\\transfer} & \shortstack{Mask\\only} & \shortstack{Black\\occlusion} \\
\midrule
U-Net & 2015 & MICCAI & Multi-sample & \textbf{60.07}\,/\, 11.20 & 52.98\,/\, 8.69 & 56.69\,/\, 8.51 & 57.14\,/\, \textbf{11.35} & 54.82\,/\, 5.19 & 48.16\,/\, 4.93 \\
DeepLabv3+ & 2018 & ECCV & Multi-sample & 56.69\,/\, \textbf{12.72} & 51.79\,/\, 9.25 & \textbf{56.96}\,/\, 9.88 & 56.30\,/\, 11.47 & 51.04\,/\, 7.26 & 47.18\,/\, 4.90 \\
DevNet & 2019 & KDD & Few-shot & \textbf{74.82}\,/\, \textbf{17.70} & 70.95\,/\, 13.21 & 70.24\,/\, 13.17 & 72.94\,/\, 14.90 & \pscore{PStrong}{59.96}\textsuperscript{$\downarrow$}\,/\, \pscore{PLight}{10.32} & 66.35\,/\, 13.17 \\
FCDD & 2021 & ICLR & Few-shot & \textbf{84.76}\,/\, \textbf{51.72} & \pscore{PLight}{74.60}\,/\, \pscore{PStrong}{31.11}\textsuperscript{$\downarrow$} & \pscore{PMiddle}{71.32}\textsuperscript{$\downarrow$}\,/\, \pscore{PStrong}{24.34}\textsuperscript{$\downarrow$} & 78.22\,/\, \pscore{PLight}{39.28} & \pscore{PStrong}{50.13}\textsuperscript{$\downarrow$}\,/\, \pscore{PStrong}{6.06}\textsuperscript{$\downarrow$} & 79.60\,/\, \pscore{PMiddle}{33.23}\textsuperscript{$\downarrow$} \\
SegFormer-B0 & 2021 & NeurIPS & Multi-sample & 44.92\,/\, \textbf{9.66} & 49.24\,/\, 6.93 & 51.41\,/\, 6.66 & 47.98\,/\, 6.85 & 47.73\,/\, 6.95 & \textbf{55.88}\,/\, 6.18 \\
DRA\textsuperscript{\textdagger} & 2022 & CVPR & Few-shot & \textbf{79.62}\,/\, \textbf{16.18} & 74.46\,/\, \pscore{PMiddle}{10.95}\textsuperscript{$\downarrow$} & 72.23\,/\, \pscore{PStrong}{10.36}\textsuperscript{$\downarrow$} & 74.55\,/\, \pscore{PLight}{12.28} & \pscore{PStrong}{54.64}\textsuperscript{$\downarrow$}\,/\, \pscore{PStrong}{5.98}\textsuperscript{$\downarrow$} & 76.04\,/\, 7.79 \\
SegNeXt-T & 2022 & NeurIPS & Multi-sample & 50.53\,/\, \textbf{12.21} & 54.41\,/\, \pscore{PMiddle}{7.71}\textsuperscript{$\downarrow$} & 52.87\,/\, 8.42 & 49.89\,/\, 9.45 & 48.07\,/\, \pscore{PMiddle}{5.68}\textsuperscript{$\downarrow$} & \textbf{60.01}\,/\, 9.78 \\
BGAD & 2023 & CVPR & Few-shot & 68.36\,/\, \textbf{24.71} & \textbf{68.62}\,/\, \pscore{PStrong}{22.28}\textsuperscript{$\downarrow$} & 67.40\,/\, \pscore{PStrong}{21.76}\textsuperscript{$\downarrow$} & 68.15\,/\, 22.71 & 67.40\,/\, \pscore{PStrong}{21.07}\textsuperscript{$\downarrow$} & 67.99\,/\, \pscore{PLight}{21.22} \\
DeSTSeg\textsuperscript{\textdaggerdbl} & 2023 & CVPR & Few-shot & \textbf{73.80}\,/\, \textbf{36.31} & \pscore{PMiddle}{67.02}\textsuperscript{$\downarrow$}\,/\, \pscore{PMiddle}{22.07}\textsuperscript{$\downarrow$} & 68.11\,/\, \pscore{PMiddle}{24.22}\textsuperscript{$\downarrow$} & 72.42\,/\, 29.47 & \pscore{PStrong}{38.35}\textsuperscript{$\downarrow$}\,/\, \pscore{PStrong}{4.20}\textsuperscript{$\downarrow$} & 66.36\,/\, \pscore{PMiddle}{12.53}\textsuperscript{$\downarrow$} \\
AHL\textsuperscript{\textdaggerdbl} & 2024 & CVPR & Few-shot & \textbf{79.51}\,/\, \textbf{21.08} & 75.38\,/\, \pscore{PLight}{13.56} & 74.61\,/\, 13.66 & 75.05\,/\, 17.84 & \pscore{PStrong}{63.55}\textsuperscript{$\downarrow$}\,/\, \pscore{PStrong}{8.90}\textsuperscript{$\downarrow$} & 75.43\,/\, 16.03 \\
RealNet\textsuperscript{\textdaggerdbl} & 2024 & CVPR & Few-shot & \textbf{77.41}\,/\, \textbf{32.66} & \pscore{PStrong}{68.21}\textsuperscript{$\downarrow$}\,/\, \pscore{PStrong}{17.74}\textsuperscript{$\downarrow$} & 71.10\,/\, \pscore{PStrong}{19.39}\textsuperscript{$\downarrow$} & 73.53\,/\, 25.43 & \pscore{PStrong}{43.14}\textsuperscript{$\downarrow$}\,/\, \pscore{PStrong}{5.17}\textsuperscript{$\downarrow$} & \pscore{PStrong}{59.19}\textsuperscript{$\downarrow$}\,/\, \pscore{PStrong}{9.72}\textsuperscript{$\downarrow$} \\
DPDL\textsuperscript{\textdaggerdbl} & 2025 & CVPR & Few-shot & 78.71\,/\, \textbf{28.22} & 74.30\,/\, \pscore{PLight}{17.10} & 72.87\,/\, 18.64 & 76.28\,/\, 23.11 & \pscore{PStrong}{57.58}\textsuperscript{$\downarrow$}\,/\, \pscore{PStrong}{5.49}\textsuperscript{$\downarrow$} & \textbf{79.73}\,/\, 16.49 \\
NAGL & 2025 & NeurIPS & Frozen & 94.58\,/\, \textbf{60.31} & 94.40\,/\, 59.74 & 94.59\,/\, 59.79 & \textbf{94.64}\,/\, 59.88 & 94.56\,/\, 59.95 & 94.41\,/\, 60.05 \\
U-KAN & 2025 & AAAI & Multi-sample & 53.28\,/\, 15.31 & 53.96\,/\, 10.14 & 57.41\,/\, 12.33 & \textbf{61.36}\,/\, \textbf{15.74} & 46.91\,/\, \pscore{PLight}{6.43} & 59.21\,/\, 8.20 \\
ArcAD & 2026 & ECCV & Few-shot & \textbf{90.02}\,/\, \textbf{43.46} & \pscore{PStrong}{84.48}\textsuperscript{$\downarrow$}\,/\, \pscore{PStrong}{31.44}\textsuperscript{$\downarrow$} & \pscore{PStrong}{83.72}\textsuperscript{$\downarrow$}\,/\, \pscore{PStrong}{28.12}\textsuperscript{$\downarrow$} & \pscore{PMiddle}{85.18}\textsuperscript{$\downarrow$}\,/\, \pscore{PStrong}{33.96}\textsuperscript{$\downarrow$} & \pscore{PStrong}{66.17}\textsuperscript{$\downarrow$}\,/\, \pscore{PStrong}{14.35}\textsuperscript{$\downarrow$} & 86.05\,/\, \pscore{PLight}{32.63} \\
IDEAL & 2026 & NeurIPS & Frozen & 95.45\,/\, 57.76 & 95.47\,/\, \textbf{58.06} & 95.54\,/\, 57.59 & 95.50\,/\, 57.68 & \textbf{95.61}\,/\, 57.84 & 95.22\,/\, 58.01 \\
\bottomrule
\end{tabular*}
\end{table*}
\begin{table*}[!tp]
\centering
\caption{VisA. Mean image AUROC / pixel AP (\%) over three seeds. The test split contains 1,886 images, including 924 real anomalous images. \pbandlegend{} Arrows mark significant changes ($p\leq0.05$).}
\label{tab:visa}
\scriptsize
\renewcommand{\arraystretch}{1.13}
\setlength{\tabcolsep}{3pt}
\begin{tabular*}{\textwidth}{@{\extracolsep{\fill}}lrllcccccc@{}}
\toprule
Method & Year & Venue & Setup & Real & Procedural & \shortstack{Normal\\texture} & \shortstack{Real appearance\\transfer} & \shortstack{Mask\\only} & \shortstack{Black\\occlusion} \\
\midrule
U-Net & 2015 & MICCAI & Multi-sample & 46.26\,/\, 4.04 & 52.25\,/\, 2.91 & 53.63\,/\, 3.77 & \textbf{55.48}\,/\, \textbf{5.18} & 54.92\,/\, 3.09 & 52.93\,/\, 1.99 \\
DeepLabv3+ & 2018 & ECCV & Multi-sample & 52.99\,/\, \textbf{4.51} & 50.52\,/\, 3.01 & 51.73\,/\, 3.11 & \textbf{53.68}\,/\, 3.78 & 51.77\,/\, 2.95 & 53.22\,/\, 1.25 \\
DevNet & 2019 & KDD & Few-shot & \textbf{75.14}\,/\, 7.21 & \pscore{PMiddle}{58.19}\textsuperscript{$\downarrow$}\,/\, 5.54 & \pscore{PMiddle}{60.93}\textsuperscript{$\downarrow$}\,/\, 5.53 & 61.71\,/\, 4.94 & \pscore{PStrong}{57.14}\textsuperscript{$\downarrow$}\,/\, \textbf{8.90} & 61.82\,/\, 4.48 \\
FCDD & 2021 & ICLR & Few-shot & \textbf{81.07}\,/\, \textbf{20.70} & \pscore{PLight}{65.37}\,/\, \pscore{PMiddle}{11.37}\textsuperscript{$\downarrow$} & \pscore{PMiddle}{57.58}\textsuperscript{$\downarrow$}\,/\, \pscore{PMiddle}{7.59}\textsuperscript{$\downarrow$} & 69.27\,/\, 13.67 & \pscore{PStrong}{44.05}\textsuperscript{$\downarrow$}\,/\, \pscore{PMiddle}{2.87}\textsuperscript{$\downarrow$} & 75.69\,/\, 13.54 \\
SegFormer-B0 & 2021 & NeurIPS & Multi-sample & 49.61\,/\, \textbf{6.34} & 50.83\,/\, 3.56 & \textbf{55.80}\,/\, 3.24 & 55.59\,/\, 3.65 & 53.62\,/\, 3.28 & 52.85\,/\, 1.27 \\
DRA\textsuperscript{\textdagger} & 2022 & CVPR & Few-shot & \textbf{79.99}\,/\, \textbf{7.05} & \pscore{PStrong}{55.72}\textsuperscript{$\downarrow$}\,/\, 2.66 & \pscore{PStrong}{55.86}\textsuperscript{$\downarrow$}\,/\, 1.70 & \pscore{PMiddle}{58.39}\textsuperscript{$\downarrow$}\,/\, 2.77 & \pscore{PStrong}{49.55}\textsuperscript{$\downarrow$}\,/\, 1.73 & \pscore{PMiddle}{60.20}\textsuperscript{$\downarrow$}\,/\, 3.46 \\
SegNeXt-T & 2022 & NeurIPS & Multi-sample & 48.59\,/\, \textbf{9.32} & 49.18\,/\, 3.77 & 53.39\,/\, 3.79 & 53.77\,/\, 4.46 & 50.12\,/\, 3.81 & \textbf{58.25}\,/\, 1.79 \\
BGAD & 2023 & CVPR & Few-shot & \textbf{69.20}\,/\, \textbf{14.81} & 68.46\,/\, \pscore{PStrong}{13.04}\textsuperscript{$\downarrow$} & 67.34\,/\, \pscore{PStrong}{12.32}\textsuperscript{$\downarrow$} & 68.69\,/\, \pscore{PStrong}{13.23}\textsuperscript{$\downarrow$} & 66.38\,/\, \pscore{PStrong}{11.83}\textsuperscript{$\downarrow$} & 65.02\,/\, 12.29 \\
DeSTSeg\textsuperscript{\textdaggerdbl} & 2023 & CVPR & Few-shot & \textbf{60.44}\,/\, \textbf{15.98} & \pscore{PMiddle}{48.71}\textsuperscript{$\downarrow$}\,/\, 4.81 & 52.51\,/\, 6.16 & 55.22\,/\, 9.10 & \pscore{PMiddle}{39.03}\textsuperscript{$\downarrow$}\,/\, 1.72 & 57.55\,/\, 7.06 \\
AHL\textsuperscript{\textdaggerdbl} & 2024 & CVPR & Few-shot & \textbf{78.25}\,/\, \textbf{13.39} & \pscore{PStrong}{60.93}\textsuperscript{$\downarrow$}\,/\, 6.83 & \pscore{PStrong}{60.12}\textsuperscript{$\downarrow$}\,/\, 5.63 & \pscore{PMiddle}{61.98}\textsuperscript{$\downarrow$}\,/\, 6.01 & \pscore{PMiddle}{57.35}\textsuperscript{$\downarrow$}\,/\, 5.60 & \pscore{PStrong}{64.41}\textsuperscript{$\downarrow$}\,/\, 5.46 \\
RealNet\textsuperscript{\textdaggerdbl} & 2024 & CVPR & Few-shot & \textbf{66.29}\,/\, \textbf{13.10} & \pscore{PLight}{51.62}\,/\, \pscore{PLight}{4.26} & 55.90\,/\, 3.79 & 54.23\,/\, 7.31 & \pscore{PMiddle}{41.88}\textsuperscript{$\downarrow$}\,/\, 1.54 & 58.92\,/\, 2.93 \\
DPDL\textsuperscript{\textdaggerdbl} & 2025 & CVPR & Few-shot & \textbf{81.72}\,/\, \textbf{9.88} & \pscore{PStrong}{57.31}\textsuperscript{$\downarrow$}\,/\, 4.60 & \pscore{PStrong}{55.26}\textsuperscript{$\downarrow$}\,/\, 3.04 & \pscore{PStrong}{58.79}\textsuperscript{$\downarrow$}\,/\, 7.23 & \pscore{PStrong}{51.86}\textsuperscript{$\downarrow$}\,/\, 1.41 & \pscore{PStrong}{66.94}\textsuperscript{$\downarrow$}\,/\, 5.88 \\
NAGL & 2025 & NeurIPS & Frozen & 88.97\,/\, 40.72 & 88.66\,/\, 40.55 & 88.58\,/\, 40.83 & \textbf{88.97}\,/\, 40.79 & 88.57\,/\, 40.78 & 88.50\,/\, \textbf{41.19} \\
U-KAN & 2025 & AAAI & Multi-sample & 48.14\,/\, \textbf{5.70} & 47.97\,/\, 3.04 & \textbf{56.13}\,/\, 3.71 & 54.71\,/\, 5.36 & 53.00\,/\, 2.36 & 55.05\,/\, 1.88 \\
ArcAD & 2026 & ECCV & Few-shot & \textbf{82.44}\,/\, \textbf{22.79} & \pscore{PStrong}{65.32}\textsuperscript{$\downarrow$}\,/\, \pscore{PStrong}{12.12}\textsuperscript{$\downarrow$} & \pscore{PStrong}{61.97}\textsuperscript{$\downarrow$}\,/\, \pscore{PStrong}{8.05}\textsuperscript{$\downarrow$} & \pscore{PStrong}{67.66}\textsuperscript{$\downarrow$}\,/\, \pscore{PStrong}{11.85}\textsuperscript{$\downarrow$} & \pscore{PStrong}{56.91}\textsuperscript{$\downarrow$}\,/\, \pscore{PStrong}{5.49}\textsuperscript{$\downarrow$} & \pscore{PMiddle}{71.51}\textsuperscript{$\downarrow$}\,/\, 14.59 \\
IDEAL & 2026 & NeurIPS & Frozen & 88.78\,/\, \textbf{38.28} & \textbf{89.00}\,/\, 37.33 & 88.39\,/\, 37.30 & 88.45\,/\, 37.35 & 88.47\,/\, 37.19 & 88.22\,/\, 36.70 \\
\bottomrule
\end{tabular*}
\end{table*}

\begin{figure*}[!tp]
    \centering
    \includegraphics[width=.84\textwidth]{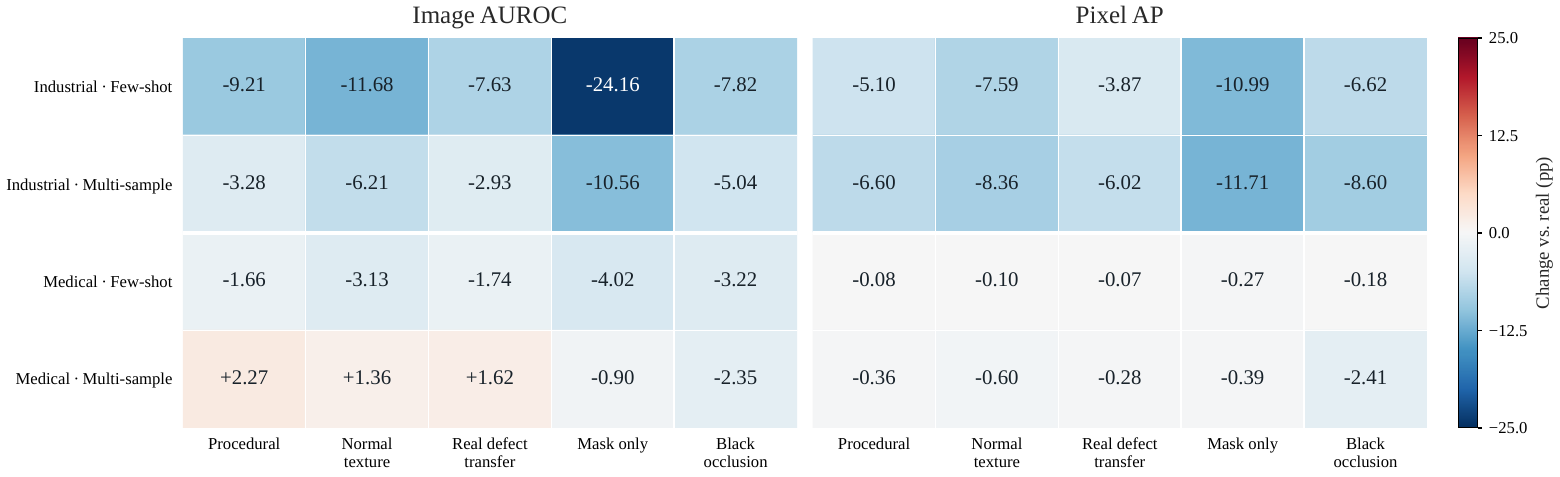}
    \caption{Median signed changes from real-anomaly supervision for methods evaluated on both industrial and medical datasets, in percentage points. Image AUROC and pixel AP share a color scale. The industrial few-shot panels contain 63 image AUROC and 56 direct-map pixel AP settings. The medical panels contain 27 and 24. The multi-sample panels contain 35 industrial and 15 medical settings per metric.}
    \label{fig:effects}
\end{figure*}

Figure~\ref{fig:effects} reports the signed changes for detectors shared across the industrial and medical domains. Across all trained settings with direct maps, transferring real defect pixels to held-out normal images yields median paired pixel AP changes of $-2.15$~pp in four-shot training and $-2.00$~pp in multi-sample training. For procedural edits, which require no real defect pixels, the corresponding changes are $-2.40$ and $-2.88$~pp. Each value measures the effect of replacing the complete positive example, including its background.

\begin{table*}[!tp]
\centering
\caption{KolektorSDD2. Mean image AUROC / pixel AP (\%) over three seeds. The test split contains 1,004 images, including 110 real anomalous images. \pbandlegend{} Arrows mark significant changes ($p\leq0.05$).}
\label{tab:ksdd2}
\scriptsize
\renewcommand{\arraystretch}{1.13}
\setlength{\tabcolsep}{3pt}
\begin{tabular*}{\textwidth}{@{\extracolsep{\fill}}lrllcccccc@{}}
\toprule
Method & Year & Venue & Setup & Real & Procedural & \shortstack{Normal\\texture} & \shortstack{Real appearance\\transfer} & \shortstack{Mask\\only} & \shortstack{Black\\occlusion} \\
\midrule
U-Net & 2015 & MICCAI & Multi-sample & \textbf{96.08}\,/\, \textbf{74.09} & \pscore{PStrong}{89.95}\textsuperscript{$\downarrow$}\,/\, \pscore{PStrong}{35.18}\textsuperscript{$\downarrow$} & 88.11\,/\, \pscore{PStrong}{33.69}\textsuperscript{$\downarrow$} & 90.53\,/\, \pscore{PStrong}{50.34}\textsuperscript{$\downarrow$} & \pscore{PStrong}{49.97}\textsuperscript{$\downarrow$}\,/\, \pscore{PStrong}{0.24}\textsuperscript{$\downarrow$} & \pscore{PStrong}{79.25}\textsuperscript{$\downarrow$}\,/\, \pscore{PStrong}{12.10}\textsuperscript{$\downarrow$} \\
DeepLabv3+ & 2018 & ECCV & Multi-sample & \textbf{91.20}\,/\, \textbf{46.11} & 87.92\,/\, \pscore{PStrong}{24.35}\textsuperscript{$\downarrow$} & 87.07\,/\, \pscore{PStrong}{31.19}\textsuperscript{$\downarrow$} & 88.76\,/\, 35.88 & \pscore{PStrong}{50.79}\textsuperscript{$\downarrow$}\,/\, \pscore{PStrong}{0.28}\textsuperscript{$\downarrow$} & 77.57\,/\, \pscore{PStrong}{8.03}\textsuperscript{$\downarrow$} \\
DevNet & 2019 & KDD & Few-shot & \textbf{89.43}\,/\, \textbf{16.31} & \pscore{PLight}{83.59}\,/\, 16.31 & \pscore{PStrong}{63.44}\textsuperscript{$\downarrow$}\,/\, \pscore{PStrong}{4.35}\textsuperscript{$\downarrow$} & 80.25\,/\, 10.65 & \pscore{PStrong}{61.64}\textsuperscript{$\downarrow$}\,/\, \pscore{PStrong}{5.02}\textsuperscript{$\downarrow$} & \pscore{PStrong}{74.79}\textsuperscript{$\downarrow$}\,/\, 13.21 \\
FCDD & 2021 & ICLR & Few-shot & 91.60\,/\, 32.53 & 90.74\,/\, \textbf{35.56} & \pscore{PStrong}{61.84}\textsuperscript{$\downarrow$}\,/\, \pscore{PMiddle}{13.28}\textsuperscript{$\downarrow$} & \textbf{92.86}\,/\, 31.18 & \pscore{PStrong}{47.79}\textsuperscript{$\downarrow$}\,/\, \pscore{PStrong}{0.90}\textsuperscript{$\downarrow$} & \pscore{PStrong}{79.19}\textsuperscript{$\downarrow$}\,/\, 21.31 \\
SegFormer-B0 & 2021 & NeurIPS & Multi-sample & \textbf{92.36}\,/\, \textbf{42.98} & 90.23\,/\, 36.60 & \pscore{PStrong}{75.18}\textsuperscript{$\downarrow$}\,/\, \pscore{PStrong}{15.34}\textsuperscript{$\downarrow$} & 86.77\,/\, 35.36 & \pscore{PStrong}{58.68}\textsuperscript{$\downarrow$}\,/\, \pscore{PStrong}{0.93}\textsuperscript{$\downarrow$} & \pscore{PStrong}{66.17}\textsuperscript{$\downarrow$}\,/\, \pscore{PStrong}{2.66}\textsuperscript{$\downarrow$} \\
DRA\textsuperscript{\textdagger} & 2022 & CVPR & Few-shot & \textbf{91.76}\,/\, \textbf{14.69} & \pscore{PMiddle}{86.96}\textsuperscript{$\downarrow$}\,/\, 11.55 & \pscore{PStrong}{47.02}\textsuperscript{$\downarrow$}\,/\, \pscore{PStrong}{0.49}\textsuperscript{$\downarrow$} & \pscore{PMiddle}{87.17}\textsuperscript{$\downarrow$}\,/\, 11.57 & \pscore{PStrong}{45.95}\textsuperscript{$\downarrow$}\,/\, \pscore{PStrong}{0.40}\textsuperscript{$\downarrow$} & 88.89\,/\, 13.55 \\
SegNeXt-T & 2022 & NeurIPS & Multi-sample & \textbf{90.00}\,/\, \textbf{41.30} & 87.41\,/\, 36.49 & \pscore{PStrong}{78.29}\textsuperscript{$\downarrow$}\,/\, \pscore{PMiddle}{23.05}\textsuperscript{$\downarrow$} & 84.48\,/\, 31.57 & \pscore{PStrong}{51.24}\textsuperscript{$\downarrow$}\,/\, \pscore{PStrong}{0.32}\textsuperscript{$\downarrow$} & \pscore{PLight}{82.28}\,/\, \pscore{PStrong}{12.62}\textsuperscript{$\downarrow$} \\
BGAD & 2023 & CVPR & Few-shot & \textbf{75.63}\,/\, 11.20 & 75.08\,/\, 10.62 & 73.92\,/\, 9.84 & 75.53\,/\, \textbf{11.29} & 73.94\,/\, 9.83 & 73.99\,/\, 9.75 \\
DeSTSeg\textsuperscript{\textdaggerdbl} & 2023 & CVPR & Few-shot & 88.58\,/\, 41.00 & \textbf{89.79}\,/\, \textbf{43.26} & \pscore{PStrong}{30.09}\textsuperscript{$\downarrow$}\,/\, \pscore{PStrong}{0.21}\textsuperscript{$\downarrow$} & 86.42\,/\, 41.42 & \pscore{PStrong}{25.31}\textsuperscript{$\downarrow$}\,/\, \pscore{PStrong}{0.22}\textsuperscript{$\downarrow$} & \pscore{PStrong}{79.81}\textsuperscript{$\downarrow$}\,/\, \pscore{PStrong}{22.49}\textsuperscript{$\downarrow$} \\
AHL\textsuperscript{\textdaggerdbl} & 2024 & CVPR & Few-shot & \textbf{90.20}\,/\, \textbf{15.98} & 87.21\,/\, 12.74 & \pscore{PStrong}{67.62}\textsuperscript{$\downarrow$}\,/\, \pscore{PStrong}{5.46}\textsuperscript{$\downarrow$} & 85.08\,/\, 11.45 & \pscore{PStrong}{63.81}\textsuperscript{$\downarrow$}\,/\, \pscore{PStrong}{5.21}\textsuperscript{$\downarrow$} & 85.99\,/\, 15.16 \\
RealNet\textsuperscript{\textdaggerdbl} & 2024 & CVPR & Few-shot & 81.52\,/\, \textbf{29.16} & 77.07\,/\, \pscore{PStrong}{12.95}\textsuperscript{$\downarrow$} & \pscore{PStrong}{35.65}\textsuperscript{$\downarrow$}\,/\, \pscore{PStrong}{0.32}\textsuperscript{$\downarrow$} & \textbf{85.34}\,/\, 23.93 & \pscore{PStrong}{27.40}\textsuperscript{$\downarrow$}\,/\, \pscore{PStrong}{0.31}\textsuperscript{$\downarrow$} & \pscore{PStrong}{63.48}\textsuperscript{$\downarrow$}\,/\, \pscore{PStrong}{3.35}\textsuperscript{$\downarrow$} \\
DPDL\textsuperscript{\textdaggerdbl} & 2025 & CVPR & Few-shot & \textbf{92.31}\,/\, \textbf{32.55} & 88.37\,/\, \pscore{PLight}{23.17} & \pscore{PStrong}{57.84}\textsuperscript{$\downarrow$}\,/\, \pscore{PStrong}{0.96}\textsuperscript{$\downarrow$} & \pscore{PStrong}{84.11}\textsuperscript{$\downarrow$}\,/\, \pscore{PStrong}{22.03}\textsuperscript{$\downarrow$} & \pscore{PStrong}{58.24}\textsuperscript{$\downarrow$}\,/\, \pscore{PStrong}{1.07}\textsuperscript{$\downarrow$} & \pscore{PStrong}{83.33}\textsuperscript{$\downarrow$}\,/\, \pscore{PStrong}{9.83}\textsuperscript{$\downarrow$} \\
NAGL & 2025 & NeurIPS & Frozen & 96.67\,/\, 66.66 & 96.71\,/\, 66.20 & 96.73\,/\, \textbf{67.35} & \textbf{96.78}\,/\, 66.76 & 96.63\,/\, 67.15 & 96.59\,/\, \pscore{PMiddle}{65.42}\textsuperscript{$\downarrow$} \\
U-KAN & 2025 & AAAI & Multi-sample & \textbf{94.89}\,/\, \textbf{65.10} & 92.03\,/\, \pscore{PStrong}{37.02}\textsuperscript{$\downarrow$} & \pscore{PMiddle}{88.68}\textsuperscript{$\downarrow$}\,/\, \pscore{PStrong}{35.78}\textsuperscript{$\downarrow$} & \pscore{PMiddle}{89.56}\textsuperscript{$\downarrow$}\,/\, \pscore{PStrong}{40.60}\textsuperscript{$\downarrow$} & \pscore{PStrong}{62.35}\textsuperscript{$\downarrow$}\,/\, \pscore{PStrong}{0.42}\textsuperscript{$\downarrow$} & \pscore{PStrong}{72.52}\textsuperscript{$\downarrow$}\,/\, \pscore{PStrong}{6.55}\textsuperscript{$\downarrow$} \\
ArcAD & 2026 & ECCV & Few-shot & 92.51\,/\, \textbf{40.54} & 93.57\,/\, 35.88 & 85.22\,/\, \pscore{PStrong}{20.24}\textsuperscript{$\downarrow$} & \textbf{93.70}\,/\, \pscore{PStrong}{29.47}\textsuperscript{$\downarrow$} & \pscore{PStrong}{60.75}\textsuperscript{$\downarrow$}\,/\, \pscore{PStrong}{4.38}\textsuperscript{$\downarrow$} & 90.12\,/\, 32.97 \\
IDEAL & 2026 & NeurIPS & Frozen & 95.37\,/\, 64.84 & 95.03\,/\, 64.83 & \textbf{95.91}\,/\, 65.70 & 95.33\,/\, 64.84 & 95.39\,/\, \textbf{66.33} & 94.39\,/\, 63.31 \\
\bottomrule
\end{tabular*}
\end{table*}
\begin{table*}[!tp]
\centering
\caption{LiTS. Mean image AUROC / pixel AP (\%) over three seeds. The test split contains 481 images, including 175 real anomalous images. \pbandlegend{} Arrows mark significant changes ($p\leq0.05$).}
\label{tab:ct}
\scriptsize
\renewcommand{\arraystretch}{1.13}
\setlength{\tabcolsep}{3pt}
\begin{tabular*}{\textwidth}{@{\extracolsep{\fill}}lrllcccccc@{}}
\toprule
Method & Year & Venue & Setup & Real & Procedural & \shortstack{Normal\\texture} & \shortstack{Real appearance\\transfer} & \shortstack{Mask\\only} & \shortstack{Black\\occlusion} \\
\midrule
U-Net & 2015 & MICCAI & Multi-sample & 50.16\,/\, 2.73 & 51.93\,/\, 2.37 & 50.67\,/\, 2.08 & 52.22\,/\, \textbf{2.77} & \textbf{52.78}\,/\, 1.60 & 47.80\,/\, 0.32 \\
DeepLabv3+ & 2018 & ECCV & Multi-sample & \textbf{53.07}\,/\, \textbf{1.37} & 50.77\,/\, 0.83 & 51.25\,/\, 0.77 & 52.57\,/\, 0.63 & 45.88\,/\, 1.04 & 47.09\,/\, 0.35 \\
DevNet & 2019 & KDD & Few-shot & \textbf{52.03}\,/\, 1.06 & 43.12\,/\, 1.42 & 39.78\,/\, 1.13 & 44.44\,/\, 1.01 & 45.20\,/\, 0.78 & 48.81\,/\, \textbf{1.80} \\
FCDD & 2021 & ICLR & Few-shot & 54.70\,/\, 3.39 & 49.31\,/\, 3.18 & 51.56\,/\, \textbf{3.55} & 50.78\,/\, 3.43 & 48.71\,/\, 2.60 & \textbf{55.41}\,/\, 1.92 \\
SegFormer-B0 & 2021 & NeurIPS & Multi-sample & 57.34\,/\, 6.15 & \textbf{63.57}\,/\, \textbf{7.81} & 51.57\,/\, 1.98 & 53.18\,/\, 3.06 & 53.76\,/\, 2.14 & 51.01\,/\, 0.40 \\
DRA\textsuperscript{\textdagger} & 2022 & CVPR & Few-shot & \textbf{47.53}\,/\, 0.47 & 43.26\,/\, 1.40 & 42.57\,/\, 1.41 & 43.14\,/\, \textbf{2.10} & 43.51\,/\, 1.39 & 43.95\,/\, 0.80 \\
SegNeXt-T & 2022 & NeurIPS & Multi-sample & \textbf{53.51}\,/\, \textbf{1.68} & 51.54\,/\, 0.81 & 47.07\,/\, 1.01 & 47.63\,/\, 0.86 & 46.74\,/\, 1.01 & 48.15\,/\, 0.37 \\
BGAD & 2023 & CVPR & Few-shot & 43.73\,/\, 0.84 & 43.95\,/\, \textbf{0.97} & 44.13\,/\, 0.89 & 43.99\,/\, 0.91 & 44.35\,/\, 0.83 & \textbf{46.93}\,/\, 0.90 \\
DeSTSeg\textsuperscript{\textdaggerdbl} & 2023 & CVPR & Few-shot & \textbf{50.31}\,/\, \textbf{2.10} & 45.32\,/\, 1.82 & 45.02\,/\, 1.83 & 46.04\,/\, 1.86 & 43.90\,/\, 1.71 & 46.10\,/\, 0.95 \\
EGE-UNet\textsuperscript{M} & 2023 & MICCAI & Multi-sample & 49.57\,/\, 0.76 & \textbf{54.67}\,/\, 0.71 & 50.43\,/\, 0.55 & 51.39\,/\, \textbf{0.89} & 50.87\,/\, 0.52 & 48.46\,/\, 0.65 \\
AHL\textsuperscript{\textdaggerdbl} & 2024 & CVPR & Few-shot & \textbf{48.28}\,/\, 0.69 & 42.94\,/\, 0.68 & 43.39\,/\, 0.65 & 44.19\,/\, 0.60 & 46.44\,/\, \textbf{1.08} & 44.00\,/\, 0.76 \\
RealNet\textsuperscript{\textdaggerdbl} & 2024 & CVPR & Few-shot & 48.13\,/\, \textbf{1.04} & 46.01\,/\, 0.56 & 45.17\,/\, 0.69 & 48.16\,/\, 0.77 & 42.25\,/\, 0.47 & \textbf{52.67}\,/\, 0.63 \\
DPDL\textsuperscript{\textdaggerdbl} & 2025 & CVPR & Few-shot & 48.42\,/\, \textbf{0.38} & 50.22\,/\, 0.29 & 50.10\,/\, 0.28 & 50.00\,/\, 0.29 & \textbf{50.80}\,/\, 0.29 & 50.73\,/\, 0.31 \\
U-KAN\textsuperscript{M} & 2025 & AAAI & Multi-sample & 46.76\,/\, 0.85 & 46.32\,/\, 1.02 & \textbf{51.47}\,/\, 1.16 & 48.38\,/\, 1.40 & 49.43\,/\, \textbf{2.15} & 46.49\,/\, 1.03 \\
ArcAD & 2026 & ECCV & Few-shot & 56.15\,/\, 1.94 & 60.65\,/\, \textbf{7.40} & 58.14\,/\, 5.34 & 59.58\,/\, 6.16 & 56.00\,/\, 4.89 & \textbf{62.20}\,/\, 1.60 \\
IDEAL & 2026 & NeurIPS & Frozen & 53.94\,/\, 1.24 & 53.76\,/\, 1.21 & 53.89\,/\, 1.24 & 53.51\,/\, 1.23 & 53.96\,/\, \textbf{1.25} & \textbf{54.06}\,/\, 1.22 \\
SimpleUNet\textsuperscript{M} & 2026 & ESWA & Multi-sample & 46.47\,/\, 0.90 & \textbf{55.09}\,/\, \textbf{0.96} & 52.17\,/\, 0.94 & 52.70\,/\, 0.96 & 48.07\,/\, 0.95 & 48.55\,/\, 0.93 \\
Spatial-FAD\textsuperscript{M} & 2026 & MICCAI & Few-shot & 43.64\,/\, 0.91 & \textbf{50.62}\,/\, 1.57 & 46.27\,/\, 1.55 & 47.00\,/\, \textbf{2.01} & 46.28\,/\, 1.42 & 49.00\,/\, 1.27 \\
\bottomrule
\end{tabular*}
\end{table*}
\begin{table*}[!tp]
\centering
\caption{PolypGen. Mean image AUROC / pixel AP (\%) over three seeds. The test split contains 329 images, including 169 real anomalous images. \pbandlegend{} Arrows mark significant changes ($p\leq0.05$).}
\label{tab:endoscopy}
\scriptsize
\renewcommand{\arraystretch}{1.13}
\setlength{\tabcolsep}{3pt}
\begin{tabular*}{\textwidth}{@{\extracolsep{\fill}}lrllcccccc@{}}
\toprule
Method & Year & Venue & Setup & Real & Procedural & \shortstack{Normal\\texture} & \shortstack{Real appearance\\transfer} & \shortstack{Mask\\only} & \shortstack{Black\\occlusion} \\
\midrule
U-Net & 2015 & MICCAI & Multi-sample & 50.60\,/\, 8.20 & \textbf{58.10}\,/\, \textbf{11.71} & 54.97\,/\, 11.28 & 57.06\,/\, 10.91 & 53.36\,/\, 8.56 & 48.01\,/\, 3.80 \\
DeepLabv3+ & 2018 & ECCV & Multi-sample & 55.61\,/\, \textbf{11.36} & 57.88\,/\, 9.65 & 52.58\,/\, 9.08 & \textbf{61.28}\,/\, 9.04 & 53.37\,/\, 9.00 & 57.08\,/\, 5.03 \\
DevNet & 2019 & KDD & Few-shot & 49.12\,/\, 7.80 & 48.45\,/\, 9.62 & 47.51\,/\, 6.45 & 47.38\,/\, 6.25 & 49.02\,/\, 7.25 & \textbf{55.48}\,/\, \textbf{10.22} \\
FCDD & 2021 & ICLR & Few-shot & \textbf{67.36}\,/\, \textbf{16.00} & 63.43\,/\, 9.49 & 63.94\,/\, 12.50 & 67.28\,/\, 12.88 & 60.99\,/\, 9.21 & 50.72\,/\, 4.32 \\
SegFormer-B0 & 2021 & NeurIPS & Multi-sample & 50.33\,/\, 7.65 & 57.13\,/\, 9.63 & \textbf{57.31}\,/\, 10.22 & 55.04\,/\, 9.49 & 56.32\,/\, \textbf{10.82} & 53.60\,/\, 4.20 \\
DRA\textsuperscript{\textdagger} & 2022 & CVPR & Few-shot & \textbf{56.85}\,/\, 7.35 & 56.81\,/\, 7.34 & 54.82\,/\, 6.62 & 55.55\,/\, 7.63 & 53.50\,/\, \textbf{7.98} & 46.10\,/\, 5.03 \\
SegNeXt-T & 2022 & NeurIPS & Multi-sample & 53.35\,/\, \textbf{10.73} & 57.51\,/\, 8.81 & 54.71\,/\, 8.04 & 56.78\,/\, 8.83 & 56.22\,/\, 8.72 & \textbf{63.09}\,/\, 4.85 \\
BGAD & 2023 & CVPR & Few-shot & 45.25\,/\, \textbf{7.16} & 45.22\,/\, \pscore{PMiddle}{6.50}\textsuperscript{$\downarrow$} & 45.36\,/\, 6.69 & \textbf{45.85}\,/\, 6.97 & 45.14\,/\, 6.45 & 44.98\,/\, 5.99 \\
DeSTSeg\textsuperscript{\textdaggerdbl} & 2023 & CVPR & Few-shot & \textbf{71.62}\,/\, \textbf{13.94} & 68.15\,/\, 11.98 & 65.17\,/\, 11.92 & 61.07\,/\, 10.44 & 63.80\,/\, 10.54 & \pscore{PLight}{42.03}\,/\, \pscore{PMiddle}{5.18}\textsuperscript{$\downarrow$} \\
EGE-UNet\textsuperscript{M} & 2023 & MICCAI & Multi-sample & \textbf{59.50}\,/\, 9.73 & 54.97\,/\, 9.74 & 56.54\,/\, \textbf{11.58} & 56.65\,/\, 10.78 & 55.67\,/\, 9.86 & 58.87\,/\, 5.29 \\
AHL\textsuperscript{\textdaggerdbl} & 2024 & CVPR & Few-shot & \textbf{52.89}\,/\, \textbf{8.68} & 51.23\,/\, 7.86 & 51.29\,/\, 7.75 & 49.37\,/\, 8.29 & 50.38\,/\, 8.13 & 46.98\,/\, 6.52 \\
RealNet\textsuperscript{\textdaggerdbl} & 2024 & CVPR & Few-shot & 53.94\,/\, \textbf{9.24} & 59.40\,/\, 6.86 & 57.16\,/\, 8.45 & 53.56\,/\, 8.38 & \textbf{61.50}\,/\, 7.55 & 48.55\,/\, 5.10 \\
DPDL\textsuperscript{\textdaggerdbl} & 2025 & CVPR & Few-shot & 64.40\,/\, \textbf{10.85} & 63.12\,/\, 8.72 & 62.29\,/\, 8.61 & \textbf{65.35}\,/\, 9.45 & 60.15\,/\, 7.68 & 56.83\,/\, 5.73 \\
U-KAN\textsuperscript{M} & 2025 & AAAI & Multi-sample & 54.14\,/\, 9.97 & 58.42\,/\, 10.97 & \textbf{61.68}\,/\, \textbf{11.26} & 60.57\,/\, 11.13 & 53.08\,/\, 10.81 & 50.82\,/\, 4.17 \\
ArcAD & 2026 & ECCV & Few-shot & \textbf{69.83}\,/\, \textbf{17.44} & 61.09\,/\, \pscore{PMiddle}{9.62}\textsuperscript{$\downarrow$} & 64.71\,/\, 10.80 & 62.97\,/\, 10.95 & 61.68\,/\, 9.11 & 55.13\,/\, \pscore{PLight}{5.54} \\
IDEAL & 2026 & NeurIPS & Frozen & \textbf{63.80}\,/\, 11.05 & 63.28\,/\, 10.93 & 63.47\,/\, 11.03 & 63.31\,/\, 10.97 & 63.34\,/\, \textbf{11.22} & 62.58\,/\, 10.74 \\
SimpleUNet\textsuperscript{M} & 2026 & ESWA & Multi-sample & 49.61\,/\, 7.16 & \textbf{59.04}\,/\, \textbf{10.31} & 56.12\,/\, 9.10 & 57.74\,/\, 9.62 & 55.49\,/\, 10.18 & 49.90\,/\, 3.77 \\
Spatial-FAD\textsuperscript{M} & 2026 & MICCAI & Few-shot & \textbf{71.88}\,/\, \textbf{24.03} & \pscore{PLight}{59.31}\,/\, \pscore{PMiddle}{9.14}\textsuperscript{$\downarrow$} & 63.85\,/\, 9.32 & 63.55\,/\, 12.56 & 51.68\,/\, 6.80 & 58.22\,/\, \pscore{PLight}{6.40} \\
\bottomrule
\end{tabular*}
\end{table*}

\subsection{The Value of Real Examples Depends on the Dataset and the Task}
\label{sec:significance-analysis}

Table~\ref{tab:replacement-decisions} holds the detector roster fixed across targets. For the five common multi-sample segmenters, every replacement on VisA, MTD, LiTS and PolypGen shows no significant difference on either metric. The same five segmenters lose pixel AP significantly in all 25 comparisons on Severstal and in 20 of 25 on KolektorSDD2. A conclusion about substitution on one surface or tissue type therefore need not carry over to another, even with the same models and budgets within each target.

\begin{figure*}[!t]
    \centering
    \includegraphics[width=\textwidth]{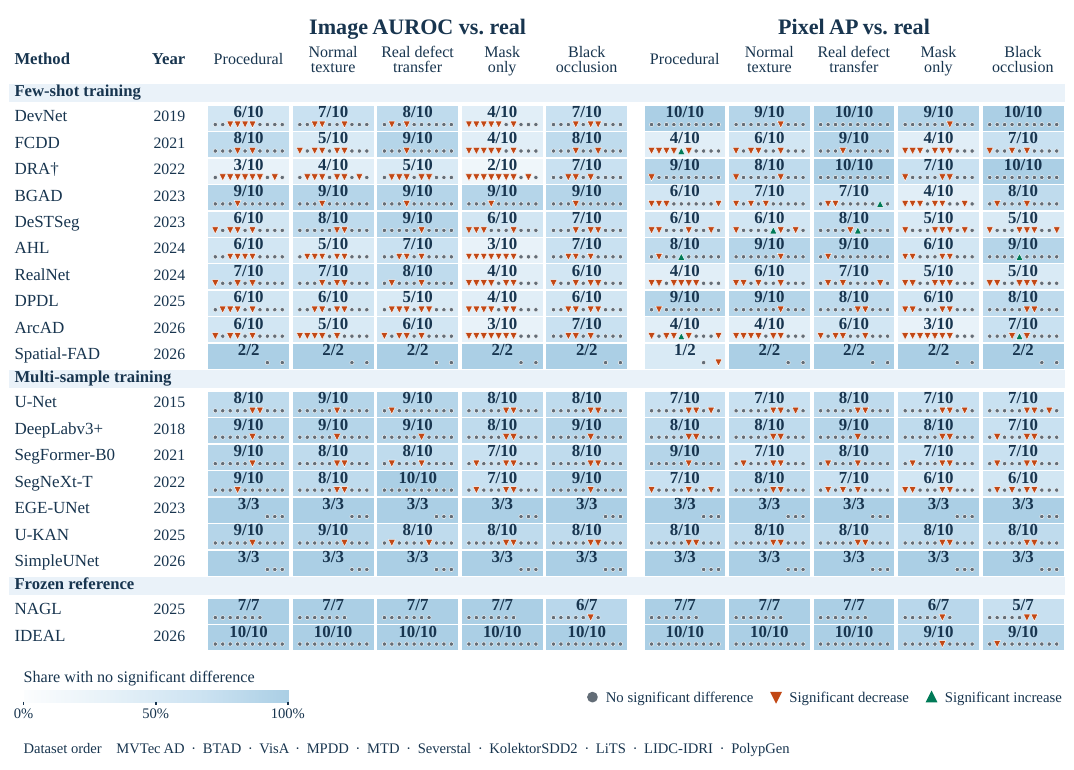}
    \caption{Each cell gives the number of datasets with no significant difference from the real baseline over the number tested. Blue shading shows that fraction. In dataset order, green upward triangles mark significant increases, orange downward triangles mark significant decreases, and gray circles mark non-significant differences. Blank positions indicate unavailable comparisons. Decisions use Holm-adjusted two-sided $p$-values at 0.05. DRA pixel AP uses Grad-CAM ($\dagger$).}
    \label{fig:significance}
\end{figure*}

With four-shot training, the dataset also matters for image detection. On MPDD, only four of the 45 common-roster comparisons show no significant AUROC difference. On LiTS and PolypGen, all 45 comparisons on each dataset show no significant difference. Figure~\ref{fig:significance} identifies which changes are gains or losses relative to the real baseline.

\begin{table*}[!tp]
\centering
\caption{Results for methods trained on every dataset. Each cell gives the number of comparisons
with no statistically significant difference from training on real anomalies (Holm-adjusted $p>0.05$).
The \emph{Both} column counts replacements with no significant difference on either metric.
Column headings give the number of comparisons per dataset. Each method uses five replacements, including
real defect transfer. DRA contributes only to the image AUROC counts because its pixel scores come from Grad-CAM.}
\label{tab:replacement-decisions}
\small
\setlength{\tabcolsep}{6pt}
\begin{tabular}{lrrr@{\hskip 16pt}rrr}
\toprule
& \multicolumn{3}{c}{Few-shot} & \multicolumn{3}{c}{Multi-sample} \\
\cmidrule(lr){2-4}\cmidrule(l){5-7}
Dataset & AUROC (45) & Pixel AP (40) & Both (40) & AUROC (25) & Pixel AP (25) & Both (25) \\
\midrule
MVTec AD & 30 & 19 & 18 & 25 & 23 & 23 \\
BTAD & 28 & 21 & 16 & 20 & 17 & 15 \\
VisA & 17 & 29 & 12 & 25 & 25 & 25 \\
MPDD & 4 & 28 & 3 & 24 & 23 & 22 \\
MTD & 37 & 25 & 22 & 25 & 25 & 25 \\
Severstal & 12 & 19 & 7 & 5 & 0 & 0 \\
KolektorSDD2 & 22 & 20 & 18 & 12 & 5 & 5 \\
\midrule
LiTS & 45 & 40 & 40 & 25 & 25 & 25 \\
LIDC-IDRI & 42 & 34 & 34 & 25 & 20 & 20 \\
PolypGen & 45 & 37 & 37 & 25 & 25 & 25 \\
\bottomrule
\end{tabular}
\end{table*}

\subsubsection{Localization can decline even when screening shows no significant difference}
\label{sec:recipe-task-choice}

Table~\ref{tab:recipe-task-contrast} pairs each construction with real-anomaly training and reports the median signed change on both tasks. The denominator is the same for both metrics within a regime. The counts refer to individual paired tests and the median summarizes their effect sizes. For an individual detector, the relevant evidence is its absolute score and the paired change on the target dataset.

\begin{table}[t]
\caption{Each replacement versus real-anomaly training. $\Delta$ is the median paired change in percentage points across settings with direct score maps. \emph{Both NS} gives the number of settings with no significant change on either metric (both Holm-adjusted $p>0.05$).}
\label{tab:recipe-task-contrast}
\centering\footnotesize
\setlength{\tabcolsep}{1.65pt}
\begin{tabular}{@{}lrrr@{\hspace{5pt}}rrr@{}}\toprule
 & \multicolumn{3}{c}{Four-shot} & \multicolumn{3}{c}{Multi-sample} \\
\cmidrule(lr){2-4}\cmidrule(l){5-7}
Replacement & \shortstack{$\Delta$\\AUROC} & \shortstack{$\Delta$\\AP} & \shortstack{Both\\NS} & \shortstack{$\Delta$\\AUROC} & \shortstack{$\Delta$\\AP} & \shortstack{Both\\NS} \\
\midrule
Procedural & $-5.37$ & $-2.40$ & 39/82 & $-2.05$ & $-2.88$ & 44/56 \\
Normal texture & $-6.53$ & $-3.01$ & 46/82 & $-2.39$ & $-2.98$ & 44/56 \\
\shortstack[l]{Real defect\\transfer} & $-4.80$ & $-2.15$ & 55/82 & $-0.57$ & $-2.00$ & 44/56 \\
Mask only & $-15.41$ & $-6.51$ & 28/82 & $-5.45$ & $-5.02$ & 42/56 \\
Black occlusion & $-5.27$ & $-4.08$ & 48/82 & $-1.39$ & $-5.06$ & 41/56 \\
\bottomrule\end{tabular}
\end{table}
\begin{table}[t]
\caption{Joint detection and localization results for paired comparisons with direct score maps. A change is significant at Holm-adjusted $p\leq0.05$. The last column includes changes of either sign.}
\label{tab:metric-disagreement}
\centering\footnotesize
\setlength{\tabcolsep}{3pt}
\begin{tabular}{@{}lrrrrr@{}}\toprule
Setting & Total & Neither & \shortstack{AUROC\\only} & \shortstack{AP\\only} & Both \\
\midrule
Four-shot & 410 & 216 & 65 & 55 & 74 \\
Multi-sample & 280 & 215 & 3 & 26 & 36 \\
Frozen reference & 85 & 80 & 0 & 4 & 1 \\
\bottomrule\end{tabular}
\end{table}

Table~\ref{tab:metric-disagreement} shows which task accounts for a significant difference. In four-shot training, 55 comparisons change significantly only in pixel AP. In 50 of them, real-anomaly training gives higher pixel AP. In multi-sample training, all 26 comparisons with a significant change only in pixel AP are losses after replacement. These 26 cases span six datasets. For example, on KolektorSDD2, DeepLabv3+ trained on real anomalies reaches 91.20\% AUROC and 46.11\% pixel AP. With procedural substitutes, AUROC is 87.92\% (adjusted $p=1.00$), while pixel AP falls to 24.35\% ($p=0.002$). A screening test alone would miss this localization loss.

The two tasks can also change in opposite directions. On MTD, four-shot AHL's AUROC falls from 72.61\% to 56.43\% under procedural replacement ($p=0.006$), while its pixel AP rises from 9.40\% to 14.63\% ($p\leq0.010$). On the same target, FCDD and ArcAD also gain pixel AP significantly without a significant change in AUROC. Whether substitution helps therefore depends on the endpoint for the intended use.

\subsubsection{Absolute localization scores qualify the medical comparisons}
\label{sec:recipe-acquisition-domain}

On the two CT targets, 74 of 80 four-shot pixel AP comparisons and 45 of 50 multi-sample comparisons show no significant difference among the methods evaluated on both datasets. Median four-shot pixel AP with real anomalies is 0.21\% on LIDC-IDRI and 1.05\% on LiTS, where the foreground occupies 0.125\% and 0.375\% of pixels, respectively. The absolute scores put the frequency of non-significant changes in the context of lesion-localization performance.

For EGE-UNet and SimpleUNet, every replacement on all three medical targets also shows no significant pixel AP difference. Their pixel AP after training on real anomalies is below 1\% on both CT targets. Comparable scores in this setting can still correspond to poor localization.

\begin{figure*}[!tp]
    \centering
    \includegraphics[width=.88\textwidth]{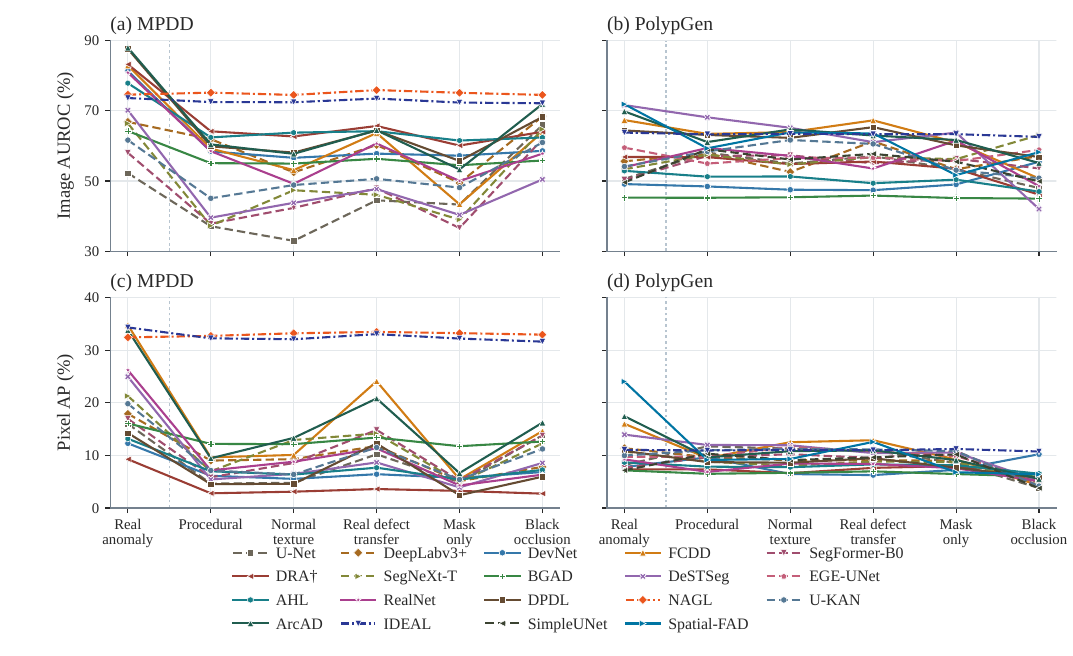}
    \caption{Condition profiles on MPDD and PolypGen. The first point on each line is the real-anomaly baseline. Rows show image AUROC and pixel AP. Each line is one method, averaged over three paired seeds. Solid, dashed and dash-dotted lines denote four-shot training, multi-sample training and frozen inference. All complete profiles are shown. DRA pixel AP uses Grad-CAM ($\dagger$).}
    \label{fig:condition-lines}
\end{figure*}

\begin{figure*}[!tp]
    \centering
    \includegraphics[width=.88\textwidth]{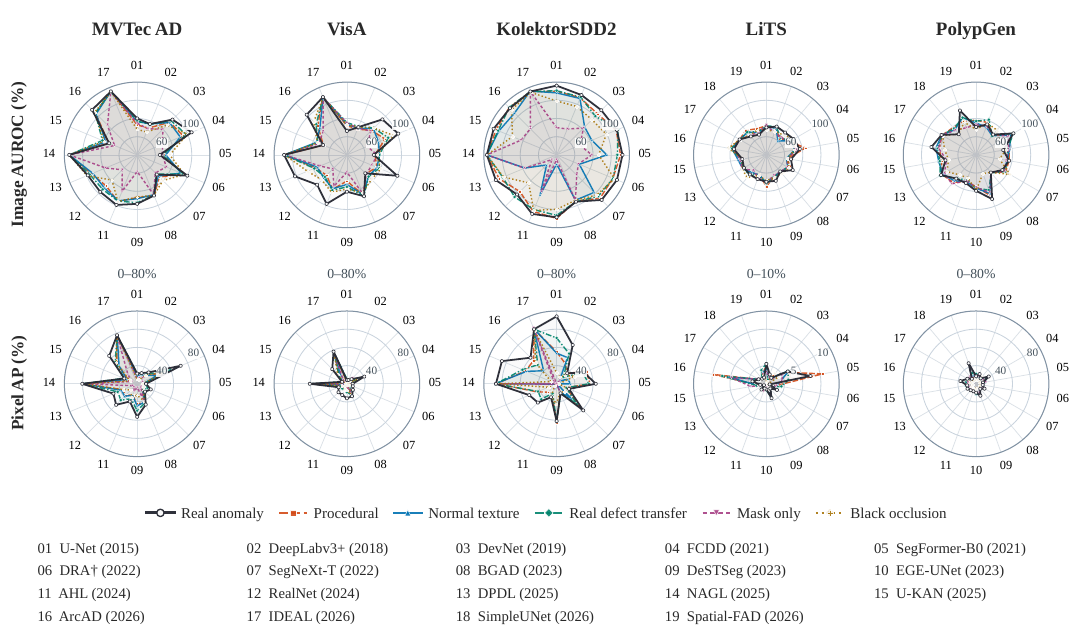}
    \caption{Image-level AUROC (top) and pixel-level AP (bottom) on the five main datasets. At each spoke, the real-anomaly trace gives that detector's baseline for all five replacements. Spokes follow publication year and include all methods with complete scores. Values are means over three seeds. AUROC spans 20--100\%. Pixel AP spans 0--80\%, except on LiTS (0--10\%). DRA ($\dagger$) uses Grad-CAM for pixel AP.}
    \label{fig:condition-radars}
\end{figure*}

For the five common segmenters on PolypGen, the median pixel AP after training on real anomalies is 9.97\%. It is 10.22\% with normal texture transfer and 4.20\% with black occlusion. Each of the corresponding within-model tests finds no significant pixel AP difference from real training. The absolute scores and the adjustment for multiple comparisons both matter when interpreting this result. Figures~\ref{fig:condition-lines} and~\ref{fig:condition-radars} place the real baseline beside each detector's scores under replacement.
\begin{figure*}[!tp]
    \centering
    \includegraphics[width=\textwidth]{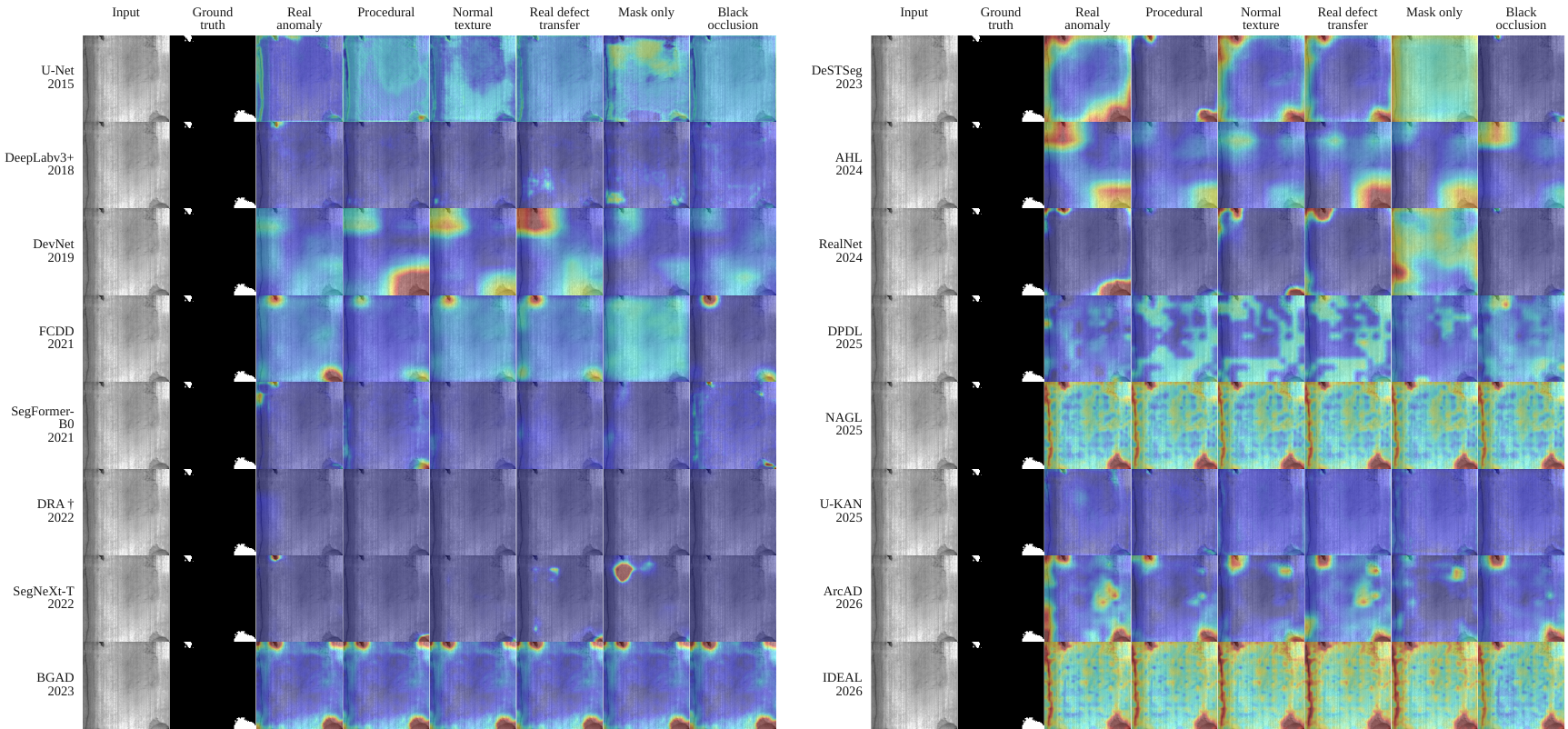}
    \caption{Industrial localization on a real MTD test image. For each of the 16 methods, the heatmaps show scores on the same test image under the real and five pseudo-anomaly conditions. The ground-truth mask identifies the defect. Rows follow publication year through the left and then the right block. DRA uses Grad-CAM ($\dagger$).}
    \label{fig:qualitative-industrial}
\end{figure*}

\begin{figure*}[!tp]
    \centering
    \includegraphics[width=\textwidth]{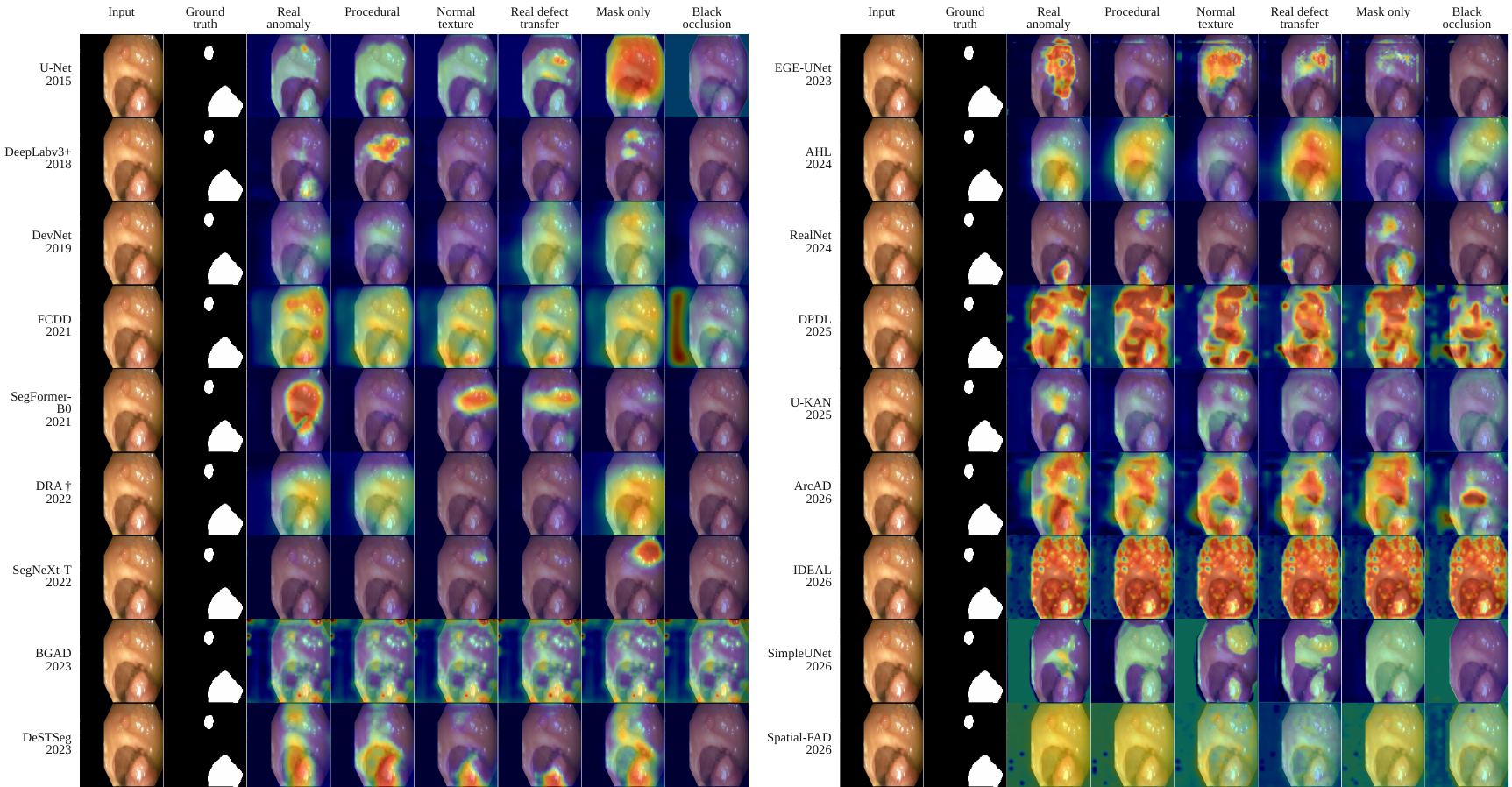}
    \caption{Medical localization on a real PolypGen test image. The figure includes all 18 applicable methods, among them EGE-UNet, SimpleUNet and Spatial-FAD. Conditions and display scaling follow Figure~\ref{fig:qualitative-industrial}. The supplementary gallery includes the earlier medical reference setting.}
    \label{fig:qualitative-medical}
\end{figure*}
\subsubsection{Similar pixel AP can accompany different localization maps}
\label{sec:qualitative-results}

Figures~\ref{fig:qualitative-industrial} and \ref{fig:qualitative-medical} show a real MTD defect and a PolypGen polyp. Each image is the middle case by annotated area among the saved anomalous test images for that dataset (upper middle for an even count). Each row uses one color scale across all six conditions, fitted on all three seeds and all saved test images for that method and dataset. The figures show seed 17. We compute localization metrics before clipping the scores. DRA uses Grad-CAM.

We examine replacements with no statistically significant pixel AP difference on the full test set. For each illustrated image, we measure how much of its annotated region the highest-scoring pixels cover, selecting as many pixels as the mask contains. The median absolute change in coverage is 13.69~pp across 50 comparisons on the MTD image and 18.44~pp across 76 on the PolypGen frame. In both examples, a detector can assign its highest scores to different pixels after replacement.

For 41 of 56 multi-sample comparisons, black occlusion shows no significant difference in pixel AP from real-anomaly training. Yet estimated AU-PRO is lower in 36/41 comparisons, with a median paired decline of 16.54~pp. This includes 19/21 industrial and 17/20 medical comparisons. AU-PRO measures coverage of individual annotated regions. The AU-PRO differences in this subset are descriptive point estimates. They show why the spatial extent of a response warrants inspection even when the paired pixel AP test finds no significant change. The supplement reports region coverage and fixed-threshold Dice and IoU.
\subsection{Sensitivity Depends on How a Detector Uses Anomalous Examples}
\label{sec:model-dependence}

The real-to-pseudo score changes are smaller when the anomalous input is supplied as a reference at inference. Across all replacements, median paired image AUROC changes are $-6.82$~pp in four-shot training, $-2.40$~pp in multi-sample training and $-0.32$~pp in frozen inference. For direct-map pixel AP they are $-3.30$, $-3.28$ and $-0.07$~pp, respectively. These are medians of signed differences over method--dataset--replacement combinations. The protocols change different inputs and use different model families. To examine how a model uses an anomaly, we therefore turn to comparisons within a detector.

\subsubsection{Few-shot detectors differ in their sensitivity to the same replacements}

Table~\ref{tab:dependence-profile} restricts the analysis to the four substitutes made without real defect pixels. The median absolute AUROC change is 0.96~pp for BGAD and 15.08~pp for DRA. The same replacements yield four significant losses in 40 comparisons for BGAD and 24 for DRA. Both use frozen ResNet-18 features and four positive examples per category. BGAD estimates a boundary from normal patch features and uses labeled positives to push anomalous patches beyond that boundary. DRA trains several anomaly-scoring heads on the positive examples \citep{bgad,dra}. The difference is consistent with these uses of supervision. The training objectives and update schedules also differ, so this comparison alone cannot establish which component accounts for the gap. DevNet and the compact AHL implementation likewise show median absolute AUROC changes above 12~pp \citep{devnet,ahl}.

\begin{table*}[!t]
\centering
\caption{Sensitivity to pseudo anomalies constructed without real defect pixels.
For each metric, NS counts non-significant differences. Arrows count significant gains and losses
under the Holm-adjusted paired difference test ($p\leq0.05$). $|\Delta|$ is the median absolute change (pp).}
\label{tab:dependence-profile}
\small
\setlength{\tabcolsep}{4pt}
\begin{tabular*}{\textwidth}{@{\extracolsep{\fill}}lrllrrrrrrrrr@{}}
\toprule
 & & & & & \multicolumn{4}{c}{Image AUROC} & \multicolumn{4}{c}{Pixel AP} \\
\cmidrule(lr){6-9}\cmidrule(l){10-13}
Method & Year & Venue & Setup & Tests & NS & $\uparrow$ & $\downarrow$ & $|\Delta|$ & NS & $\uparrow$ & $\downarrow$ & $|\Delta|$ \\
\midrule
U-Net & 2015 & MICCAI & Multi-sample & 40 & 33 & 0 & 7 & 7.11 & 28 & 0 & 12 & 4.25 \\
DeepLabv3+ & 2018 & ECCV & Multi-sample & 40 & 35 & 0 & 5 & 5.11 & 31 & 0 & 9 & 4.30 \\
DevNet & 2019 & KDD & Few-shot & 40 & 24 & 0 & 16 & 12.40 & 38 & 0 & 2 & 1.75 \\
FCDD & 2021 & ICLR & Few-shot & 40 & 25 & 0 & 15 & 6.28 & 21 & 1 & 18 & 8.29 \\
SegFormer-B0 & 2021 & NeurIPS & Multi-sample & 40 & 32 & 0 & 8 & 6.28 & 30 & 0 & 10 & 3.47 \\
DRA\textsuperscript{\textdagger} & 2022 & CVPR & Few-shot & 40 & 16 & 0 & 24 & 15.08 & 34 & 0 & 6 & 2.47 \\
SegNeXt-T & 2022 & NeurIPS & Multi-sample & 40 & 33 & 0 & 7 & 7.39 & 27 & 0 & 13 & 5.52 \\
BGAD & 2023 & CVPR & Few-shot & 40 & 36 & 0 & 4 & 0.96 & 25 & 0 & 15 & 0.97 \\
DeSTSeg & 2023 & CVPR & Few-shot & 40 & 27 & 0 & 13 & 7.63 & 22 & 1 & 17 & 8.50 \\
EGE-UNet & 2023 & MICCAI & Multi-sample & 12 & 12 & 0 & 0 & 4.18 & 12 & 0 & 0 & 0.08 \\
AHL & 2024 & CVPR & Few-shot & 40 & 21 & 0 & 19 & 12.09 & 32 & 2 & 6 & 3.39 \\
RealNet & 2024 & CVPR & Few-shot & 40 & 24 & 0 & 16 & 9.02 & 20 & 0 & 20 & 7.81 \\
DPDL & 2025 & CVPR & Few-shot & 40 & 22 & 0 & 18 & 7.09 & 32 & 0 & 8 & 3.74 \\
NAGL & 2025 & NeurIPS & Frozen & 28 & 27 & 0 & 1 & 0.30 & 25 & 0 & 3 & 0.41 \\
U-KAN & 2025 & AAAI & Multi-sample & 40 & 34 & 0 & 6 & 5.81 & 32 & 0 & 8 & 6.46 \\
ArcAD & 2026 & ECCV & Few-shot & 40 & 21 & 0 & 19 & 6.18 & 18 & 2 & 20 & 8.26 \\
IDEAL & 2026 & NeurIPS & Frozen & 40 & 40 & 0 & 0 & 0.56 & 38 & 0 & 2 & 0.56 \\
SimpleUNet & 2026 & ESWA & Multi-sample & 12 & 12 & 0 & 0 & 1.84 & 12 & 0 & 0 & 0.09 \\
Spatial-FAD & 2026 & MICCAI & Few-shot & 8 & 8 & 0 & 0 & 7.51 & 7 & 0 & 1 & 7.68 \\
\bottomrule
\end{tabular*}
\end{table*}

\subsubsection{Real anomalies can improve localization with normal features held fixed}

DeSTSeg and RealNet allow a more direct test \citep{destseg,realnet}. For each detector, we retain the features learned from normal images and measure what its anomaly-supervised localization head adds to the normal-only branch. DeSTSeg learns from teacher--student feature differences. RealNet selects residual channels using the positive mask. Across ten targets, a head trained with real anomalies raises median pixel AP over the corresponding normal-only branch by 4.68~pp for DeSTSeg and 3.39~pp for RealNet. With procedural pseudo anomalies the changes are $+0.45$ and $-1.87$~pp. Thus positive supervision can contribute useful spatial information even when the learned normal features are identical. Appendix~\ref{sec:supp-appearance} further examines what a visible edit adds when the labeled region and background are held fixed.

\subsubsection{Frozen detectors often retain performance when the anomalous reference changes}

For frozen inference, the real baseline supplies a real anomalous reference. The checkpoint, normal reference and test images remain fixed when that reference is replaced. Of 85 substitutions, 80 show no significant change on either screening or localization. On MVTec AD, for example, NAGL gives 94.58\% AUROC and 60.31\% pixel AP with a real reference and 94.40\% and 59.74\% with a procedural reference. IDEAL gives 95.45\% and 57.76\% with a real reference and 95.47\% and 58.06\% with a procedural reference.

Both frozen implementations give each query patch $q$ a normal-reference term $d$ and an abnormal-reference-guided term $g$,
\begin{equation}
 s(q;N,A,M)=\tfrac{1}{2}\big[d(q,N)+g(q;N,A,M)\big].
 \label{eq:reference-score}
\end{equation}
Here $N$ is the normal reference, $A$ and $M$ are the abnormal reference and mask, and $d$ is one minus the nearest normal-patch similarity, with cosine similarity rescaled to $[0,1]$. At fixed $q$ and $N$, replacing the abnormal reference changes only $g$. IDEAL compares query residuals with directions extracted from a masked reference. NAGL uses masked reference residuals to select query features \citep{nagl,ideal}. Removing the abnormal reference leaves only $d$. On the seven common industrial targets, adding the real anomalous reference raises the pixel AP point estimate on every target for both models, with median paired gains of 5.58~pp for IDEAL and 4.62~pp for NAGL. Four of the seven NAGL gains are significant. Several alternatives can therefore serve as the second reference even when dropping it lowers localization accuracy.
\subsubsection{Similar detection scores can reflect similar rankings of individual images}
\label{sec:crossed-references}

We compare the ordering of the same test images with real and pseudo anomalous references to check whether the frozen detectors still prioritize the same cases. On the common industrial suite, IDEAL and NAGL retain median AUROC above 88\% under the four replacements made without real defect pixels (Table~\ref{tab:ranking-retention}). Rank correlations with predictions made using real anomalous references are 0.968 and 0.994, respectively. Rank agreement also exceeds 0.96 for both when restricted to real defective images. BGAD retains much of its ordering at lower absolute scores, while the other thirteen fitted pipelines have all-query correlations of 0.168 to 0.580. A similar aggregate score can therefore mean quite different things for the cases an inspector sees first.

\begin{table}[t]
    \centering
    \caption{Industrial query ranking and absolute performance for the three methods with highest real-to-pseudo rank agreement. Scores are percentages. The last two columns give Spearman rank correlations for all test images and for the subset with real defects. Values are medians over four pseudo-anomaly replacements within a dataset, then over the seven datasets.}
    \label{tab:ranking-retention}
    \footnotesize
    \setlength{\tabcolsep}{3.5pt}
    \begin{tabular}{@{}lrrrrrr@{}}
        \toprule
         & \multicolumn{2}{c}{Image AUROC} & \multicolumn{2}{c}{Pixel AP} & \multicolumn{2}{c}{Rank $\rho$} \\
        \cmidrule(lr){2-3}\cmidrule(lr){4-5}\cmidrule(l){6-7}
        Method & Real & Pseudo & Real & Pseudo & All & Defective \\
        \midrule
        BGAD  & 68.36 & 66.86 & 14.81 & 12.30 & 0.951 & 0.934 \\
        NAGL  & 88.97 & 88.57 & 40.72 & 40.81 & 0.994 & 0.989 \\
        IDEAL & 88.78 & 88.43 & 38.28 & 37.25 & 0.968 & 0.962 \\
        \bottomrule
    \end{tabular}
\end{table}

\subsubsection{Test-image rankings change more when the normal reference image changes}
Within each category, we pair each of three normal reference images with each of three real anomalous reference images. We hold one reference fixed and measure the Spearman rank correlation when the other changes, using the same real test images for every pair. We average over the nine pairs for each reference type and over categories within each target. Lower agreement indicates greater sensitivity to the reference image that changed.

On all seven common industrial targets, the image ordering changes more when we change the normal reference image. When we vary the normal reference, median agreement is 0.729 for IDEAL and 0.844 for NAGL. When we vary the real anomalous reference, the corresponding values are 0.977 and 0.995. The same direction holds on the three medical targets evaluated with IDEAL. All 17 differences in correlations have paired 95\% confidence intervals above zero and Holm-adjusted $p\leq0.040$, for the selected reference images (Table~\ref{tab:donor-uncertainty}).

The reference test supplies an explanation for the small real-to-pseudo changes in the frozen detectors. The same normal-patch comparison enters every score when the anomalous reference is replaced (Eq.~\ref{eq:reference-score}), and changing that normal reference has the larger measured effect on the ordering of the test images. Removing the anomalous reference altogether still reduces median industrial rank agreement with the real-reference predictions to 0.891 in IDEAL and 0.878 in NAGL. A model can therefore use an anomalous example while tolerating substantial variation in its appearance.
\section{Scope and Reproducibility}
\label{sec:limits}

\paragraph{What the comparison measures.}
Replacing a real anomalous example changes its background as well as its anomalous region. Only comparisons among the five pseudo conditions hold the background and position fixed. All five use shape information from real training masks, and real appearance transfer also uses real defect pixels. The results therefore apply to settings with access to this information. The fixed sample budget estimates the effect of replacing the available positives. Measuring annotation time, the benefit of additional examples or the performance of learned generators would require separate experiments.

\paragraph{Which results transfer.}
Comparisons within a detector keep the implementation, budget and test set fixed. Comparisons across few-shot and multi-sample regimes also change the model roster and supervision, so they cannot identify the effect of increasing the sample count for one model. The benchmark covers two-dimensional CT slices and colonoscopy frames. Clinical detection decisions involve additional information across slices or frames. Few available test groups on some targets and three training seeds also limit precision. The crossed-reference analysis conditions on the selected reference images.

\paragraph{Reproducing the comparisons.}
The accompanying archive includes split manifests, the paired-test records, the absolute scores, and the scripts and values for the main quantitative figures. Appendix~\ref{sec:supp-reproduction} gives input resolutions, training schedules, differences from the published implementations and the provenance of frozen weights. Appendix~\ref{sec:supp-inference} specifies the resampling units and the correction families. The normalized heatmaps show the spatial distribution of responses. All reported scores are computed before display normalization.

\FloatBarrier
\section{Conclusion}
\label{sec:conclusion}

The value of a real anomalous example can be measured by replacing it at a fixed sample budget and testing the same detector on the same real images. Across industrial inspection, CT and endoscopy, many few-shot and multi-sample comparisons show no significant difference from real-anomaly training on either detection or localization. The result depends on the intended task and dataset. For the same segmenters, the replacements show no significant difference from real-anomaly training on either task on VisA, MTD, LiTS and PolypGen. On Severstal, each replacement significantly reduces pixel AP for every one of these segmenters. Across the benchmark, some localization losses occur even when image AUROC shows no significant change. A decision to substitute for pixel-level localization therefore needs evidence from real test masks as well as real test images.

A detector's use of the anomalous example helps explain where substitution works. When the features learned from normal images are held fixed, real examples can still provide stronger supervision for the localization head. In the frozen detectors tested, replacing the anomalous reference largely preserves the ordering of industrial test images. Changing the normal reference in a separate experiment shifts the ranking more than changing the anomalous reference. This provides direct evidence of the role of normal appearance for these detectors. For trained detectors, testing the contribution of normal features requires an intervention on those features or on the head that uses them.
\label{sec:endbody}

\section*{Impact Statement}
AnomSwap addresses an allocation decision in inspection and medical imaging. It measures when collecting a real anomalous example improves detection or localization. Substituting a constructed example could reduce the demand for annotated defects or lesions where suitable mask information is already available. The distinction between detecting an image and localizing the affected region matters to that decision. A detector can flag a suspicious image while missing the region that an inspector or clinician needs to examine. The medical evaluations use retrospective public datasets and measure performance on individual images. Decisions about clinical use require separate validation at the patient level and at the intended site.

\begingroup
\sloppy

\endgroup

\onecolumn
\appendix
\setcounter{figure}{0}
\setcounter{table}{0}
\renewcommand{\theHfigure}{supp.\arabic{figure}}
\renewcommand{\theHtable}{supp.\arabic{table}}
\renewcommand{\thefigure}{S\arabic{figure}}
\renewcommand{\thetable}{S\arabic{table}}
\section{Fixed Splits and Input Audit}
\label{sec:supp-audit}

The ten AnomSwap datasets contain 9,440 fixed test images, including 4,830 real positives. The seven industrial datasets contain 7,928 test images, and the three medical datasets contain 1,512. The suite uses the five industrial datasets covered by ASBench and adds Severstal, KolektorSDD2, and three medical tasks \citep{asbench}. KolektorSDD2 retains all 1,004 images in its official test split. The two CT datasets use two-dimensional slices, and PolypGen uses individual colonoscopy frames. The split summary lists the numbers of normal training images, matched training pairs and test images for each dataset.

\begin{table*}[!htbp]
\centering
\caption{Dataset splits and mask matching. Each training pair contains a real anomalous image and a held-out normal image shared by all five pseudo-anomaly conditions.}
\label{tab:split-audit}
\scriptsize
\renewcommand{\arraystretch}{1.13}
\setlength{\tabcolsep}{3pt}
\begin{tabular*}{\textwidth}{@{\extracolsep{\fill}}lrrrrrrrr@{}}
\toprule
Dataset & Classes & Train normals & Positive pairs & Test images & Test anomalies & Equal area & $>10\%$ area gap & Area ratio range \\
\midrule
MVTec AD & 15 & 240 & 291 & 1,389 & 922 & 282 & 9 & 0.21--1.00 \\
BTAD & 3 & 48 & 55 & 675 & 224 & 55 & 0 & 1.00--1.00 \\
VisA & 12 & 192 & 240 & 1,886 & 924 & 225 & 14 & 0.32--7.50 \\
MPDD & 6 & 96 & 102 & 356 & 180 & 102 & 0 & 1.00--1.00 \\
MTD & 1 & 16 & 20 & 418 & 368 & 20 & 0 & 1.00--1.00 \\
Severstal & 1 & 512 & 256 & 2,200 & 1,100 & 256 & 0 & 1.00--1.00 \\
KolektorSDD2 & 1 & 64 & 64 & 1,004 & 110 & 64 & 0 & 1.00--1.00 \\
LiTS & 1 & 72 & 48 & 481 & 175 & 43 & 4 & 0.61--2.00 \\
LIDC-IDRI & 1 & 53 & 38 & 702 & 658 & 35 & 3 & 1.00--1.20 \\
PolypGen & 1 & 26 & 39 & 329 & 169 & 37 & 0 & 0.92--1.00 \\
\bottomrule
\end{tabular*}
\end{table*}

Each training pair consists of one real anomalous image and one held-out normal image. The pseudo mask uses the area and bounding-box aspect ratio of the paired training annotation and is placed within the allowed foreground region of the normal image. Among the 1,153 matched pairs, 1,119 have real and synthetic masks of equal area on the standardized image grid, and 30 differ in area by more than 10\%. The area ratio is the pseudo mask area divided by the corresponding real mask area. An equal area can occur with a different shape or position. The split separately records real anomalies, normal training images, pseudo backgrounds, and test queries. We compare hashes of the standardized RGB images to check for duplicates across splits. The medical audit also checks that these sets do not share patients or video groups.

The five pseudo-anomaly conditions share a background, a binary mask, and every RGB value outside that mask. Procedural synthesis edits texture or intensity. Normal texture transfer uses content from another reserved normal image. Real appearance transfer copies defect pixels from the paired real training image. In the mask-only condition, the normal image is unchanged but receives a positive label. Models trained with pixel annotations also receive the mask. Black occlusion sets the masked RGB values to zero. Real anomalies retain their own images and annotations, so their comparison with pseudo inputs includes the change of background. Comparisons within the five pseudo-anomaly conditions isolate the effect of changing pixels inside the same mask.

Within each supervised method, dataset, and seed, the conditions share the normal images, positive count, sample order, and optimization budget. Few-shot training selects four anomalies per category or medical task. Multi-sample training uses all selected positive training examples. Every condition uses the same test manifest, images, and ground-truth masks.

\section{Five Additional Dataset Tables}
\label{sec:supp-tables}

The tables in this section follow the main-paper protocol on BTAD, MPDD, MTD, Severstal, and LIDC-IDRI. Each cell gives image AUROC and pixel AP in percent, averaged across seeds 17, 43, and 79. Boldface marks the highest entry for the corresponding method and metric. Blue shading distinguishes three ranges of Holm-adjusted $p$-values, from darkest below 0.01 to lightest from 0.05 to below 0.10. Scores with $p\geq0.10$ and real-anomaly baselines are unshaded. Up and down arrows compare each pseudo-anomaly condition with the real-anomaly condition at Holm-adjusted $p\leq0.05$. The dagger marks DRA localization derived from Grad-CAM, the double dagger marks a compact controlled adaptation, and the superscript M marks a model designed for medical images. The trained methods use the ten-dataset correction described below. Frozen methods use their matched reference correction families.

\begin{table*}[!htbp]
\centering
\caption{BTAD. Mean image AUROC / pixel AP (\%) over three seeds. The test split contains 675 images, including 224 real anomalous images. \pbandlegend{} Arrows mark significant changes ($p\leq0.05$).}
\label{tab:btad}
\scriptsize
\renewcommand{\arraystretch}{1.13}
\setlength{\tabcolsep}{3pt}
\begin{tabular*}{\textwidth}{@{\extracolsep{\fill}}lrllcccccc@{}}
\toprule
Method & Year & Venue & Setup & Real & Procedural & \shortstack{Normal\\texture} & \shortstack{Real appearance\\transfer} & \shortstack{Mask\\only} & \shortstack{Black\\occlusion} \\
\midrule
U-Net & 2015 & MICCAI & Multi-sample & \textbf{61.63}\,/\, \textbf{20.23} & 50.29\,/\, 3.87 & 48.14\,/\, 4.41 & \pscore{PStrong}{35.51}\textsuperscript{$\downarrow$}\,/\, 3.70 & 59.17\,/\, 4.06 & 53.15\,/\, 3.16 \\
DeepLabv3+ & 2018 & ECCV & Multi-sample & \textbf{71.23}\,/\, \textbf{13.64} & 65.92\,/\, 6.77 & 52.40\,/\, 4.92 & 49.29\,/\, 3.94 & 55.84\,/\, 3.57 & 55.11\,/\, \pscore{PMiddle}{4.34}\textsuperscript{$\downarrow$} \\
DevNet & 2019 & KDD & Few-shot & \textbf{83.88}\,/\, 11.22 & 65.04\,/\, 7.29 & 59.79\,/\, 8.15 & \pscore{PMiddle}{48.82}\textsuperscript{$\downarrow$}\,/\, 7.84 & \pscore{PStrong}{49.26}\textsuperscript{$\downarrow$}\,/\, 7.85 & 74.56\,/\, \textbf{13.13} \\
FCDD & 2021 & ICLR & Few-shot & \textbf{95.29}\,/\, \textbf{54.16} & 79.43\,/\, \pscore{PStrong}{19.76}\textsuperscript{$\downarrow$} & 74.75\,/\, 21.27 & 88.47\,/\, 45.21 & \pscore{PStrong}{29.47}\textsuperscript{$\downarrow$}\,/\, \pscore{PStrong}{2.91}\textsuperscript{$\downarrow$} & 90.83\,/\, 40.97 \\
SegFormer-B0 & 2021 & NeurIPS & Multi-sample & \textbf{74.13}\,/\, \textbf{22.12} & 71.92\,/\, \pscore{PLight}{7.67} & 63.20\,/\, \pscore{PStrong}{4.08}\textsuperscript{$\downarrow$} & \pscore{PStrong}{55.49}\textsuperscript{$\downarrow$}\,/\, \pscore{PStrong}{2.92}\textsuperscript{$\downarrow$} & \pscore{PStrong}{56.94}\textsuperscript{$\downarrow$}\,/\, \pscore{PStrong}{3.58}\textsuperscript{$\downarrow$} & 44.08\,/\, \pscore{PStrong}{3.66}\textsuperscript{$\downarrow$} \\
DRA\textsuperscript{\textdagger} & 2022 & CVPR & Few-shot & \textbf{85.57}\,/\, \textbf{15.06} & \pscore{PStrong}{37.68}\textsuperscript{$\downarrow$}\,/\, 3.55 & \pscore{PStrong}{36.56}\textsuperscript{$\downarrow$}\,/\, 2.66 & \pscore{PStrong}{40.23}\textsuperscript{$\downarrow$}\,/\, 2.69 & \pscore{PStrong}{22.74}\textsuperscript{$\downarrow$}\,/\, 2.53 & 84.74\,/\, 9.80 \\
SegNeXt-T & 2022 & NeurIPS & Multi-sample & \textbf{74.36}\,/\, \textbf{20.70} & 67.72\,/\, \pscore{PLight}{7.72} & 61.81\,/\, 7.16 & 56.49\,/\, \pscore{PStrong}{5.54}\textsuperscript{$\downarrow$} & \pscore{PStrong}{48.11}\textsuperscript{$\downarrow$}\,/\, \pscore{PStrong}{3.67}\textsuperscript{$\downarrow$} & 65.71\,/\, \pscore{PStrong}{4.45}\textsuperscript{$\downarrow$} \\
BGAD & 2023 & CVPR & Few-shot & \textbf{81.91}\,/\, \textbf{30.34} & 78.69\,/\, \pscore{PMiddle}{25.82}\textsuperscript{$\downarrow$} & 77.17\,/\, 26.82 & 78.78\,/\, \pscore{PStrong}{27.93}\textsuperscript{$\downarrow$} & 75.56\,/\, \pscore{PStrong}{24.24}\textsuperscript{$\downarrow$} & 76.44\,/\, \pscore{PStrong}{23.51}\textsuperscript{$\downarrow$} \\
DeSTSeg\textsuperscript{\textdaggerdbl} & 2023 & CVPR & Few-shot & 72.79\,/\, \textbf{23.18} & 64.68\,/\, \pscore{PMiddle}{14.94}\textsuperscript{$\downarrow$} & 57.18\,/\, 4.19 & 58.81\,/\, 9.96 & \pscore{PStrong}{25.72}\textsuperscript{$\downarrow$}\,/\, 2.34 & \textbf{86.68}\,/\, 8.13 \\
AHL\textsuperscript{\textdaggerdbl} & 2024 & CVPR & Few-shot & \textbf{87.71}\,/\, 17.22 & 64.30\,/\, \pscore{PMiddle}{9.85}\textsuperscript{$\downarrow$} & \pscore{PStrong}{62.20}\textsuperscript{$\downarrow$}\,/\, 7.01 & 61.09\,/\, \pscore{PStrong}{6.47}\textsuperscript{$\downarrow$} & \pscore{PStrong}{57.94}\textsuperscript{$\downarrow$}\,/\, \pscore{PStrong}{6.00}\textsuperscript{$\downarrow$} & 87.34\,/\, \textbf{17.95} \\
RealNet\textsuperscript{\textdaggerdbl} & 2024 & CVPR & Few-shot & \textbf{86.49}\,/\, \textbf{41.13} & 53.66\,/\, \pscore{PStrong}{11.25}\textsuperscript{$\downarrow$} & 52.66\,/\, \pscore{PStrong}{5.17}\textsuperscript{$\downarrow$} & \pscore{PMiddle}{64.77}\textsuperscript{$\downarrow$}\,/\, \pscore{PStrong}{14.72}\textsuperscript{$\downarrow$} & \pscore{PStrong}{26.69}\textsuperscript{$\downarrow$}\,/\, \pscore{PStrong}{2.35}\textsuperscript{$\downarrow$} & 77.65\,/\, \pscore{PStrong}{5.28}\textsuperscript{$\downarrow$} \\
DPDL\textsuperscript{\textdaggerdbl} & 2025 & CVPR & Few-shot & \textbf{91.52}\,/\, \textbf{28.72} & \pscore{PStrong}{66.58}\textsuperscript{$\downarrow$}\,/\, \pscore{PStrong}{7.34}\textsuperscript{$\downarrow$} & 60.87\,/\, 11.26 & \pscore{PStrong}{64.56}\textsuperscript{$\downarrow$}\,/\, \pscore{PLight}{7.48} & \pscore{PMiddle}{51.08}\textsuperscript{$\downarrow$}\,/\, \pscore{PStrong}{4.15}\textsuperscript{$\downarrow$} & 87.72\,/\, 25.53 \\
NAGL & 2025 & NeurIPS & Frozen & 94.87\,/\, 60.49 & 94.67\,/\, 60.49 & \textbf{95.25}\,/\, 60.51 & 94.78\,/\, \textbf{60.53} & 95.14\,/\, 60.43 & 94.46\,/\, 60.02 \\
U-KAN & 2025 & AAAI & Multi-sample & \textbf{77.65}\,/\, \textbf{21.53} & 63.86\,/\, 6.44 & 52.47\,/\, 5.87 & \pscore{PStrong}{59.48}\textsuperscript{$\downarrow$}\,/\, 4.37 & 50.11\,/\, 3.99 & 57.11\,/\, 3.36 \\
ArcAD & 2026 & ECCV & Few-shot & \textbf{94.31}\,/\, \textbf{52.35} & 88.50\,/\, \pscore{PLight}{35.53} & \pscore{PStrong}{87.18}\textsuperscript{$\downarrow$}\,/\, \pscore{PStrong}{29.29}\textsuperscript{$\downarrow$} & 88.32\,/\, 43.25 & \pscore{PStrong}{62.67}\textsuperscript{$\downarrow$}\,/\, \pscore{PStrong}{6.54}\textsuperscript{$\downarrow$} & 91.14\,/\, 39.88 \\
IDEAL & 2026 & NeurIPS & Frozen & \textbf{92.52}\,/\, \textbf{64.98} & 91.92\,/\, 61.76 & 91.52\,/\, 62.80 & 91.85\,/\, 62.01 & 91.95\,/\, 61.34 & 91.31\,/\, \pscore{PStrong}{60.27}\textsuperscript{$\downarrow$} \\
\bottomrule
\end{tabular*}
\end{table*}

\begin{table*}[!htbp]
\centering
\caption{MPDD. Mean image AUROC / pixel AP (\%) over three seeds. The test split contains 356 images, including 180 real anomalous images. \pbandlegend{} Arrows mark significant changes ($p\leq0.05$).}
\label{tab:mpdd}
\scriptsize
\renewcommand{\arraystretch}{1.13}
\setlength{\tabcolsep}{3pt}
\begin{tabular*}{\textwidth}{@{\extracolsep{\fill}}lrllcccccc@{}}
\toprule
Method & Year & Venue & Setup & Real & Procedural & \shortstack{Normal\\texture} & \shortstack{Real appearance\\transfer} & \shortstack{Mask\\only} & \shortstack{Black\\occlusion} \\
\midrule
U-Net & 2015 & MICCAI & Multi-sample & 52.24\,/\, \textbf{15.99} & 37.10\,/\, 4.63 & 32.96\,/\, 4.79 & 44.49\,/\, 10.20 & 43.29\,/\, 4.90 & \textbf{65.95}\,/\, 13.80 \\
DeepLabv3+ & 2018 & ECCV & Multi-sample & 66.83\,/\, \textbf{17.90} & 61.92\,/\, 9.01 & 52.47\,/\, 9.28 & 60.26\,/\, 11.78 & 49.46\,/\, 5.10 & \textbf{68.38}\,/\, 7.83 \\
DevNet & 2019 & KDD & Few-shot & \textbf{81.37}\,/\, \textbf{12.29} & \pscore{PStrong}{58.43}\textsuperscript{$\downarrow$}\,/\, 6.12 & \pscore{PStrong}{56.61}\textsuperscript{$\downarrow$}\,/\, 5.54 & \pscore{PMiddle}{57.80}\textsuperscript{$\downarrow$}\,/\, 6.43 & \pscore{PStrong}{57.22}\textsuperscript{$\downarrow$}\,/\, 5.72 & \pscore{PStrong}{58.59}\textsuperscript{$\downarrow$}\,/\, 6.84 \\
FCDD & 2021 & ICLR & Few-shot & \textbf{82.90}\,/\, \textbf{34.76} & \pscore{PStrong}{59.24}\textsuperscript{$\downarrow$}\,/\, \pscore{PMiddle}{9.63}\textsuperscript{$\downarrow$} & \pscore{PStrong}{53.10}\textsuperscript{$\downarrow$}\,/\, \pscore{PMiddle}{10.08}\textsuperscript{$\downarrow$} & \pscore{PStrong}{63.66}\textsuperscript{$\downarrow$}\,/\, \pscore{PStrong}{24.08}\textsuperscript{$\downarrow$} & \pscore{PStrong}{43.36}\textsuperscript{$\downarrow$}\,/\, \pscore{PLight}{5.46} & \pscore{PStrong}{63.90}\textsuperscript{$\downarrow$}\,/\, \pscore{PMiddle}{14.61}\textsuperscript{$\downarrow$} \\
SegFormer-B0 & 2021 & NeurIPS & Multi-sample & 58.03\,/\, \textbf{16.94} & 37.84\,/\, 5.84 & 42.34\,/\, 8.56 & 47.93\,/\, 14.83 & 36.61\,/\, 5.23 & \textbf{61.91}\,/\, 13.77 \\
DRA\textsuperscript{\textdagger} & 2022 & CVPR & Few-shot & \textbf{83.23}\,/\, \textbf{9.27} & \pscore{PStrong}{64.16}\textsuperscript{$\downarrow$}\,/\, 2.80 & \pscore{PStrong}{62.69}\textsuperscript{$\downarrow$}\,/\, 3.10 & \pscore{PStrong}{65.68}\textsuperscript{$\downarrow$}\,/\, 3.60 & \pscore{PStrong}{60.09}\textsuperscript{$\downarrow$}\,/\, 3.25 & \pscore{PStrong}{64.02}\textsuperscript{$\downarrow$}\,/\, 2.73 \\
SegNeXt-T & 2022 & NeurIPS & Multi-sample & \textbf{66.41}\,/\, \textbf{21.28} & \pscore{PMiddle}{37.26}\textsuperscript{$\downarrow$}\,/\, 6.98 & 47.36\,/\, 12.92 & 46.07\,/\, \pscore{PMiddle}{14.14}\textsuperscript{$\downarrow$} & 38.98\,/\, 4.90 & 64.76\,/\, \pscore{PStrong}{12.27}\textsuperscript{$\downarrow$} \\
BGAD & 2023 & CVPR & Few-shot & \textbf{64.25}\,/\, \textbf{16.08} & \pscore{PStrong}{55.08}\textsuperscript{$\downarrow$}\,/\, 12.18 & \pscore{PStrong}{54.96}\textsuperscript{$\downarrow$}\,/\, 12.13 & \pscore{PMiddle}{56.33}\textsuperscript{$\downarrow$}\,/\, 13.38 & \pscore{PStrong}{54.49}\textsuperscript{$\downarrow$}\,/\, 11.74 & \pscore{PMiddle}{55.83}\textsuperscript{$\downarrow$}\,/\, 12.63 \\
DeSTSeg\textsuperscript{\textdaggerdbl} & 2023 & CVPR & Few-shot & \textbf{70.17}\,/\, \textbf{24.95} & \pscore{PStrong}{39.55}\textsuperscript{$\downarrow$}\,/\, 5.43 & 43.78\,/\, 6.48 & \pscore{PLight}{47.69}\,/\, 8.66 & 40.35\,/\, 3.92 & \pscore{PStrong}{50.43}\textsuperscript{$\downarrow$}\,/\, 8.57 \\
AHL\textsuperscript{\textdaggerdbl} & 2024 & CVPR & Few-shot & \textbf{77.88}\,/\, \textbf{13.17} & \pscore{PStrong}{62.42}\textsuperscript{$\downarrow$}\,/\, 6.98 & \pscore{PMiddle}{63.78}\textsuperscript{$\downarrow$}\,/\, 6.36 & \pscore{PMiddle}{64.20}\textsuperscript{$\downarrow$}\,/\, 7.66 & \pscore{PStrong}{61.53}\textsuperscript{$\downarrow$}\,/\, 5.43 & \pscore{PStrong}{62.40}\textsuperscript{$\downarrow$}\,/\, 7.25 \\
RealNet\textsuperscript{\textdaggerdbl} & 2024 & CVPR & Few-shot & \textbf{80.90}\,/\, \textbf{26.20} & \pscore{PStrong}{58.50}\textsuperscript{$\downarrow$}\,/\, \pscore{PMiddle}{7.15}\textsuperscript{$\downarrow$} & \pscore{PStrong}{49.20}\textsuperscript{$\downarrow$}\,/\, \pscore{PMiddle}{8.80}\textsuperscript{$\downarrow$} & \pscore{PLight}{60.68}\,/\, \pscore{PMiddle}{11.33}\textsuperscript{$\downarrow$} & \pscore{PStrong}{50.00}\textsuperscript{$\downarrow$}\,/\, 4.29 & \pscore{PStrong}{57.78}\textsuperscript{$\downarrow$}\,/\, 6.34 \\
DPDL\textsuperscript{\textdaggerdbl} & 2025 & CVPR & Few-shot & \textbf{87.65}\,/\, \textbf{14.25} & \pscore{PStrong}{59.88}\textsuperscript{$\downarrow$}\,/\, 4.54 & \pscore{PStrong}{58.09}\textsuperscript{$\downarrow$}\,/\, 4.60 & \pscore{PMiddle}{64.39}\textsuperscript{$\downarrow$}\,/\, 12.26 & \pscore{PStrong}{55.73}\textsuperscript{$\downarrow$}\,/\, 2.44 & \pscore{PMiddle}{68.25}\textsuperscript{$\downarrow$}\,/\, 5.95 \\
NAGL & 2025 & NeurIPS & Frozen & 74.60\,/\, 32.42 & 75.18\,/\, 32.70 & 74.52\,/\, 33.20 & \textbf{75.92}\,/\, \textbf{33.46} & 75.13\,/\, 33.22 & 74.54\,/\, 32.94 \\
U-KAN & 2025 & AAAI & Multi-sample & \textbf{61.65}\,/\, \textbf{19.81} & 45.06\,/\, 7.13 & 48.85\,/\, 6.38 & 50.62\,/\, 11.50 & 48.12\,/\, 5.41 & 60.98\,/\, 11.22 \\
ArcAD & 2026 & ECCV & Few-shot & \textbf{87.99}\,/\, \textbf{33.78} & \pscore{PStrong}{60.43}\textsuperscript{$\downarrow$}\,/\, \pscore{PStrong}{9.45}\textsuperscript{$\downarrow$} & \pscore{PStrong}{57.75}\textsuperscript{$\downarrow$}\,/\, \pscore{PStrong}{13.32}\textsuperscript{$\downarrow$} & \pscore{PMiddle}{64.46}\textsuperscript{$\downarrow$}\,/\, \pscore{PMiddle}{20.81}\textsuperscript{$\downarrow$} & \pscore{PStrong}{53.30}\textsuperscript{$\downarrow$}\,/\, \pscore{PStrong}{6.64}\textsuperscript{$\downarrow$} & \pscore{PStrong}{71.94}\textsuperscript{$\downarrow$}\,/\, \pscore{PMiddle}{16.22}\textsuperscript{$\downarrow$} \\
IDEAL & 2026 & NeurIPS & Frozen & \textbf{73.64}\,/\, \textbf{34.31} & 72.50\,/\, 32.24 & 72.44\,/\, 32.07 & 73.49\,/\, 33.04 & 72.35\,/\, 32.19 & 72.15\,/\, 31.61 \\
\bottomrule
\end{tabular*}
\end{table*}

\begin{table*}[!htbp]
\centering
\caption{MTD. Mean image AUROC / pixel AP (\%) over three seeds. The test split contains 418 images, including 368 real anomalous images. \pbandlegend{} Arrows mark significant changes ($p\leq0.05$).}
\label{tab:mtd}
\scriptsize
\renewcommand{\arraystretch}{1.13}
\setlength{\tabcolsep}{3pt}
\begin{tabular*}{\textwidth}{@{\extracolsep{\fill}}lrllcccccc@{}}
\toprule
Method & Year & Venue & Setup & Real & Procedural & \shortstack{Normal\\texture} & \shortstack{Real appearance\\transfer} & \shortstack{Mask\\only} & \shortstack{Black\\occlusion} \\
\midrule
U-Net & 2015 & MICCAI & Multi-sample & 55.13\,/\, \textbf{13.86} & 62.03\,/\, 9.76 & \textbf{65.11}\,/\, 10.54 & \textbf{65.11}\,/\, 12.87 & 46.14\,/\, 8.10 & 56.81\,/\, 8.81 \\
DeepLabv3+ & 2018 & ECCV & Multi-sample & 51.93\,/\, 12.79 & 55.55\,/\, 10.80 & 52.11\,/\, 12.81 & \textbf{60.81}\,/\, \textbf{14.45} & 47.96\,/\, 7.67 & 60.32\,/\, 10.10 \\
DevNet & 2019 & KDD & Few-shot & \textbf{73.45}\,/\, 10.43 & \pscore{PMiddle}{57.03}\textsuperscript{$\downarrow$}\,/\, \pscore{PLight}{\textbf{15.42}} & 66.59\,/\, 11.69 & 65.36\,/\, 12.50 & \pscore{PMiddle}{52.72}\textsuperscript{$\downarrow$}\,/\, 13.37 & 73.08\,/\, 12.09 \\
FCDD & 2021 & ICLR & Few-shot & 73.93\,/\, 15.32 & 76.90\,/\, \pscore{PStrong}{\textbf{20.59}}\textsuperscript{$\uparrow$} & 68.62\,/\, 14.88 & 76.81\,/\, 13.89 & \pscore{PMiddle}{55.81}\textsuperscript{$\downarrow$}\,/\, \pscore{PStrong}{8.87}\textsuperscript{$\downarrow$} & \textbf{77.81}\,/\, 14.66 \\
SegFormer-B0 & 2021 & NeurIPS & Multi-sample & 46.70\,/\, \textbf{11.25} & 56.17\,/\, 10.94 & 51.83\,/\, 9.20 & 53.64\,/\, 9.64 & 47.32\,/\, 8.12 & \textbf{58.70}\,/\, 11.15 \\
DRA\textsuperscript{\textdagger} & 2022 & CVPR & Few-shot & 58.23\,/\, 7.66 & \pscore{PMiddle}{44.44}\textsuperscript{$\downarrow$}\,/\, 9.36 & 46.56\,/\, 7.44 & 48.27\,/\, 7.96 & \pscore{PStrong}{40.20}\textsuperscript{$\downarrow$}\,/\, 7.77 & \textbf{58.89}\,/\, \textbf{10.28} \\
SegNeXt-T & 2022 & NeurIPS & Multi-sample & 51.50\,/\, \textbf{13.34} & 59.05\,/\, \pscore{PLight}{9.19} & 53.01\,/\, 9.12 & 56.38\,/\, 10.00 & 48.74\,/\, 8.42 & \textbf{64.38}\,/\, 9.92 \\
BGAD & 2023 & CVPR & Few-shot & 55.91\,/\, 14.75 & 55.05\,/\, \textbf{14.88} & 56.50\,/\, \pscore{PMiddle}{14.33}\textsuperscript{$\downarrow$} & \textbf{56.94}\,/\, 14.57 & 54.24\,/\, \pscore{PStrong}{13.99}\textsuperscript{$\downarrow$} & 56.93\,/\, 14.63 \\
DeSTSeg\textsuperscript{\textdaggerdbl} & 2023 & CVPR & Few-shot & 62.45\,/\, 18.34 & \textbf{63.43}\,/\, \textbf{18.70} & 63.31\,/\, \pscore{PLight}{15.63} & 62.35\,/\, \pscore{PStrong}{14.79}\textsuperscript{$\downarrow$} & 46.02\,/\, \pscore{PStrong}{7.12}\textsuperscript{$\downarrow$} & 60.26\,/\, \pscore{PStrong}{10.12}\textsuperscript{$\downarrow$} \\
AHL\textsuperscript{\textdaggerdbl} & 2024 & CVPR & Few-shot & \textbf{72.61}\,/\, 9.40 & \pscore{PStrong}{56.43}\textsuperscript{$\downarrow$}\,/\, \pscore{PStrong}{\textbf{14.63}}\textsuperscript{$\uparrow$} & 64.13\,/\, 10.95 & 64.98\,/\, 12.29 & \pscore{PMiddle}{51.05}\textsuperscript{$\downarrow$}\,/\, 12.07 & 72.01\,/\, \pscore{PStrong}{13.10}\textsuperscript{$\uparrow$} \\
RealNet\textsuperscript{\textdaggerdbl} & 2024 & CVPR & Few-shot & 59.65\,/\, \textbf{13.52} & 57.15\,/\, \pscore{PMiddle}{11.42}\textsuperscript{$\downarrow$} & \pscore{PLight}{\textbf{69.35}}\,/\, \pscore{PLight}{11.12} & 64.52\,/\, 11.78 & 47.51\,/\, \pscore{PStrong}{6.73}\textsuperscript{$\downarrow$} & 50.85\,/\, \pscore{PStrong}{8.48}\textsuperscript{$\downarrow$} \\
DPDL\textsuperscript{\textdaggerdbl} & 2025 & CVPR & Few-shot & 55.32\,/\, 6.70 & 50.35\,/\, 8.39 & 50.37\,/\, 7.40 & 50.89\,/\, 7.38 & 48.83\,/\, 6.95 & \textbf{56.69}\,/\, \textbf{8.60} \\
NAGL & 2025 & NeurIPS & Frozen & 82.96\,/\, 30.98 & 82.68\,/\, 30.97 & 82.61\,/\, 31.10 & 82.65\,/\, 30.92 & 81.76\,/\, 31.00 & \textbf{83.30}\,/\, \textbf{31.10} \\
U-KAN & 2025 & AAAI & Multi-sample & 58.87\,/\, \textbf{16.07} & 61.95\,/\, 10.78 & 61.76\,/\, 13.56 & \textbf{64.12}\,/\, 14.78 & 49.20\,/\, 8.06 & 53.83\,/\, 8.39 \\
ArcAD & 2026 & ECCV & Few-shot & 70.62\,/\, 11.94 & 69.18\,/\, \pscore{PStrong}{\textbf{19.95}}\textsuperscript{$\uparrow$} & 66.87\,/\, 13.47 & 69.05\,/\, 11.73 & \pscore{PStrong}{45.79}\textsuperscript{$\downarrow$}\,/\, \pscore{PStrong}{7.30}\textsuperscript{$\downarrow$} & \textbf{73.23}\,/\, \pscore{PStrong}{16.45}\textsuperscript{$\uparrow$} \\
IDEAL & 2026 & NeurIPS & Frozen & \textbf{81.37}\,/\, 28.07 & 80.53\,/\, \textbf{29.14} & 80.56\,/\, 28.64 & 80.93\,/\, 28.69 & 80.20\,/\, 28.26 & 79.95\,/\, 28.64 \\
\bottomrule
\end{tabular*}
\end{table*}

\begin{table*}[!htbp]
\centering
\caption{Severstal. Mean image AUROC / pixel AP (\%) over three seeds. The test split contains 2,200 images, including 1,100 real anomalous images. \pbandlegend{} Arrows mark significant changes ($p\leq0.05$).}
\label{tab:severstal}
\scriptsize
\renewcommand{\arraystretch}{1.13}
\setlength{\tabcolsep}{3pt}
\begin{tabular*}{\textwidth}{@{\extracolsep{\fill}}lrllcccccc@{}}
\toprule
Method & Year & Venue & Setup & Real & Procedural & \shortstack{Normal\\texture} & \shortstack{Real appearance\\transfer} & \shortstack{Mask\\only} & \shortstack{Black\\occlusion} \\
\midrule
U-Net & 2015 & MICCAI & Multi-sample & \textbf{65.42}\,/\, \textbf{33.35} & \pscore{PStrong}{57.21}\textsuperscript{$\downarrow$}\,/\, \pscore{PStrong}{5.90}\textsuperscript{$\downarrow$} & \pscore{PStrong}{58.30}\textsuperscript{$\downarrow$}\,/\, \pscore{PStrong}{12.54}\textsuperscript{$\downarrow$} & 65.21\,/\, \pscore{PStrong}{17.09}\textsuperscript{$\downarrow$} & \pscore{PStrong}{50.25}\textsuperscript{$\downarrow$}\,/\, \pscore{PStrong}{3.99}\textsuperscript{$\downarrow$} & \pscore{PStrong}{46.58}\textsuperscript{$\downarrow$}\,/\, \pscore{PStrong}{3.27}\textsuperscript{$\downarrow$} \\
DeepLabv3+ & 2018 & ECCV & Multi-sample & \textbf{63.30}\,/\, \textbf{25.30} & \pscore{PStrong}{50.94}\textsuperscript{$\downarrow$}\,/\, \pscore{PStrong}{10.31}\textsuperscript{$\downarrow$} & \pscore{PStrong}{59.39}\textsuperscript{$\downarrow$}\,/\, \pscore{PStrong}{15.26}\textsuperscript{$\downarrow$} & \pscore{PMiddle}{58.06}\textsuperscript{$\downarrow$}\,/\, \pscore{PStrong}{15.98}\textsuperscript{$\downarrow$} & \pscore{PStrong}{42.09}\textsuperscript{$\downarrow$}\,/\, \pscore{PStrong}{3.95}\textsuperscript{$\downarrow$} & \pscore{PStrong}{48.63}\textsuperscript{$\downarrow$}\,/\, \pscore{PStrong}{2.92}\textsuperscript{$\downarrow$} \\
DevNet & 2019 & KDD & Few-shot & \textbf{66.37}\,/\, 7.48 & \pscore{PStrong}{53.63}\textsuperscript{$\downarrow$}\,/\, \textbf{8.24} & \pscore{PLight}{58.74}\,/\, 8.06 & \pscore{PLight}{59.10}\,/\, 7.04 & 54.04\,/\, 6.70 & \pscore{PStrong}{52.23}\textsuperscript{$\downarrow$}\,/\, 7.35 \\
FCDD & 2021 & ICLR & Few-shot & 62.26\,/\, \textbf{14.15} & \pscore{PMiddle}{57.18}\textsuperscript{$\downarrow$}\,/\, \pscore{PStrong}{8.88}\textsuperscript{$\downarrow$} & \pscore{PStrong}{56.52}\textsuperscript{$\downarrow$}\,/\, 10.99 & \textbf{62.29}\,/\, 9.96 & 58.18\,/\, \pscore{PStrong}{4.05}\textsuperscript{$\downarrow$} & \pscore{PLight}{53.85}\,/\, \pscore{PStrong}{6.89}\textsuperscript{$\downarrow$} \\
SegFormer-B0 & 2021 & NeurIPS & Multi-sample & \textbf{60.86}\,/\, \textbf{19.32} & \pscore{PStrong}{43.65}\textsuperscript{$\downarrow$}\,/\, \pscore{PStrong}{12.72}\textsuperscript{$\downarrow$} & \pscore{PStrong}{45.57}\textsuperscript{$\downarrow$}\,/\, \pscore{PStrong}{11.17}\textsuperscript{$\downarrow$} & \pscore{PStrong}{42.97}\textsuperscript{$\downarrow$}\,/\, \pscore{PStrong}{11.11}\textsuperscript{$\downarrow$} & \pscore{PStrong}{48.38}\textsuperscript{$\downarrow$}\,/\, \pscore{PStrong}{4.21}\textsuperscript{$\downarrow$} & \pscore{PStrong}{46.11}\textsuperscript{$\downarrow$}\,/\, \pscore{PStrong}{3.53}\textsuperscript{$\downarrow$} \\
DRA\textsuperscript{\textdagger} & 2022 & CVPR & Few-shot & \textbf{76.17}\,/\, \textbf{5.74} & \pscore{PStrong}{61.15}\textsuperscript{$\downarrow$}\,/\, 5.72 & \pscore{PStrong}{61.80}\textsuperscript{$\downarrow$}\,/\, 4.35 & \pscore{PStrong}{60.51}\textsuperscript{$\downarrow$}\,/\, 4.47 & \pscore{PStrong}{55.98}\textsuperscript{$\downarrow$}\,/\, \pscore{PMiddle}{3.74}\textsuperscript{$\downarrow$} & \pscore{PStrong}{59.75}\textsuperscript{$\downarrow$}\,/\, 4.57 \\
SegNeXt-T & 2022 & NeurIPS & Multi-sample & \textbf{65.35}\,/\, \textbf{18.70} & \pscore{PLight}{59.47}\,/\, \pscore{PStrong}{10.31}\textsuperscript{$\downarrow$} & \pscore{PStrong}{58.11}\textsuperscript{$\downarrow$}\,/\, \pscore{PStrong}{12.47}\textsuperscript{$\downarrow$} & 62.56\,/\, \pscore{PStrong}{12.68}\textsuperscript{$\downarrow$} & \pscore{PStrong}{54.78}\textsuperscript{$\downarrow$}\,/\, \pscore{PStrong}{4.16}\textsuperscript{$\downarrow$} & \pscore{PStrong}{51.20}\textsuperscript{$\downarrow$}\,/\, \pscore{PStrong}{3.45}\textsuperscript{$\downarrow$} \\
BGAD & 2023 & CVPR & Few-shot & 51.85\,/\, 6.61 & 52.02\,/\, 6.63 & 52.03\,/\, \textbf{6.65} & 51.81\,/\, 6.60 & 52.08\,/\, \pscore{PStrong}{6.31}\textsuperscript{$\downarrow$} & \textbf{52.49}\,/\, \pscore{PMiddle}{6.33}\textsuperscript{$\downarrow$} \\
DeSTSeg\textsuperscript{\textdaggerdbl} & 2023 & CVPR & Few-shot & \textbf{57.65}\,/\, 10.72 & \pscore{PStrong}{45.86}\textsuperscript{$\downarrow$}\,/\, \pscore{PStrong}{5.79}\textsuperscript{$\downarrow$} & \pscore{PStrong}{51.02}\textsuperscript{$\downarrow$}\,/\, \pscore{PMiddle}{13.79}\textsuperscript{$\uparrow$} & \pscore{PStrong}{47.29}\textsuperscript{$\downarrow$}\,/\, \pscore{PMiddle}{\textbf{14.96}}\textsuperscript{$\uparrow$} & 54.20\,/\, \pscore{PStrong}{3.84}\textsuperscript{$\downarrow$} & \pscore{PStrong}{47.48}\textsuperscript{$\downarrow$}\,/\, \pscore{PStrong}{3.56}\textsuperscript{$\downarrow$} \\
AHL\textsuperscript{\textdaggerdbl} & 2024 & CVPR & Few-shot & \textbf{73.29}\,/\, 9.44 & \pscore{PStrong}{54.85}\textsuperscript{$\downarrow$}\,/\, 8.61 & \pscore{PStrong}{56.72}\textsuperscript{$\downarrow$}\,/\, \textbf{10.34} & \pscore{PStrong}{55.59}\textsuperscript{$\downarrow$}\,/\, 9.18 & \pscore{PStrong}{50.96}\textsuperscript{$\downarrow$}\,/\, \pscore{PStrong}{5.88}\textsuperscript{$\downarrow$} & \pscore{PStrong}{52.23}\textsuperscript{$\downarrow$}\,/\, 7.78 \\
RealNet\textsuperscript{\textdaggerdbl} & 2024 & CVPR & Few-shot & \textbf{63.69}\,/\, 9.58 & \pscore{PStrong}{54.64}\textsuperscript{$\downarrow$}\,/\, \pscore{PStrong}{5.33}\textsuperscript{$\downarrow$} & \pscore{PStrong}{53.54}\textsuperscript{$\downarrow$}\,/\, 10.06 & \pscore{PStrong}{53.09}\textsuperscript{$\downarrow$}\,/\, \textbf{10.43} & \pscore{PStrong}{54.69}\textsuperscript{$\downarrow$}\,/\, \pscore{PStrong}{3.97}\textsuperscript{$\downarrow$} & \pscore{PStrong}{55.87}\textsuperscript{$\downarrow$}\,/\, \pscore{PStrong}{3.64}\textsuperscript{$\downarrow$} \\
DPDL\textsuperscript{\textdaggerdbl} & 2025 & CVPR & Few-shot & \textbf{76.08}\,/\, \textbf{6.86} & \pscore{PStrong}{64.48}\textsuperscript{$\downarrow$}\,/\, 5.59 & \pscore{PStrong}{65.23}\textsuperscript{$\downarrow$}\,/\, 5.03 & \pscore{PStrong}{65.63}\textsuperscript{$\downarrow$}\,/\, \pscore{PStrong}{4.71}\textsuperscript{$\downarrow$} & \pscore{PStrong}{63.39}\textsuperscript{$\downarrow$}\,/\, \pscore{PStrong}{3.40}\textsuperscript{$\downarrow$} & \pscore{PStrong}{60.77}\textsuperscript{$\downarrow$}\,/\, \pscore{PStrong}{4.96}\textsuperscript{$\downarrow$} \\
NAGL & 2025 & NeurIPS & Frozen & 65.29\,/\, \textbf{16.27} & 64.52\,/\, 15.06 & 65.36\,/\, 16.20 & 64.83\,/\, 15.70 & \textbf{65.69}\,/\, \pscore{PStrong}{15.34}\textsuperscript{$\downarrow$} & \pscore{PStrong}{64.14}\textsuperscript{$\downarrow$}\,/\, \pscore{PStrong}{14.88}\textsuperscript{$\downarrow$} \\
U-KAN & 2025 & AAAI & Multi-sample & \textbf{68.49}\,/\, \textbf{33.97} & \pscore{PStrong}{55.87}\textsuperscript{$\downarrow$}\,/\, \pscore{PStrong}{6.44}\textsuperscript{$\downarrow$} & 59.98\,/\, \pscore{PStrong}{14.34}\textsuperscript{$\downarrow$} & 64.86\,/\, \pscore{PStrong}{15.05}\textsuperscript{$\downarrow$} & \pscore{PStrong}{45.04}\textsuperscript{$\downarrow$}\,/\, \pscore{PStrong}{4.24}\textsuperscript{$\downarrow$} & \pscore{PStrong}{47.40}\textsuperscript{$\downarrow$}\,/\, \pscore{PStrong}{3.50}\textsuperscript{$\downarrow$} \\
ArcAD & 2026 & ECCV & Few-shot & \textbf{70.91}\,/\, \textbf{16.04} & \pscore{PStrong}{62.83}\textsuperscript{$\downarrow$}\,/\, \pscore{PStrong}{11.35}\textsuperscript{$\downarrow$} & \pscore{PStrong}{65.06}\textsuperscript{$\downarrow$}\,/\, \pscore{PStrong}{12.81}\textsuperscript{$\downarrow$} & \pscore{PStrong}{63.47}\textsuperscript{$\downarrow$}\,/\, \pscore{PLight}{13.89} & \pscore{PStrong}{64.91}\textsuperscript{$\downarrow$}\,/\, \pscore{PStrong}{5.32}\textsuperscript{$\downarrow$} & \pscore{PStrong}{58.82}\textsuperscript{$\downarrow$}\,/\, \pscore{PStrong}{9.63}\textsuperscript{$\downarrow$} \\
IDEAL & 2026 & NeurIPS & Frozen & 61.49\,/\, \textbf{9.89} & 60.93\,/\, 9.73 & 60.52\,/\, 9.10 & 60.83\,/\, 9.74 & \textbf{61.81}\,/\, \pscore{PMiddle}{9.36}\textsuperscript{$\downarrow$} & 60.34\,/\, 9.10 \\
\bottomrule
\end{tabular*}
\end{table*}

\begin{table*}[!htbp]
\centering
\caption{LIDC-IDRI. Mean image AUROC / pixel AP (\%) over three seeds. The test split contains 702 images, including 658 real anomalous images. \pbandlegend{} Arrows mark significant changes ($p\leq0.05$).}
\label{tab:lidc}
\scriptsize
\renewcommand{\arraystretch}{1.13}
\setlength{\tabcolsep}{3pt}
\begin{tabular*}{\textwidth}{@{\extracolsep{\fill}}lrllcccccc@{}}
\toprule
Method & Year & Venue & Setup & Real & Procedural & \shortstack{Normal\\texture} & \shortstack{Real appearance\\transfer} & \shortstack{Mask\\only} & \shortstack{Black\\occlusion} \\
\midrule
U-Net & 2015 & MICCAI & Multi-sample & 38.04\,/\, \textbf{0.49} & 41.24\,/\, \pscore{PMiddle}{0.40}\textsuperscript{$\downarrow$} & 39.81\,/\, \pscore{PStrong}{0.37}\textsuperscript{$\downarrow$} & \textbf{41.65}\,/\, 0.44 & 40.74\,/\, \pscore{PStrong}{0.38}\textsuperscript{$\downarrow$} & 37.22\,/\, \pscore{PStrong}{0.37}\textsuperscript{$\downarrow$} \\
DeepLabv3+ & 2018 & ECCV & Multi-sample & \textbf{56.80}\,/\, \textbf{0.46} & 50.58\,/\, 0.30 & 51.24\,/\, 0.25 & 53.28\,/\, 0.28 & 48.80\,/\, 0.21 & 46.73\,/\, 0.29 \\
DevNet & 2019 & KDD & Few-shot & \textbf{65.03}\,/\, 0.22 & 58.72\,/\, 0.23 & 60.81\,/\, 0.24 & 58.40\,/\, \textbf{0.25} & 52.55\,/\, 0.21 & 61.97\,/\, 0.23 \\
FCDD & 2021 & ICLR & Few-shot & 42.89\,/\, 0.56 & 44.39\,/\, 0.53 & 39.37\,/\, 0.48 & \textbf{50.66}\,/\, \textbf{1.02} & 39.26\,/\, 0.46 & 49.08\,/\, 0.68 \\
SegFormer-B0 & 2021 & NeurIPS & Multi-sample & 42.99\,/\, \textbf{3.33} & 44.66\,/\, \pscore{PLight}{0.36} & 45.23\,/\, 0.36 & 41.98\,/\, 0.76 & 45.24\,/\, 0.35 & \textbf{47.35}\,/\, 0.33 \\
DRA\textsuperscript{\textdagger} & 2022 & CVPR & Few-shot & \textbf{67.16}\,/\, 0.19 & \pscore{PStrong}{51.53}\textsuperscript{$\downarrow$}\,/\, 0.18 & \pscore{PMiddle}{52.02}\textsuperscript{$\downarrow$}\,/\, 0.18 & \pscore{PLight}{52.83}\,/\, 0.18 & \pscore{PMiddle}{51.52}\textsuperscript{$\downarrow$}\,/\, 0.18 & 55.44\,/\, \textbf{0.19} \\
SegNeXt-T & 2022 & NeurIPS & Multi-sample & \textbf{59.75}\,/\, \textbf{1.11} & \pscore{PLight}{45.77}\,/\, \pscore{PMiddle}{0.18}\textsuperscript{$\downarrow$} & 44.51\,/\, 0.18 & 47.21\,/\, 0.36 & 43.86\,/\, 0.17 & 44.60\,/\, 0.16 \\
BGAD & 2023 & CVPR & Few-shot & 59.72\,/\, 0.74 & 61.12\,/\, 0.66 & 60.11\,/\, \pscore{PLight}{0.63} & \pscore{PLight}{\textbf{63.06}}\,/\, \pscore{PMiddle}{\textbf{0.89}}\textsuperscript{$\uparrow$} & 60.05\,/\, \pscore{PMiddle}{0.63}\textsuperscript{$\downarrow$} & 62.21\,/\, 0.68 \\
DeSTSeg\textsuperscript{\textdaggerdbl} & 2023 & CVPR & Few-shot & 52.20\,/\, \textbf{0.15} & 55.89\,/\, \pscore{PMiddle}{0.14}\textsuperscript{$\downarrow$} & 54.05\,/\, \pscore{PMiddle}{0.14}\textsuperscript{$\downarrow$} & 55.22\,/\, \pscore{PLight}{0.14} & 53.68\,/\, \pscore{PMiddle}{0.14}\textsuperscript{$\downarrow$} & \textbf{56.53}\,/\, \pscore{PLight}{0.14} \\
EGE-UNet\textsuperscript{M} & 2023 & MICCAI & Multi-sample & \textbf{54.46}\,/\, \textbf{0.13} & 49.64\,/\, \textbf{0.13} & 43.85\,/\, \textbf{0.13} & 50.51\,/\, 0.12 & 47.26\,/\, \textbf{0.13} & 43.69\,/\, 0.13 \\
AHL\textsuperscript{\textdaggerdbl} & 2024 & CVPR & Few-shot & \textbf{68.49}\,/\, 0.20 & 59.04\,/\, 0.22 & 58.15\,/\, 0.23 & 57.43\,/\, 0.23 & 59.40\,/\, \textbf{0.23} & 59.07\,/\, 0.22 \\
RealNet\textsuperscript{\textdaggerdbl} & 2024 & CVPR & Few-shot & 37.73\,/\, 0.10 & 40.81\,/\, \textbf{0.10} & \textbf{42.61}\,/\, 0.10 & 38.14\,/\, \pscore{PStrong}{0.09}\textsuperscript{$\downarrow$} & 41.82\,/\, 0.10 & 39.95\,/\, 0.10 \\
DPDL\textsuperscript{\textdaggerdbl} & 2025 & CVPR & Few-shot & \textbf{62.06}\,/\, 0.13 & 56.91\,/\, 0.15 & 55.45\,/\, 0.17 & 59.06\,/\, \textbf{0.17} & 57.63\,/\, 0.16 & 57.30\,/\, 0.16 \\
U-KAN\textsuperscript{M} & 2025 & AAAI & Multi-sample & 49.07\,/\, \textbf{0.62} & \textbf{54.75}\,/\, 0.21 & 51.95\,/\, 0.21 & 49.61\,/\, 0.34 & 48.17\,/\, 0.23 & 48.22\,/\, 0.23 \\
ArcAD & 2026 & ECCV & Few-shot & 69.31\,/\, \textbf{0.91} & 71.33\,/\, 0.64 & 65.29\,/\, 0.62 & 64.56\,/\, 0.85 & 65.24\,/\, 0.65 & \textbf{74.20}\,/\, 0.61 \\
IDEAL & 2026 & NeurIPS & Frozen & \textbf{78.06}\,/\, 1.49 & 74.77\,/\, 1.37 & 75.90\,/\, 1.43 & 75.50\,/\, \textbf{1.53} & 75.70\,/\, 1.40 & 76.28\,/\, 1.41 \\
SimpleUNet\textsuperscript{M} & 2026 & ESWA & Multi-sample & 47.23\,/\, \textbf{0.32} & 46.31\,/\, 0.20 & 46.69\,/\, 0.23 & 47.37\,/\, 0.24 & 47.49\,/\, 0.24 & \textbf{47.73}\,/\, 0.27 \\
\bottomrule
\end{tabular*}
\end{table*}
\FloatBarrier

\section{Localization Endpoints and Paired Inference}
\label{sec:supp-inference}

\subsection{Additional Localization Endpoints}

The primary metrics are image-level AUROC and pixel-level AP. The full tables also report image-level AP, pixel-level AUROC and AU-PRO where available. Pixel scores are evaluated on a $128\times128$ grid with 1,024 score bins. Evaluation resamples score maps to this grid and preserves annotated foreground regions when downsampling the masks. AU-PRO measures the average fraction of each connected annotated region recovered while the false-positive rate varies from 0 to 0.30. The area under this curve is divided by 0.30. The full-image metrics include background pixels from positive and negative images. LiTS additionally reports liver-region Pixel AUROC, Pixel AP, and AU-PRO using the archived liver annotations to define eligible background pixels.

Pixel AP depends on annotated pixel prevalence. Table~\ref{tab:supp-localization} reports absolute pixel AP and AU-PRO on the full test splits. Within each dataset and training regime, we average three paired seeds per method and then take the median across methods with direct anomaly-score maps. For individual test images, we use raw scores on the evaluation grid. The top-$K$ overlap measures the fraction of the annotated region recovered by the $K$ highest-scoring pixels, where $K$ equals the annotated area. We average over tied choices at the cutoff.

\begin{table*}[!htbp]
\centering
\caption{Median pixel AP / AU-PRO (\%) per dataset and training regime. We average scores over three seeds per method, then take the median across methods with direct anomaly maps.}
\label{tab:supp-localization}
\scriptsize
\renewcommand{\arraystretch}{1.13}
\setlength{\tabcolsep}{3pt}
\begin{tabular*}{\textwidth}{@{\extracolsep{\fill}}llrcccccc@{}}
\toprule
Dataset & Setup & Methods & Real & Procedural & \shortstack{Normal\\texture} & \shortstack{Real appearance\\transfer} & \shortstack{Mask\\only} & \shortstack{Black\\occlusion} \\
\midrule
MVTec AD & Few-shot & 8 & 30.44 / 66.19 & 19.91 / 53.00 & 20.57 / 58.99 & 24.27 / 61.33 & 7.48 / 33.04 & 16.26 / 47.77 \\
MVTec AD & Multi-sample & 5 & 12.21 / 41.33 & 8.69 / 34.40 & 8.51 / 37.46 & 11.35 / 37.73 & 6.43 / 31.23 & 6.18 / 25.95 \\
BTAD & Few-shot & 8 & 29.53 / 67.35 & 13.10 / 34.66 & 9.71 / 29.47 & 12.34 / 32.85 & 5.07 / 19.35 & 20.73 / 52.62 \\
BTAD & Multi-sample & 5 & 20.70 / 45.63 & 6.77 / 26.08 & 4.92 / 21.47 & 3.94 / 18.86 & 3.67 / 16.84 & 3.66 / 12.89 \\
VisA & Few-shot & 8 & 14.10 / 61.15 & 6.19 / 45.92 & 5.89 / 46.34 & 8.20 / 47.29 & 4.18 / 42.30 & 6.47 / 42.43 \\
VisA & Multi-sample & 5 & 5.70 / 57.04 & 3.04 / 52.17 & 3.71 / 52.26 & 4.46 / 53.85 & 3.09 / 51.86 & 1.79 / 23.84 \\
MPDD & Few-shot & 8 & 20.51 / 77.46 & 7.06 / 57.42 & 7.64 / 54.37 & 11.79 / 58.53 & 5.44 / 46.23 & 7.91 / 47.66 \\
MPDD & Multi-sample & 5 & 17.90 / 58.30 & 6.98 / 46.74 & 8.56 / 46.71 & 11.78 / 46.81 & 5.10 / 41.96 & 12.27 / 35.59 \\
MTD & Few-shot & 8 & 12.73 / 61.64 & 15.15 / 59.29 & 12.58 / 51.09 & 12.39 / 60.60 & 8.09 / 17.04 & 12.59 / 40.96 \\
MTD & Multi-sample & 5 & 13.34 / 38.02 & 10.78 / 30.44 & 10.54 / 29.26 & 12.87 / 38.80 & 8.10 / 10.90 & 9.92 / 34.16 \\
Severstal & Few-shot & 8 & 9.51 / 31.68 & 7.43 / 21.54 & 10.20 / 24.20 & 9.57 / 23.92 & 4.68 / 15.99 & 6.61 / 18.42 \\
Severstal & Multi-sample & 5 & 25.30 / 52.90 & 10.31 / 25.23 & 12.54 / 33.24 & 15.05 / 28.63 & 4.16 / 18.26 & 3.45 / 9.76 \\
KolektorSDD2 & Few-shot & 8 & 30.84 / 85.54 & 19.74 / 80.15 & 4.91 / 46.49 & 22.98 / 84.25 & 2.72 / 38.85 & 14.18 / 68.77 \\
KolektorSDD2 & Multi-sample & 5 & 46.11 / 86.77 & 36.49 / 74.18 & 31.19 / 74.94 & 35.88 / 78.36 & 0.32 / 11.00 & 8.03 / 43.28 \\
LiTS & Few-shot & 9 & 1.04 / 35.95 & 1.42 / 36.36 & 1.13 / 35.53 & 1.01 / 36.26 & 1.08 / 32.75 & 0.95 / 33.32 \\
LiTS & Multi-sample & 7 & 1.37 / 34.15 & 0.96 / 38.08 & 1.01 / 35.06 & 0.96 / 36.41 & 1.04 / 36.39 & 0.40 / 15.29 \\
LIDC-IDRI & Few-shot & 8 & 0.21 / 24.95 & 0.23 / 26.39 & 0.23 / 27.10 & 0.24 / 26.50 & 0.22 / 26.63 & 0.23 / 26.86 \\
LIDC-IDRI & Multi-sample & 7 & 0.49 / 33.76 & 0.21 / 27.22 & 0.23 / 28.91 & 0.34 / 35.15 & 0.23 / 26.95 & 0.27 / 29.25 \\
PolypGen & Few-shot & 9 & 10.85 / 41.94 & 9.14 / 29.77 & 8.61 / 31.03 & 9.45 / 32.20 & 7.68 / 29.50 & 5.73 / 20.80 \\
PolypGen & Multi-sample & 7 & 9.73 / 29.19 & 9.74 / 24.58 & 10.22 / 26.27 & 9.62 / 25.94 & 9.86 / 21.83 & 4.20 / 10.27 \\
\bottomrule
\end{tabular*}
\end{table*}

\subsection{Resampling and Correction Families}

For a replacement contrast, the point estimate is the mean of the three within-seed differences on the percentage scale. The bootstrap draws 5,000 paired replicates. Each replicate shares its sampled test blocks and seed indices across the conditions in a contrast. MVTec AD, BTAD, VisA, and MPDD use category blocks and an unweighted mean across categories. MTD, Severstal, and KolektorSDD2 use image blocks. LiTS and LIDC-IDRI use patient blocks, and PolypGen uses video blocks. Both conditions use the same sampled test images and seeds.

The null hypothesis for the two-sided paired test is that the score difference is zero. The ten-dataset supervised analysis applies Holm correction to the unadjusted bootstrap $p$-values for each training protocol, method, and metric. The procedural-synthesis contrast across the available datasets constitutes one family. The second family includes all comparisons for the other four replacements across the available datasets. KolektorSDD2's dedicated archive retains its original dataset-specific adjustment. The manuscript tables use the joint ten-dataset correction.

For each of the 825 model--dataset--replacement comparisons, we report the real and pseudo scores, their signed difference, and the Holm-adjusted $p$-value. We summarize these comparisons by method, training regime, dataset, domain, and replacement condition.

For a frozen method, the correction family comprises all 21 pairs of its seven reference conditions within each target and metric. The seven conditions include the normal-only reference. Each method's family is evaluated independently. All reported significance decisions use the adjusted two-sided $p$-value. The condition means and signed differences give the magnitude and direction of the change.

\section{Complementary Experiments}
\label{sec:supp-experiments}

\subsection{Appearance Controls on Matched Normal Images}
\label{sec:supp-appearance}

The main tests compare each substitute with real anomalous examples. An additional comparison between pseudo conditions holds the positive label, normal background and mask geometry fixed. This comparison measures the effect of changing what is visible inside the labeled region.

Comparisons between pseudo-anomaly conditions also use the same normal image and mask. Transferring real defect pixels increases pixel AP over the unedited mask-only image in 65 of 74 four-shot and 41 of 51 multi-sample settings with direct maps and archived pairwise tests. Of these gains, 25 and ten are significant after correction. A procedural edit also raises the point estimate in 65 and 38 settings, respectively. Adding a visible change inside the labeled region often improves localization over mask-only supervision. The size of the improvement depends on the appearance of that change.

For procedural edits and black occlusion on the same normal images, procedural edits yield higher pixel AP point estimates in 51 of 82 four-shot settings and 46 of 56 multi-sample settings. The median paired differences are 0.62 and 1.96~pp, respectively. With four shots, black occlusion yields higher image AUROC in 49 of 82 settings, by a median paired difference of 0.77~pp. In the common industrial cohort, transferring real defect pixels in place of normal texture raises the pixel AP point estimate in 43 of 56 four-shot and 29 of 35 multi-sample settings. The median paired changes are 1.58 and 1.22~pp. These comparisons describe responses to appearance conditional on a fixed mask and background.

\subsection{Frozen Reference Replacement}

IDEAL is evaluated on all ten targets and NAGL on the seven industrial targets \citep{ideal,nagl}. Within each category and reference draw, one normal reference is fixed. One annotated anomaly reference is selected from the paired real and pseudo inputs. The normal-only condition uses the same normal reference with no anomaly reference. MVTec AD uses VisA as its source and the other targets use MVTec AD as their source. IDEAL uses the source checkpoint released by the authors, and NAGL uses its reproduced source head with a frozen image encoder. We keep weights fixed for all target conditions. The two methods share the same industrial reference images and masks. The reference audit records the source checkpoint, test manifest, and all support-image identities for each run.

Among the 35 industrial pseudo-versus-real reference contrasts for each metric, NAGL gives median absolute changes of 0.28 pp in Image AUROC and 0.36 pp in Pixel AP. IDEAL gives median absolute changes of 0.56 and 0.93 pp across the same industrial targets. In its 15 medical comparisons the median absolute pixel AP difference is 0.06 pp.

\subsection{Changing the Normal Reference Image Has a Larger Effect on Image Rankings}
\label{sec:supp-rank}

We match test images across conditions by image ID, category, group, label and seed. We compute Spearman correlations within each category for all test images, for anomalous images alone and for normal images alone. We average first across categories and then across seeds. For the industrial query rankings in the main paper, we take the median over the four alternatives without real defect pixels within each dataset, then the median over the seven datasets. In the normal-only condition, IDEAL and NAGL's image scores differ by at most $3.73\times10^{-7}$ across 23,784 matched industrial query--seed observations, as expected from the shared patch encoder and normal-reference scoring rule.

In a separate experiment, we evaluate all three-by-three combinations of normal and real anomalous reference images within each category. The test image, model weights and number of reference images stay fixed. For each new pairing, we recompute the score using both reference images, including the features of the anomalous image that depend on the normal reference. Across all 17 method--target settings the maximum absolute difference between a score recomputed with the original reference pair and its archived value is $5.38\times10^{-5}$ or less on the unit scale. All within-category rank correlations for the original reference pairs exceed 0.99999.

Table~\ref{tab:donor-uncertainty} reports the rank correlation when the anomalous reference changes minus the rank correlation when the normal reference changes. We keep all nine score columns paired and hold the reference images fixed. For each of 5,000 paired replicates we resample categories on the four multicategory industrial tasks. On the remaining targets we resample images, patients or videos according to the dataset split and recompute Spearman correlations using average ranks for ties. We report 95\% bootstrap percentile confidence intervals. Two-sided centered bootstrap tests use a single Holm correction over all 17 method--target combinations. On BTAD the bootstrap has only three category blocks, limiting the precision of its interval. These intervals reflect variation across test samples for the three fixed reference images of each type.

\begin{table}[!htbp]
\centering
\caption{Test-image rank correlations by dataset. A positive gap means rankings change more when the normal reference image changes. We compute confidence intervals by resampling test blocks with the reference images held fixed. \pbandlegend{}}
\label{tab:donor-uncertainty}
\small
\begin{tabular}{llrrrrr}
\toprule
Method & Target & $\rho$ vary normal & $\rho$ vary anomaly & Gap & 95\% CI & Holm $p$ \\
\midrule
NAGL & MVTec AD & 0.887 & 0.996 & 0.109 & [0.055, 0.186] & \pscore{PMiddle}{0.0116} \\
NAGL & BTAD & 0.825 & 0.996 & 0.172 & [0.011, 0.385] & \pscore{PMiddle}{0.0400} \\
NAGL & VisA & 0.845 & 0.993 & 0.147 & [0.073, 0.241] & \pscore{PStrong}{0.0096} \\
NAGL & MPDD & 0.569 & 0.989 & 0.420 & [0.125, 0.750] & \pscore{PStrong}{0.0096} \\
NAGL & MTD & 0.780 & 0.994 & 0.214 & [0.176, 0.259] & \pscore{PStrong}{0.0034} \\
NAGL & Severstal & 0.888 & 0.995 & 0.107 & [0.098, 0.116] & \pscore{PStrong}{0.0034} \\
NAGL & KolektorSDD2 & 0.844 & 0.997 & 0.153 & [0.134, 0.175] & \pscore{PStrong}{0.0034} \\
\midrule
IDEAL & MVTec AD & 0.893 & 0.992 & 0.098 & [0.055, 0.151] & \pscore{PStrong}{0.0034} \\
IDEAL & BTAD & 0.729 & 0.978 & 0.250 & [0.022, 0.483] & \pscore{PStrong}{0.0034} \\
IDEAL & VisA & 0.852 & 0.973 & 0.121 & [0.073, 0.178] & \pscore{PStrong}{0.0034} \\
IDEAL & MPDD & 0.504 & 0.977 & 0.473 & [0.178, 0.770] & \pscore{PStrong}{0.0060} \\
IDEAL & MTD & 0.718 & 0.965 & 0.246 & [0.207, 0.289] & \pscore{PStrong}{0.0034} \\
IDEAL & Severstal & 0.845 & 0.969 & 0.125 & [0.114, 0.137] & \pscore{PStrong}{0.0034} \\
IDEAL & KolektorSDD2 & 0.680 & 0.986 & 0.305 & [0.274, 0.338] & \pscore{PStrong}{0.0034} \\
IDEAL & LiTS & 0.149 & 0.969 & 0.820 & [0.699, 0.922] & \pscore{PStrong}{0.0034} \\
IDEAL & LIDC-IDRI & 0.593 & 0.972 & 0.379 & [0.341, 0.417] & \pscore{PStrong}{0.0034} \\
IDEAL & PolypGen & 0.711 & 0.979 & 0.268 & [0.189, 0.391] & \pscore{PStrong}{0.0034} \\
\bottomrule
\end{tabular}
\end{table}

\subsection{Normal-Only Controls}

PatchCore fits a normal-feature memory bank and provides an independent normal-only baseline \citep{patchcore}. Its median industrial image AUROC and pixel AP are 81.87\% and 25.98\%, respectively, across seven targets. DeSTSeg and RealNet provide matched normal branches that keep the features learned from normal images and omit the scoring head trained with anomalies. The matched comparison estimates the gain from using the anomaly-supervised branch with either a real anomaly or a procedural pseudo anomaly. The three normal-only training controls cover all ten datasets and three seeds. The IDEAL and NAGL normal-only references form separate inference controls on their respective target sets.

In 20 DeSTSeg and RealNet method--dataset settings, adding the supervised branch raises pixel AP over the normal branch in 16 settings with real training anomalies and nine settings with procedural anomalies. The median changes are $+4.13$ pp and $-0.01$ pp, respectively. These counts record the sign of each point estimate. The main text also reports model-specific effects after recomputing the Holm correction across the ten targets for each method, metric and training condition, including KolektorSDD2. Frozen reference ablations retain the original correction across 21 pairs.

\subsection{Earlier Two-Dataset Studies}

The earlier industrial experiment used separate MVTec AD and VisA splits with 1,680 and 2,126 test images. FCDD and DRA were refitted with one abnormal image per category. IDEAL and NAGL used one normal reference and one abnormal reference per category with the source weights frozen. The earlier study evaluated four pseudo-anomaly conditions, including a random mask and a black occlusion with the same mask. These experiments retain their original input rules, test manifests, and correction families.

The earlier medical study evaluated LiTS and PolypGen with four methods. FPI starts with self-supervised training on normal development images and then adapts its decoder with one annotated abnormal example per condition \citep{fpi}. IDEAL and NAGL use frozen MVTec AD weights. Spatial-FAD uses a fixed adapter from the other medical domain and swaps the reference at inference. Its cross-domain inference results and its target-domain four-shot training results belong to separate protocols. The earlier medical study reports image-level detection scores, pixel ranking metrics over the full image, and Dice and IoU for the lesion masks. Hard-mask thresholds are selected on the real-reference development maps and held fixed across the conditions within each seed. For LiTS, we also report metrics restricted to the liver region.

\subsection{VisA Normal-Training Budget}

ArcAD, FCDD, SegFormer-B0, and U-Net were also compared with 16 versus 64 normal training images per class on VisA. The real and procedurally generated anomalous examples and all 1,886 test images remain the same across budgets. The interaction contrast is the difference between the procedural-minus-real effect at 64 and at 16 normal images per class. Across 20 interactions, the smallest Holm-adjusted $p$-value was 0.414.

\section{Implementation and Reproduction}
\label{sec:supp-reproduction}

The supervised benchmark comprises 148 method--dataset settings and 2,664 fits, with six anomaly conditions and three seeds per setting. The anomalous-reference experiment includes 357 runs. Testing new pairings of normal and anomalous reference images adds 102 evaluations across methods and datasets. The three normal-only training controls contribute 90 runs. The seven industrial datasets share the nine few-shot methods and five multi-sample methods. EGE-UNet and SimpleUNet are additional medical multi-sample methods, and Spatial-FAD adds few-shot results for LiTS and PolypGen. Across the current and earlier protocols, the benchmark covers 21 distinct methods.

The common few-shot loaders use $224\times224$ RGB tensors. DevNet and DRA also use a $112\times112$ input scale. The standard few-shot configurations use ImageNet ResNet-18 features or, for FCDD, early VGG11-BN features. AHL and FCDD use 64 updates, BGAD and DPDL use 96, and DevNet, DRA, and ArcAD use 120. The common multi-sample segmenters start from random initialization on $128\times128$ inputs. They use class-balanced batches of 12 images, AdamW, positive-weighted binary cross-entropy, and a Dice loss on positive masks. The usual minimum is 160 updates, with 320 for Severstal and an increase where needed to cover the full development set. 

We train EGE-UNet and SimpleUNet on all selected medical training images for 20 epochs with AdamW and a cosine schedule. EGE-UNet uses binary cross-entropy and Dice with deep supervision. SimpleUNet uses cross-entropy and Dice. Spatial-FAD fits a new medical adapter from four normal and four abnormal images for 25 epochs using fixed CLIP ViT-L/14 and DINOv3 ViT-B/16 features. The three medical configurations share the common test manifests and metric implementation.

The double dagger highlights four controlled adaptations. Other fitted rows also use the benchmark budget and input pipeline. BGAD uses compact position-conditioned flows, and DRA draws examples for its auxiliary head from the current condition. AHL restricts heterogeneous task augmentation to the current condition and uses a compact risk-weight module \citep{ahl}. DPDL uses diagonal Gaussian prototypes and a conditional diffusion-bridge mean \citep{dpdl}. DeSTSeg uses normal teacher--student residuals and an anomaly-supervised localization head, while RealNet uses normal-feature reconstruction, feature selection within each condition, and a supervised residual head \citep{destseg,realnet}. We date DevNet to KDD~2019 and use its 2021 image extension \citep{devnet,devnet_image}. ArcAD uses features from labeled training anomalies in place of its original auxiliary feature synthesis \citep{arcad}.

For the five common multi-sample models, U-Net uses reduced channel widths, DeepLabv3+ uses a MobileNetV2 backbone, and SegFormer-B0 uses a MiT-B0 encoder and a single-channel output. The common objective and update budget enable paired comparisons within each fitted model. For frozen inference, IDEAL uses the released source weights, whereas NAGL uses weights fitted on the source dataset for this benchmark. Each checkpoint is held fixed across the reference conditions for a given target.

\paragraph{Data provenance and access.}
The industrial defect masks and medical lesion annotations come from the datasets listed in Section~\ref{sec:paired-comparison}. Each split retains the public image identifiers. For each training pair, we record the reserved normal image and the areas of the real and synthetic masks. The accompanying repository provides the split definitions, scores, and paired tests. The original images and author-released checkpoints are available from their respective providers.

\section{Supplementary Figure Guide}
\label{sec:supp-figures}

The line plots and heatmaps show mean scores over three seeds for the six anomaly conditions on each dataset. Color and score units remain fixed within each metric. Missing protocol entries are marked in the grids. The radar plots retain methods with both metrics across all six conditions, order them by publication year, and reuse condition colors. Image AUROC uses a common radial scale, and Pixel AP has dataset-specific radial maxima. The historical normal-branch plot covers the five original ASBench industrial targets. The industrial frozen comparison shows the matched IDEAL and NAGL inputs and their absolute scores on the indicated targets. The IDEAL figure also includes the verified medical reference targets in the earlier evaluation.

Each of the ten localization figures shows the methods evaluated on one real anomalous test image and its binary mask. We sort the saved anomalous images by mask area, breaking ties by the lexicographic order of image identifiers, and select the middle image (the higher of the two middle ranks for an even number of images). Rows are displayed in publication order down the left block and then down the right block, with names breaking publication-year ties. At seed 17, each row begins with the image and its mask, followed by the six prediction overlays. The score display clips to the shared first and 99th percentiles pooled across the six conditions, all three seeds, and all saved test images for that method and dataset. Blue to warm colors indicate increasing response. LiTS and PolypGen additionally show the same image under the earlier medical reference protocol using its historical conditions and archived scaling.

The two localization figures in the main paper use the same selection rule and show all six conditions. For each case we report pixel AP and top-$K$ overlap, computed from the raw score map before display normalization.

\begin{figure}[p]
  \centering
  \includegraphics[width=.96\linewidth,height=.42\textheight,keepaspectratio]{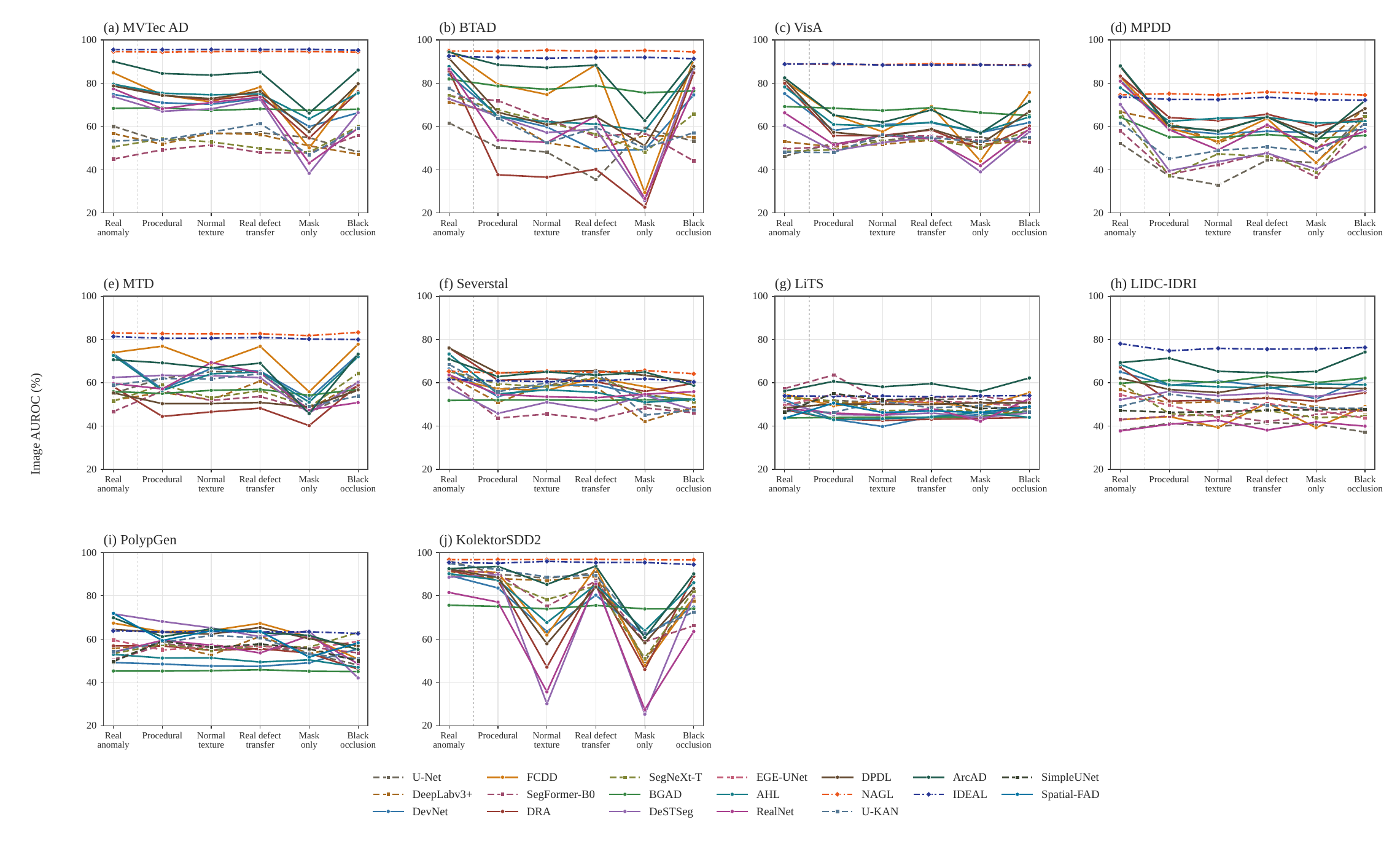}
  \caption{Image AUROC for real anomalies and the five pseudo-anomaly conditions. Each panel is a dataset, and each line is a detection method. A method appears where all six scores are available.}
  \label{fig:supp-lines-roc}
\end{figure}%
\begin{figure}[p]
  \centering
  \includegraphics[width=.96\linewidth,height=.42\textheight,keepaspectratio]{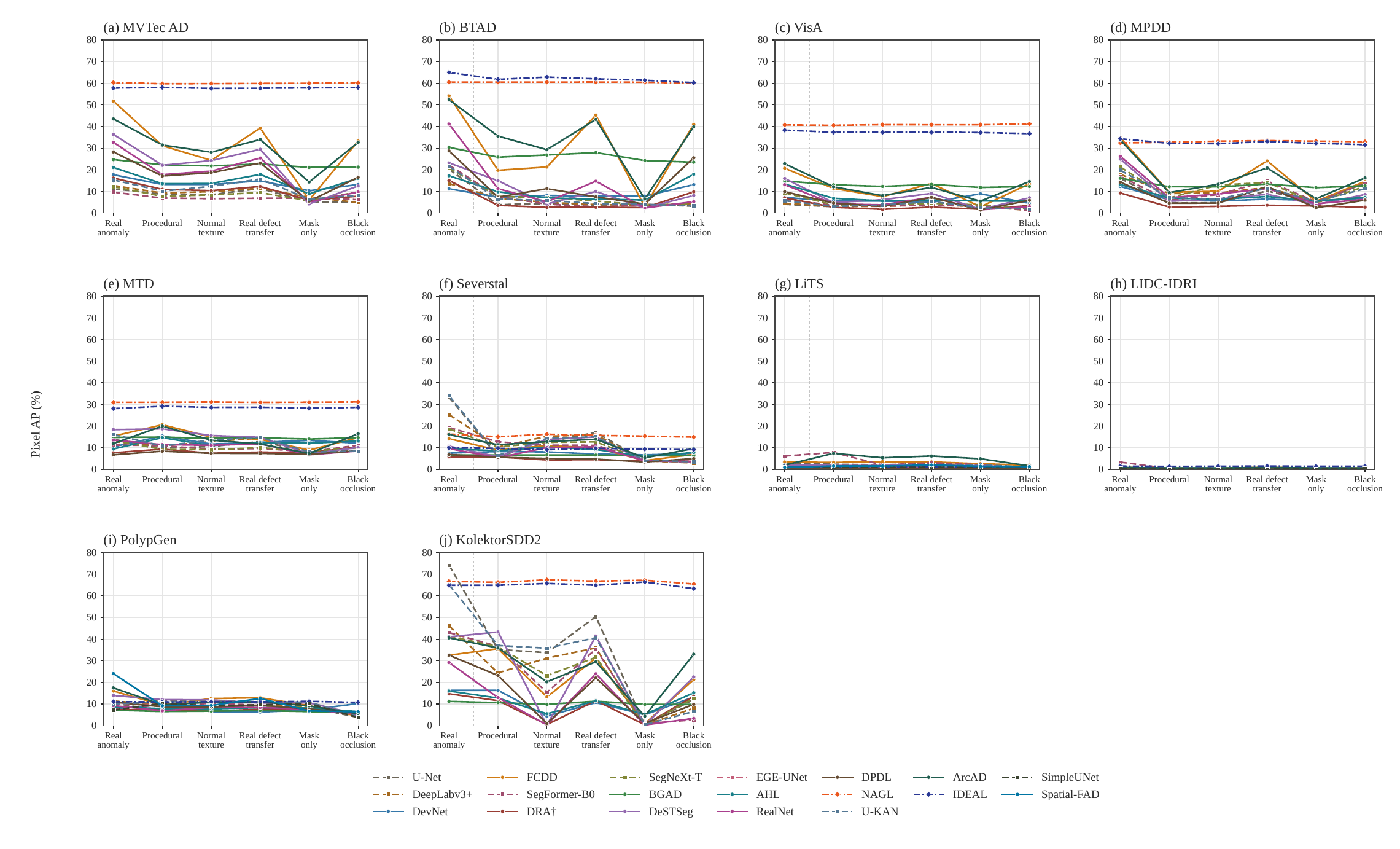}
  \caption{Pixel AP across the six anomaly conditions. DRA uses Grad-CAM to generate its localization maps. The panels span the ten datasets.}
  \label{fig:supp-lines-ap}
\end{figure}%
\begin{figure}[p]
  \centering
  \includegraphics[width=.96\linewidth,height=.75\textheight,keepaspectratio]{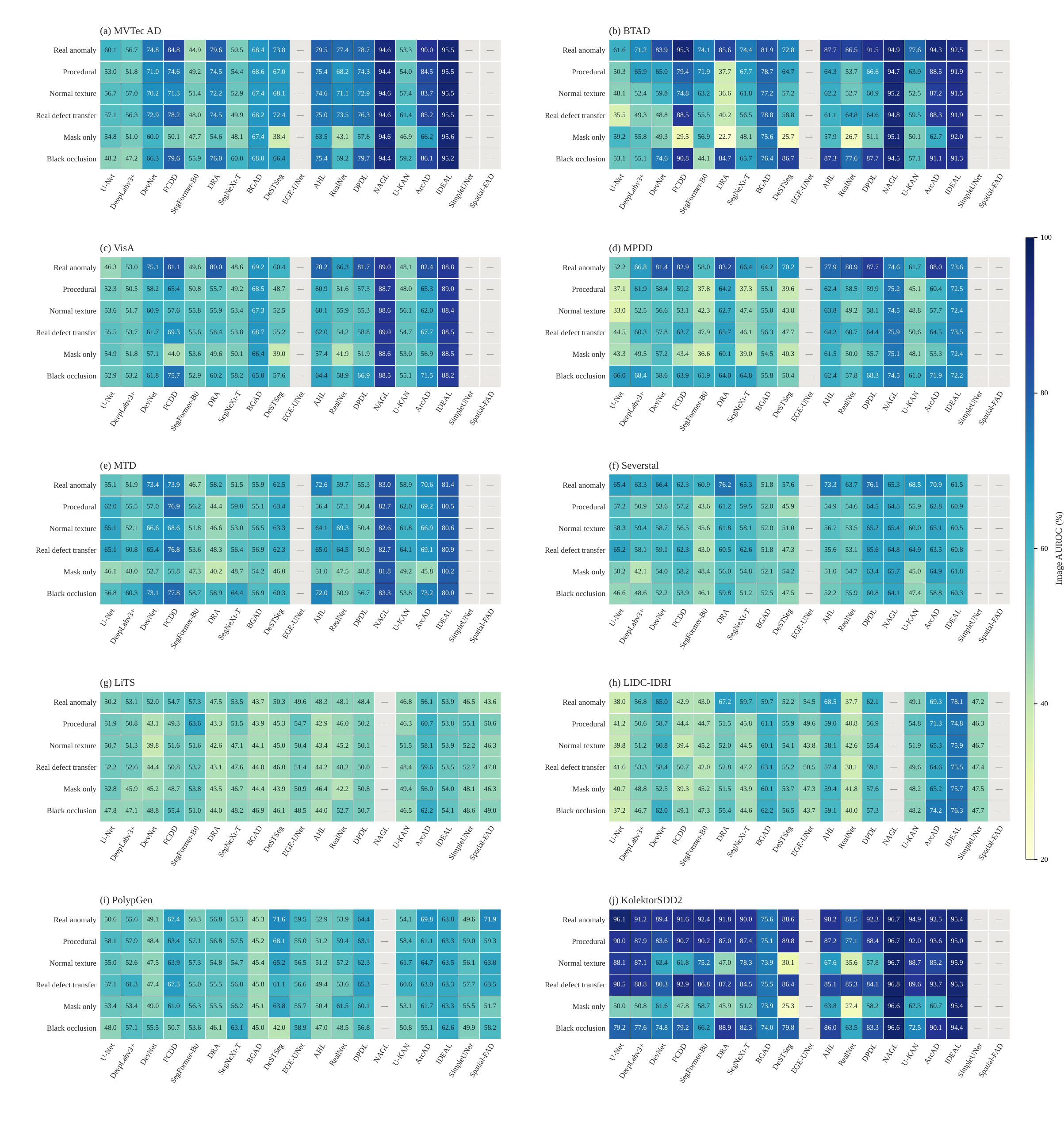}
  \caption{Image AUROC by detector and anomaly condition. Within each panel, the detectors are ordered by publication year.}
  \label{fig:supp-score-roc}
\end{figure}%
\begin{figure}[p]
  \centering
  \includegraphics[width=.96\linewidth,height=.75\textheight,keepaspectratio]{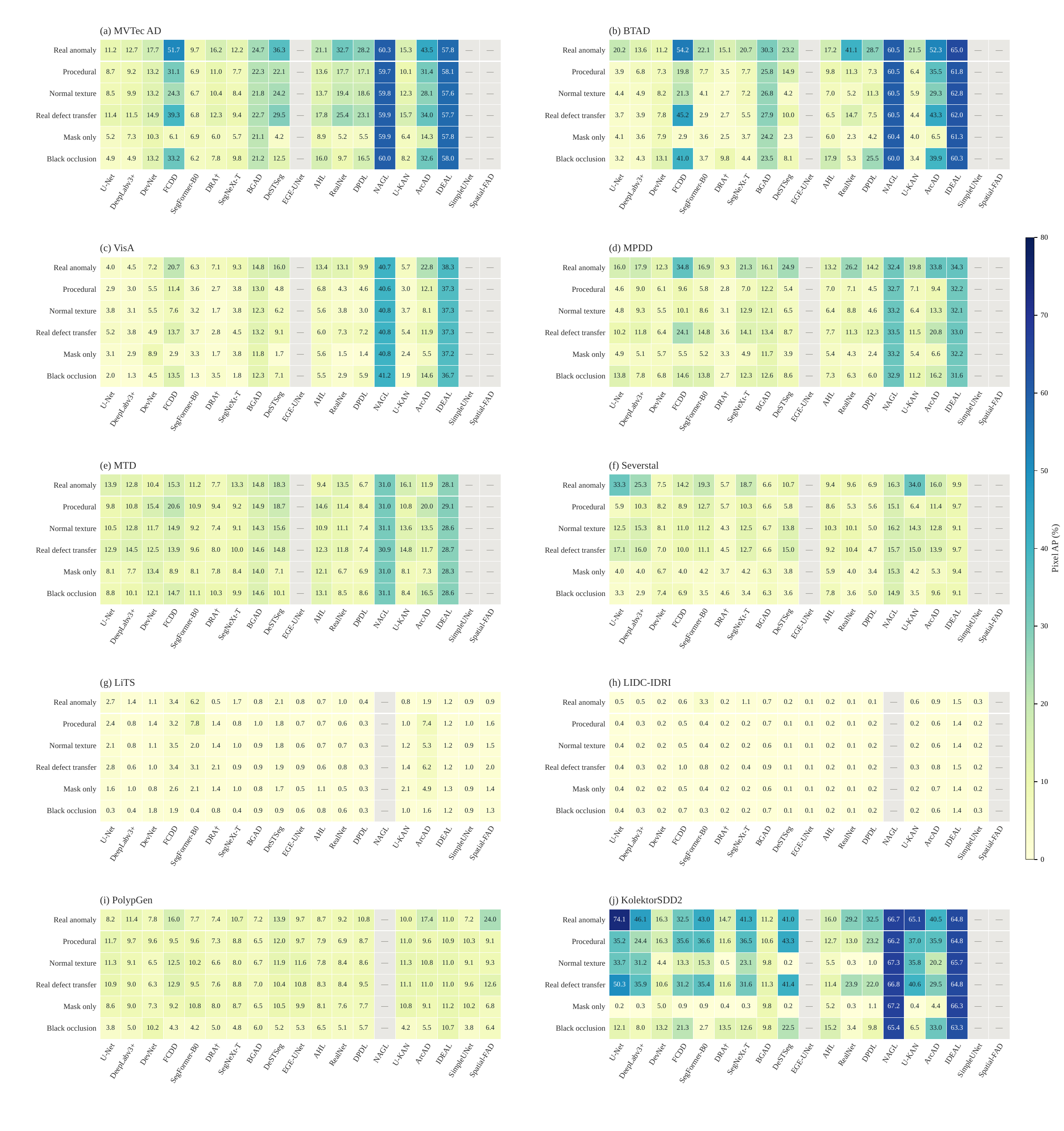}
  \caption{Pixel AP by detector and anomaly condition. Gray cells indicate unavailable results.}
  \label{fig:supp-score-ap}
\end{figure}%
\begin{figure}[p]
  \centering
  \includegraphics[width=.96\linewidth,height=.82\textheight,keepaspectratio]{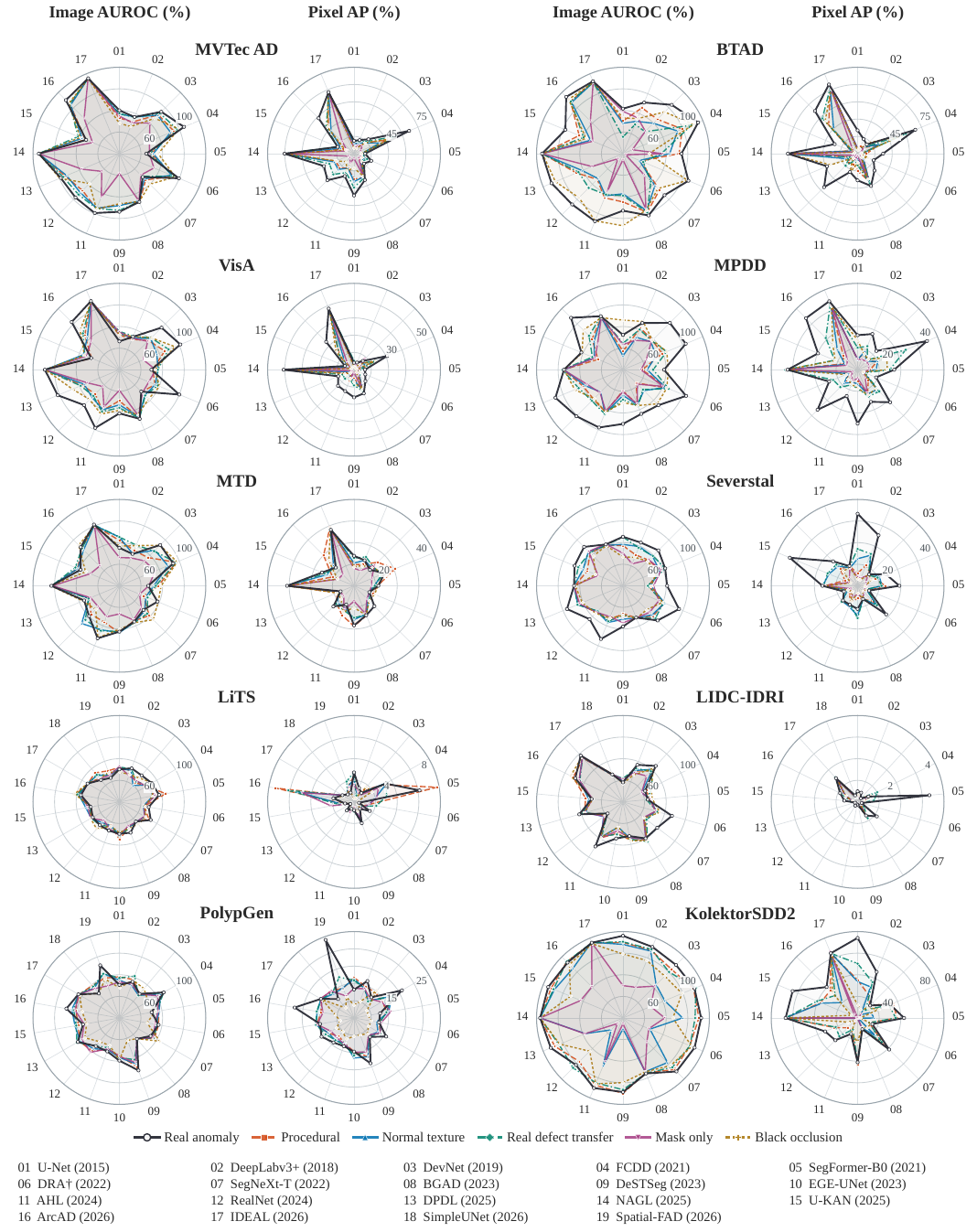}
  \caption{Image AUROC (left) and pixel AP (right) for each dataset. Each colored trace follows one anomaly condition across the numbered detectors. Both panels in a pair use the same detectors, each with complete scores under all six conditions. AUROC spans 20--100\% throughout. Pixel AP starts at zero and the outer ring is labeled separately for each dataset. DRA ($\dagger$) uses Grad-CAM for pixel AP.}
  \label{fig:supp-radars}
\end{figure}%
\begin{figure}[p]
  \centering
  \includegraphics[width=.96\linewidth,height=.41\textheight,keepaspectratio]{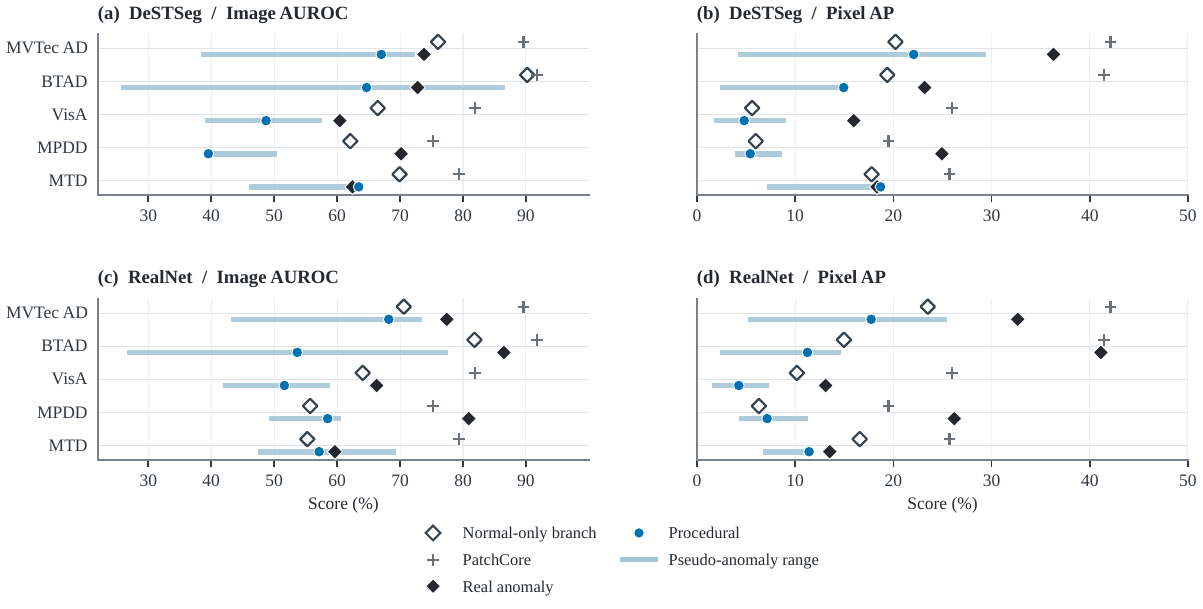}
  \caption{Normal-only controls and anomaly-supervised counterparts on the original five industrial targets. PatchCore serves as an independent baseline.}
  \label{fig:supp-normal}
\end{figure}%
\begin{figure}[p]
  \centering
  \includegraphics[width=.96\linewidth,height=.57\textheight,keepaspectratio]{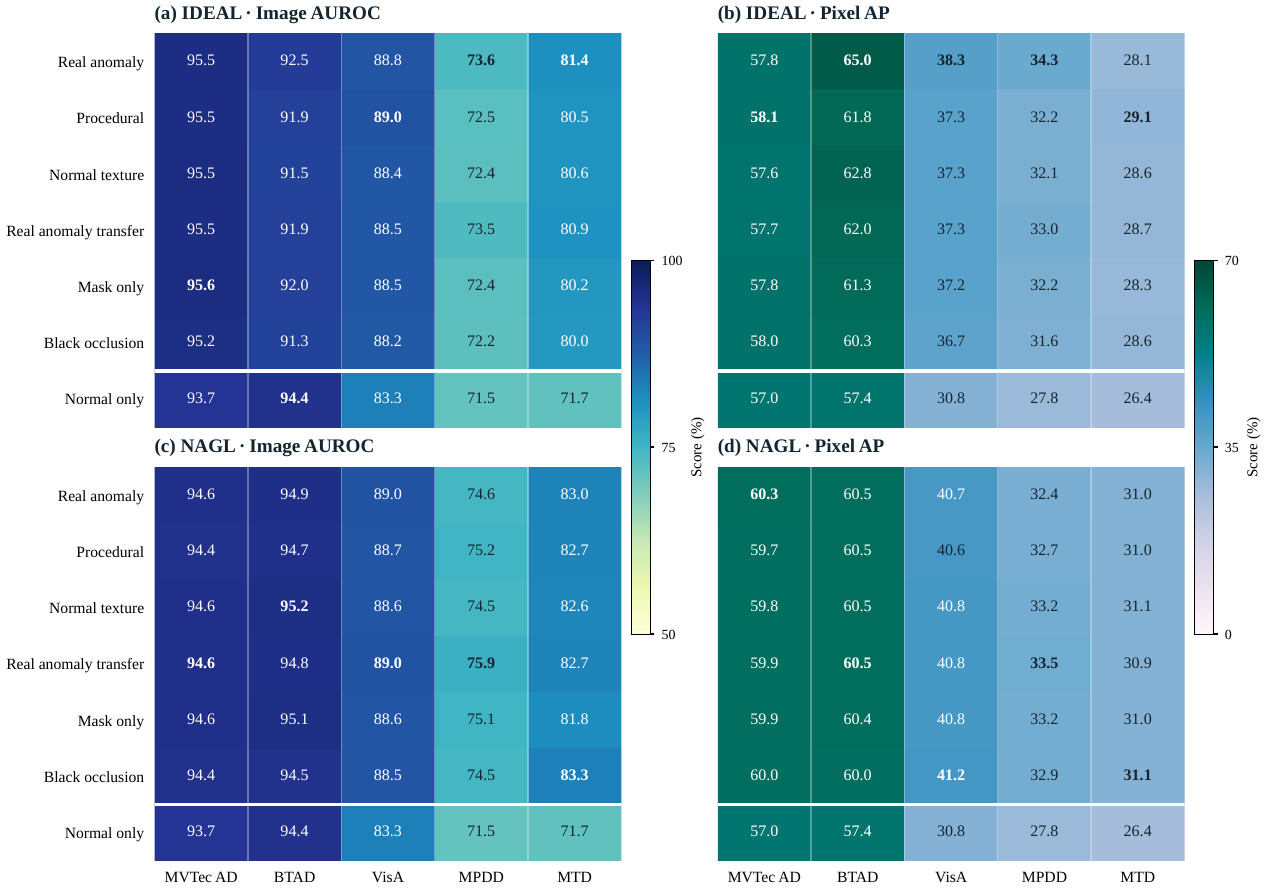}
  \caption{Matched frozen and supervised comparisons on the seven industrial targets. Each comparison uses the reference images or training examples specified by its protocol.}
  \label{fig:supp-frozen-ind}
\end{figure}%
\begin{figure}[p]
  \centering
  \includegraphics[width=.96\linewidth,height=.35\textheight,keepaspectratio]{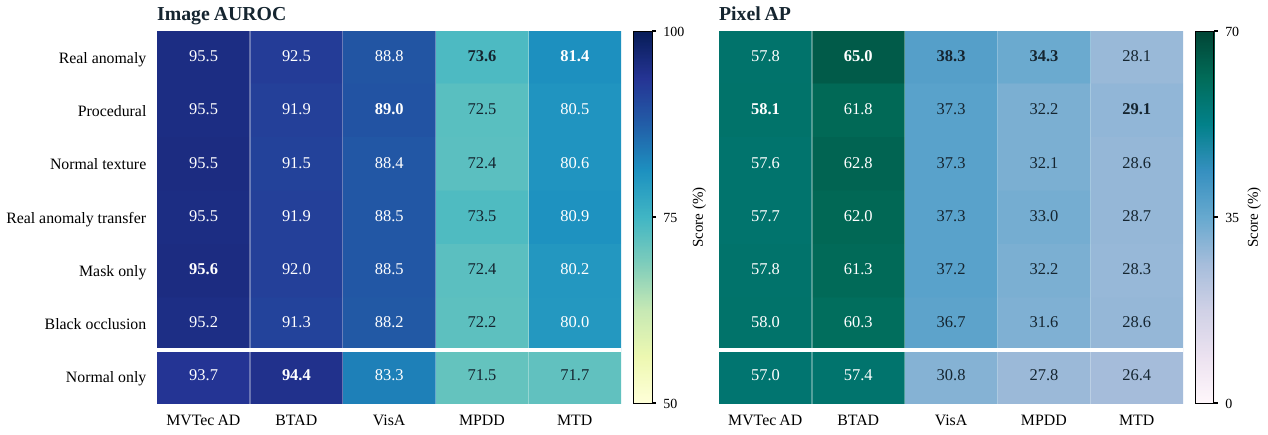}
  \caption{IDEAL reference replacement on the original industrial and medical targets. The matched inference study fixes the source checkpoint and normal reference within each target and seed.}
  \label{fig:supp-ideal}
\end{figure}%

\clearpage

\begin{figure}[p]
  \centering
  \includegraphics[width=.96\linewidth,height=.47\textheight,keepaspectratio]{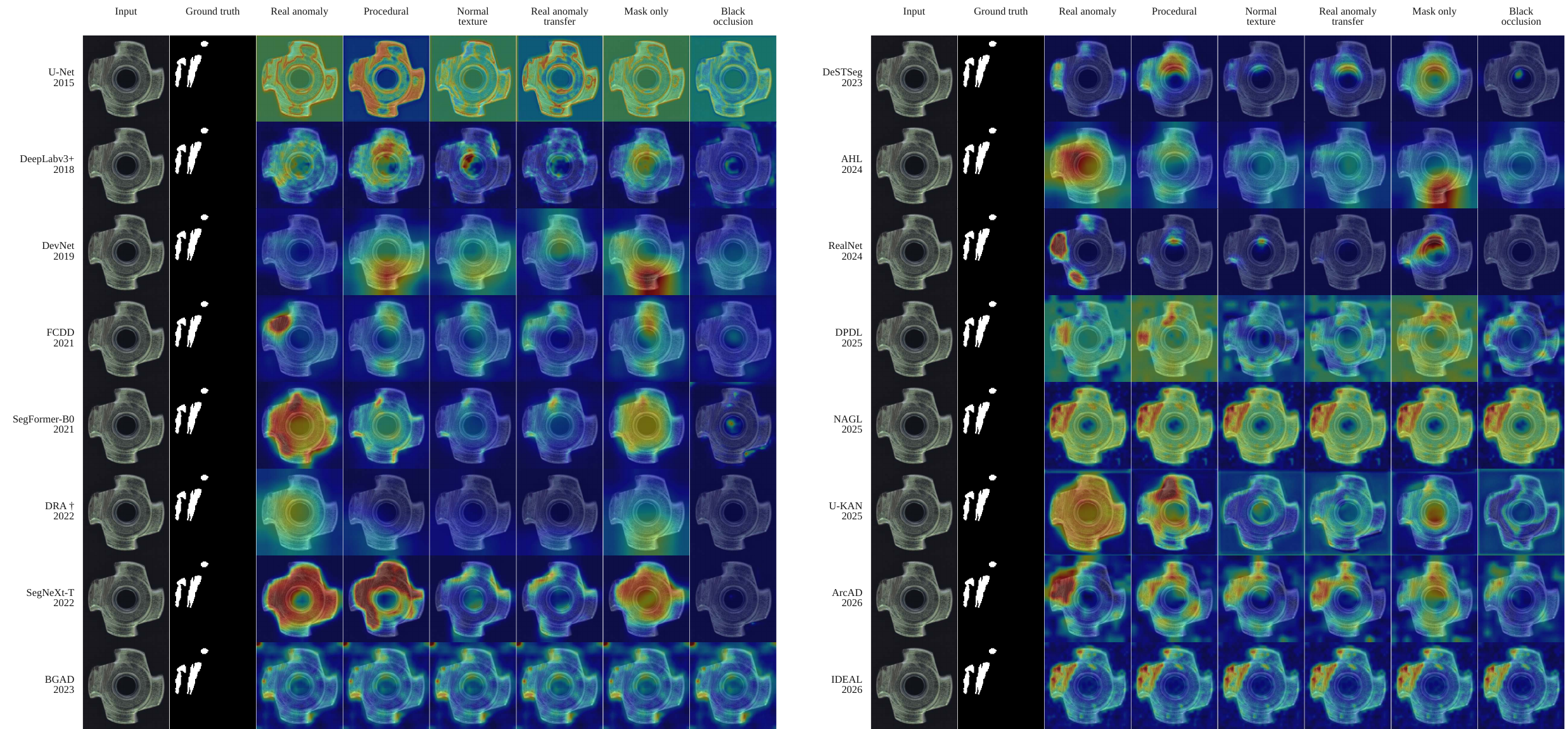}
  \caption{MVTec AD. The columns show the real test image, its ground-truth mask, and the six anomaly conditions. Rows give the method and publication year.}
  \label{fig:gallery-mvtec}
\end{figure}%
\begin{figure}[p]
  \centering
  \includegraphics[width=.96\linewidth,height=.47\textheight,keepaspectratio]{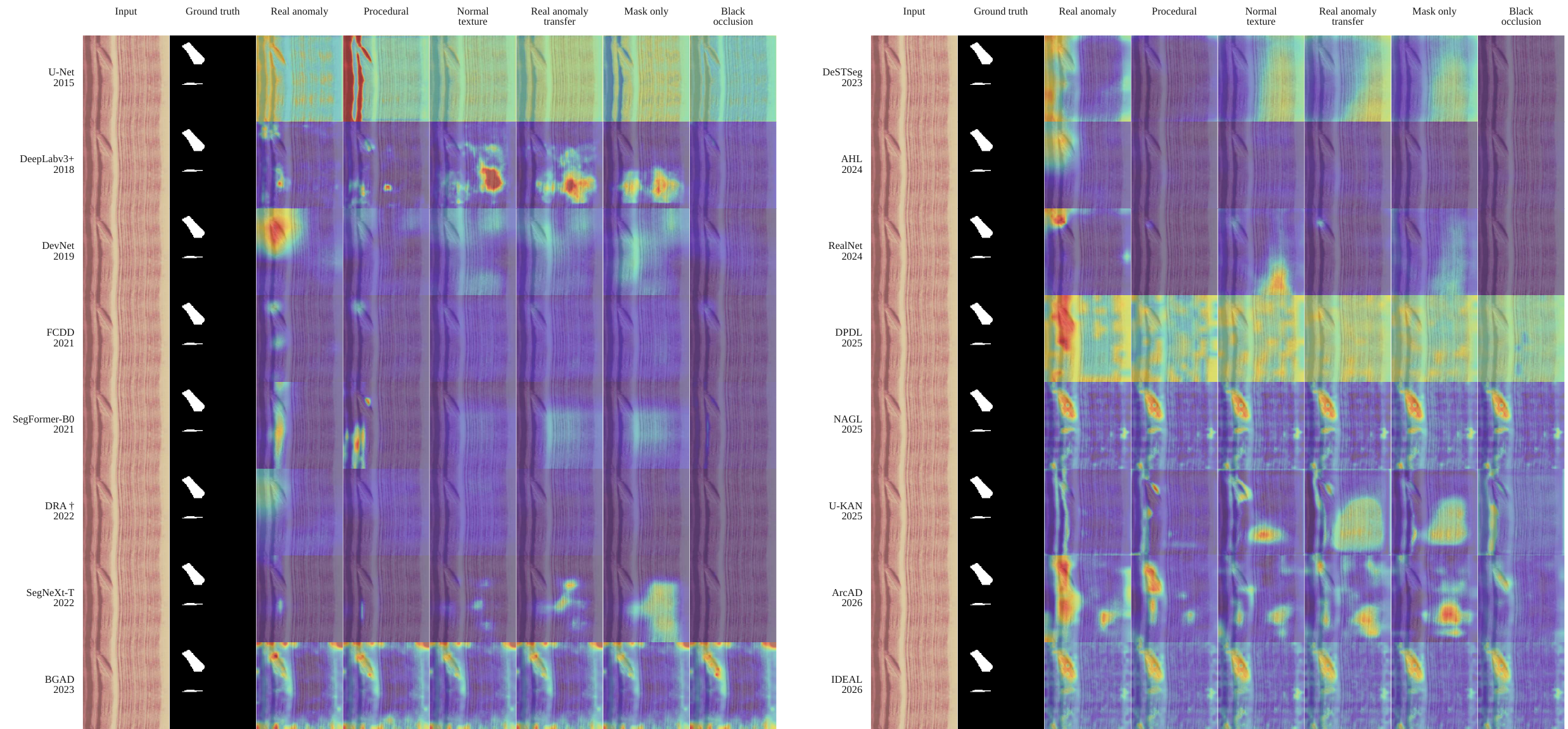}
  \caption{BTAD. The columns show the real test image, its ground-truth mask, and the six anomaly conditions. Rows give the method and publication year.}
  \label{fig:gallery-btad}
\end{figure}%
\clearpage
\begin{figure}[p]
  \centering
  \includegraphics[width=.96\linewidth,height=.47\textheight,keepaspectratio]{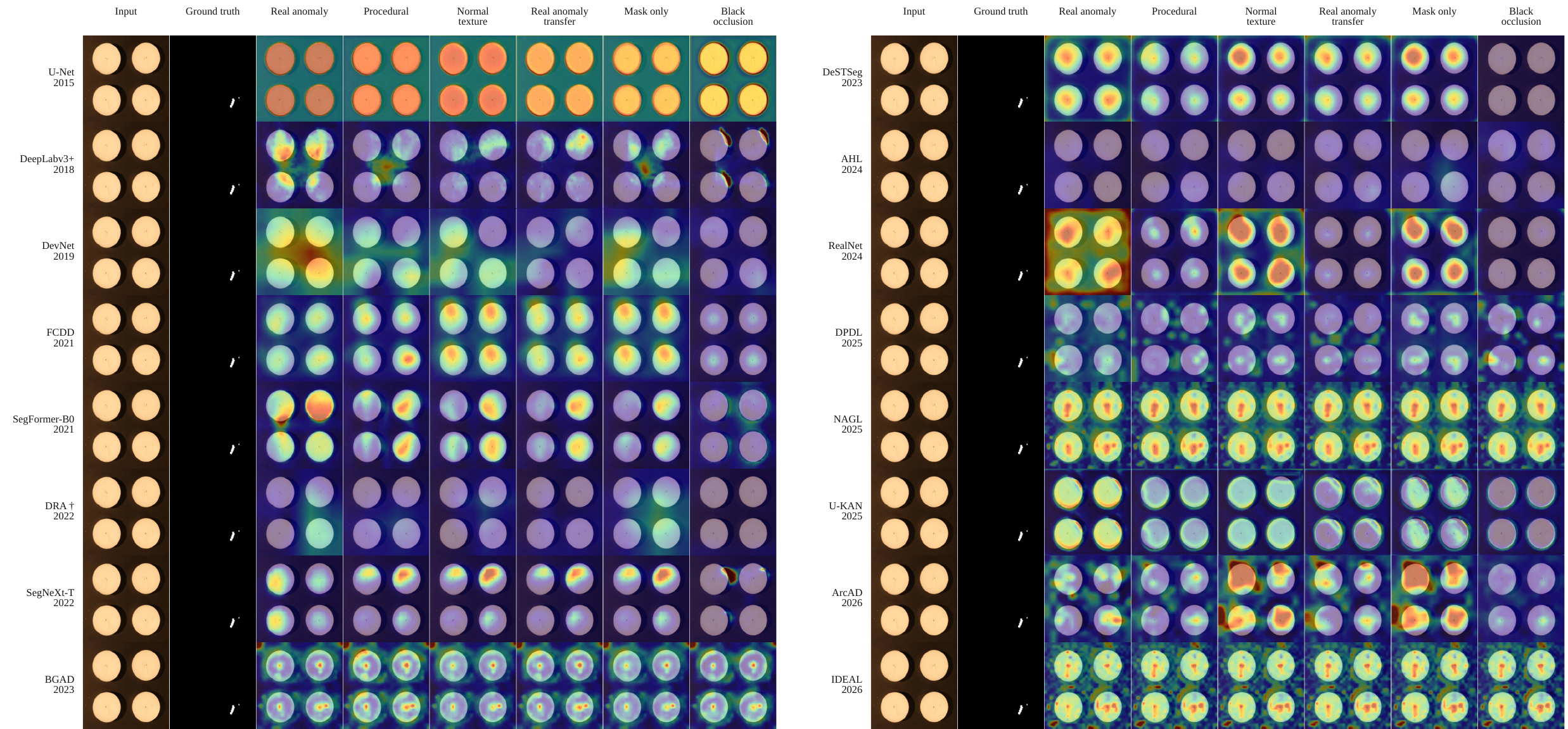}
  \caption{VisA. The columns show the real test image, its ground-truth mask, and the six anomaly conditions. Rows give the method and publication year.}
  \label{fig:gallery-visa}
\end{figure}%
\begin{figure}[p]
  \centering
  \includegraphics[width=.96\linewidth,height=.47\textheight,keepaspectratio]{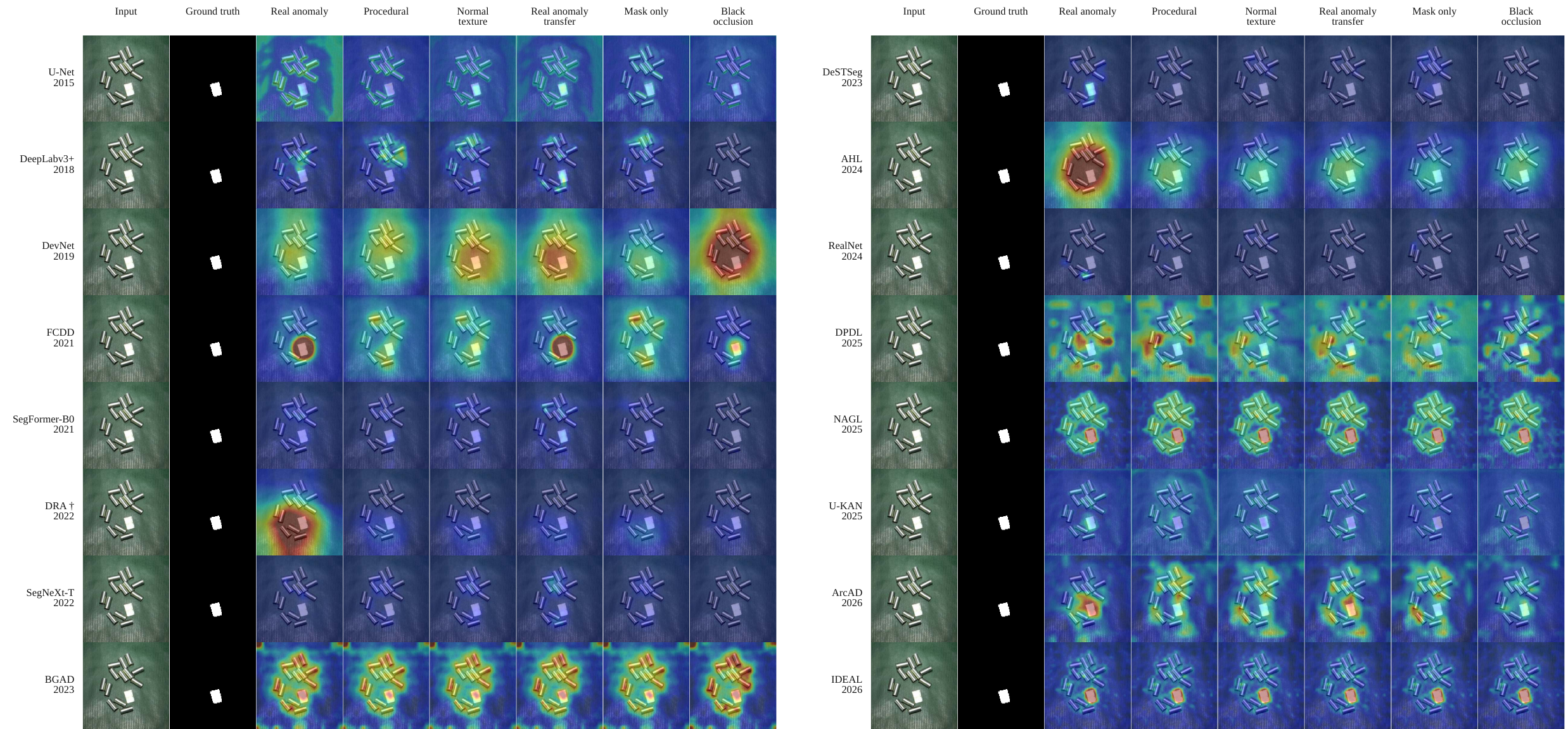}
  \caption{MPDD. The columns show the real test image, its ground-truth mask, and the six anomaly conditions. Rows give the method and publication year.}
  \label{fig:gallery-mpdd}
\end{figure}%
\clearpage
\begin{figure}[p]
  \centering
  \includegraphics[width=.96\linewidth,height=.47\textheight,keepaspectratio]{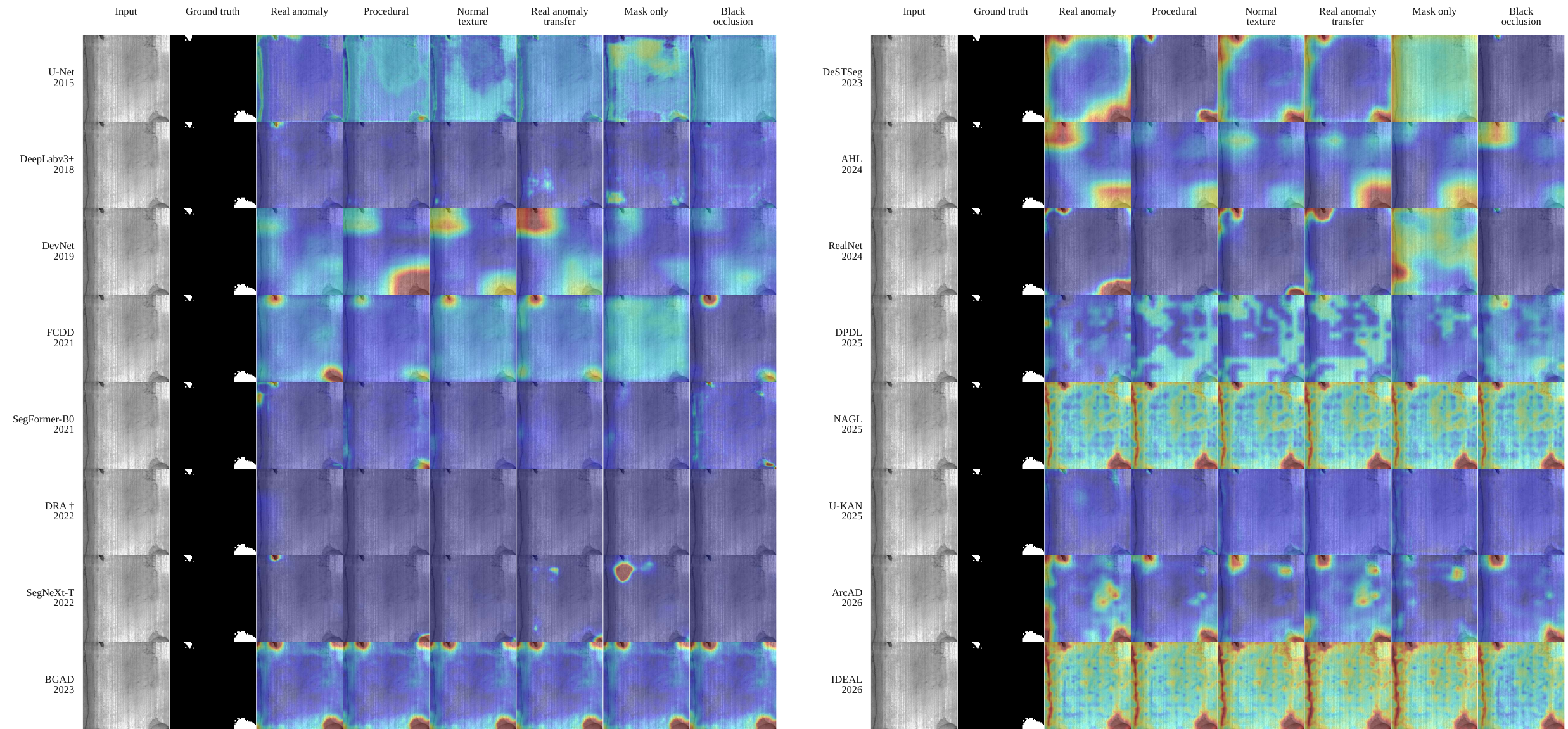}
  \caption{MTD. The columns show the real test image, its ground-truth mask, and the six anomaly conditions. Rows give the method and publication year.}
  \label{fig:gallery-mtd}
\end{figure}%
\begin{figure}[p]
  \centering
  \includegraphics[width=.96\linewidth,height=.47\textheight,keepaspectratio]{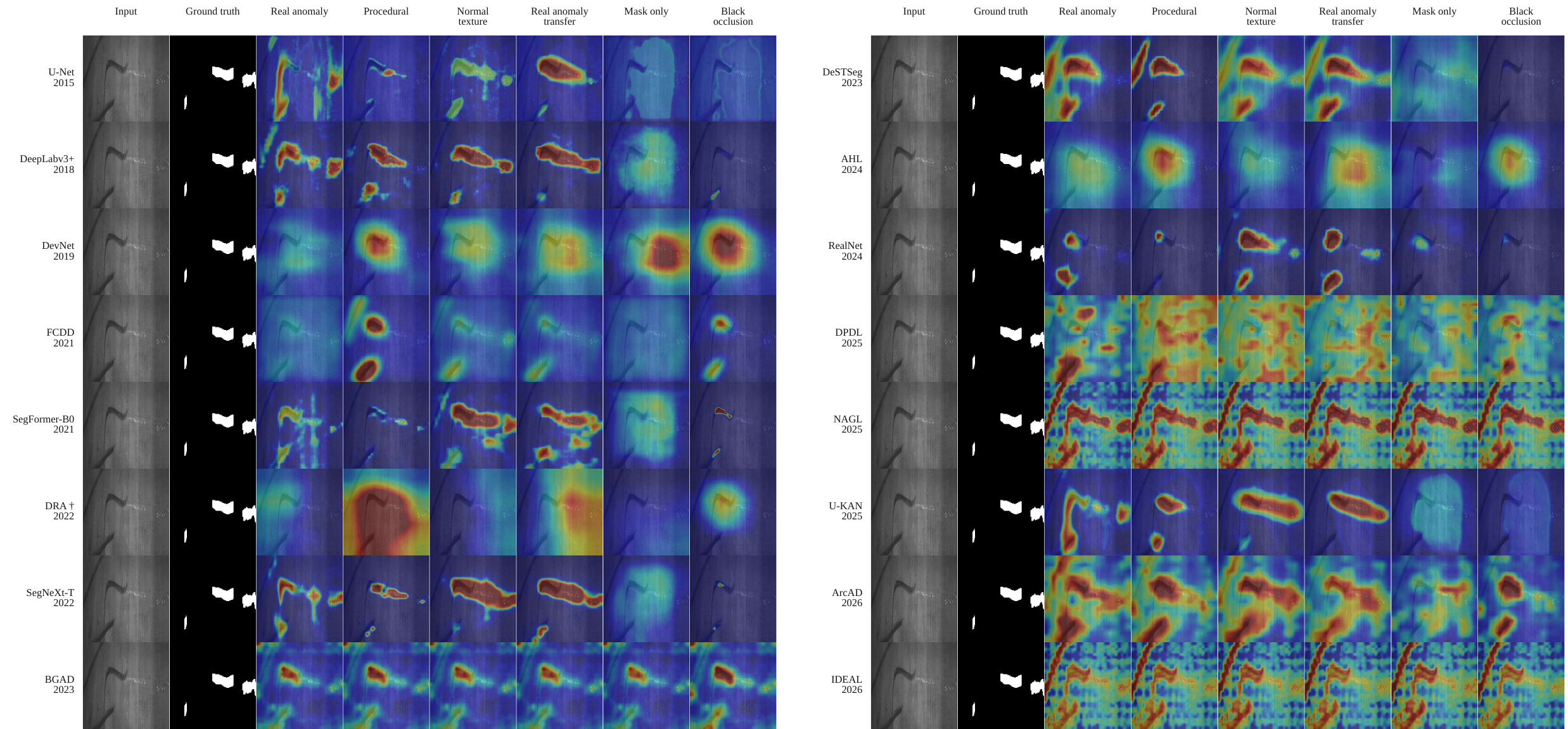}
  \caption{Severstal Steel Defect. The columns show the real test image, its ground-truth mask, and the six anomaly conditions. Rows give the method and publication year.}
  \label{fig:gallery-severstal}
\end{figure}%
\clearpage
\begin{figure}[p]
  \centering
  \includegraphics[width=.96\linewidth,height=.47\textheight,keepaspectratio]{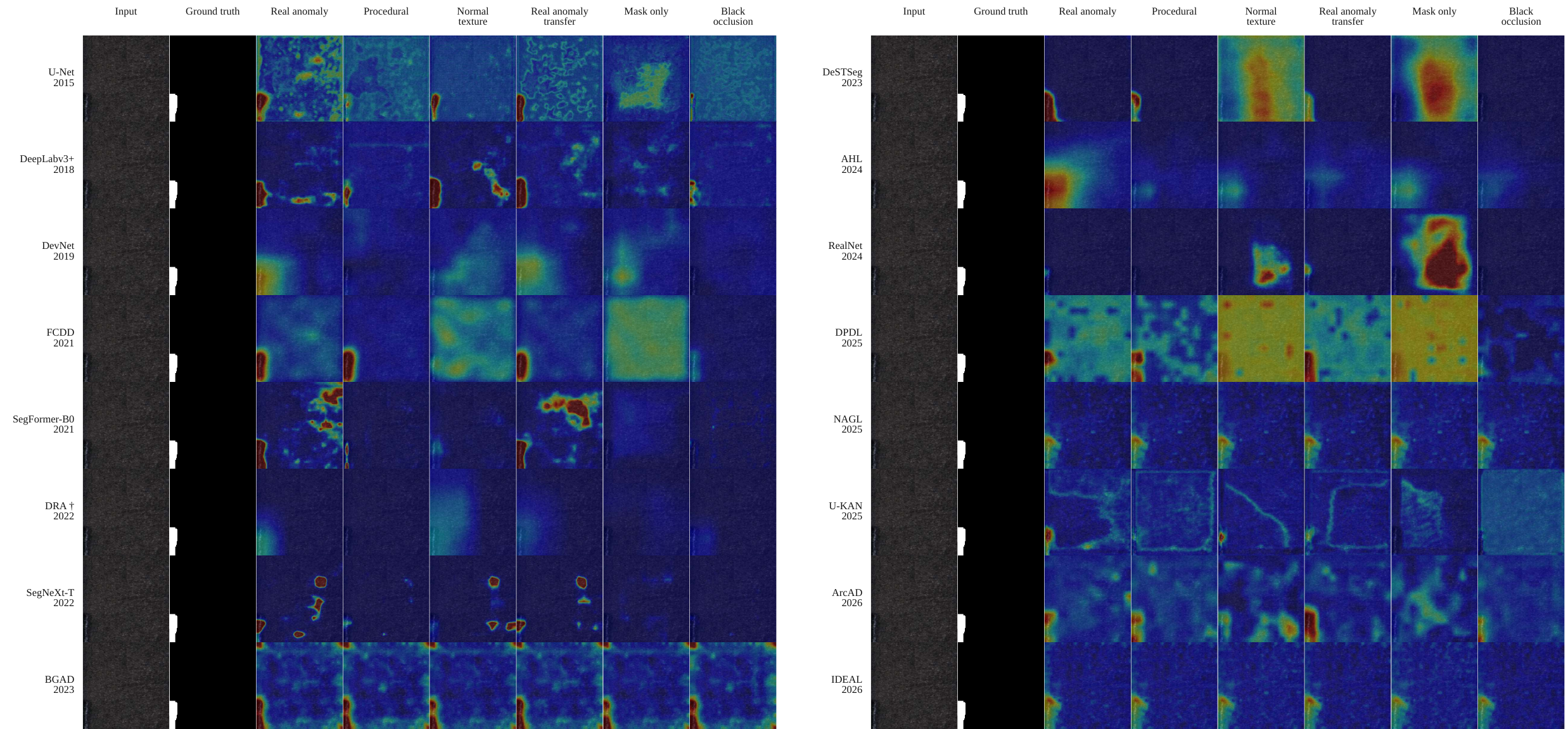}
  \caption{KolektorSDD2. The columns show the real test image, its ground-truth mask, and the six anomaly conditions. Rows give the method and publication year.}
  \label{fig:gallery-ksdd2}
\end{figure}%
\begin{figure}[p]
  \centering
  \includegraphics[width=.96\linewidth,height=.47\textheight,keepaspectratio]{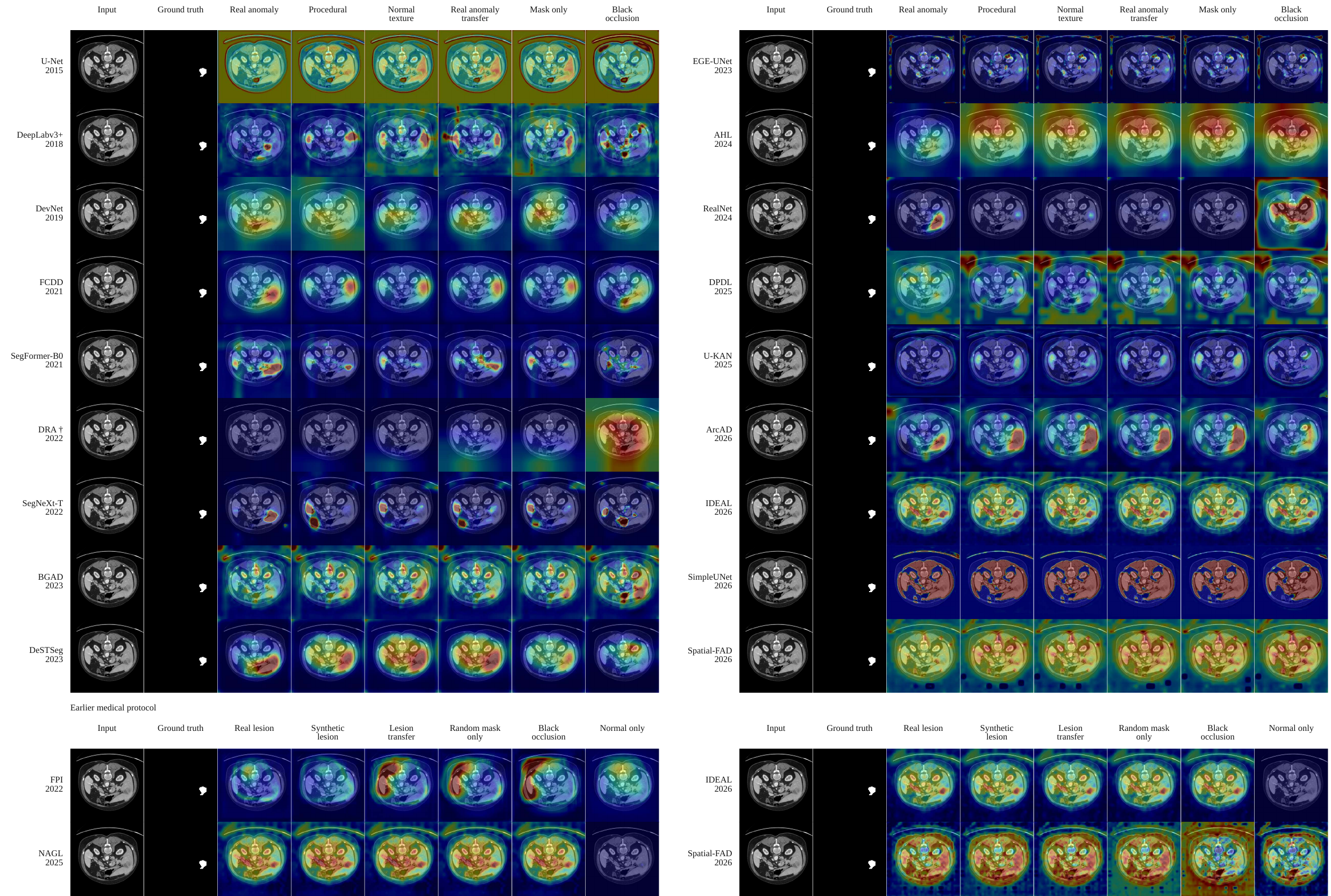}
  \caption{LiTS liver CT. The columns show the real test image, its ground-truth mask, and the six anomaly conditions. Rows give the method and publication year. The lower block records the earlier medical reference protocol.}
  \label{fig:gallery-ct}
\end{figure}%
\clearpage
\begin{figure}[p]
  \centering
  \includegraphics[width=.96\linewidth,height=.47\textheight,keepaspectratio]{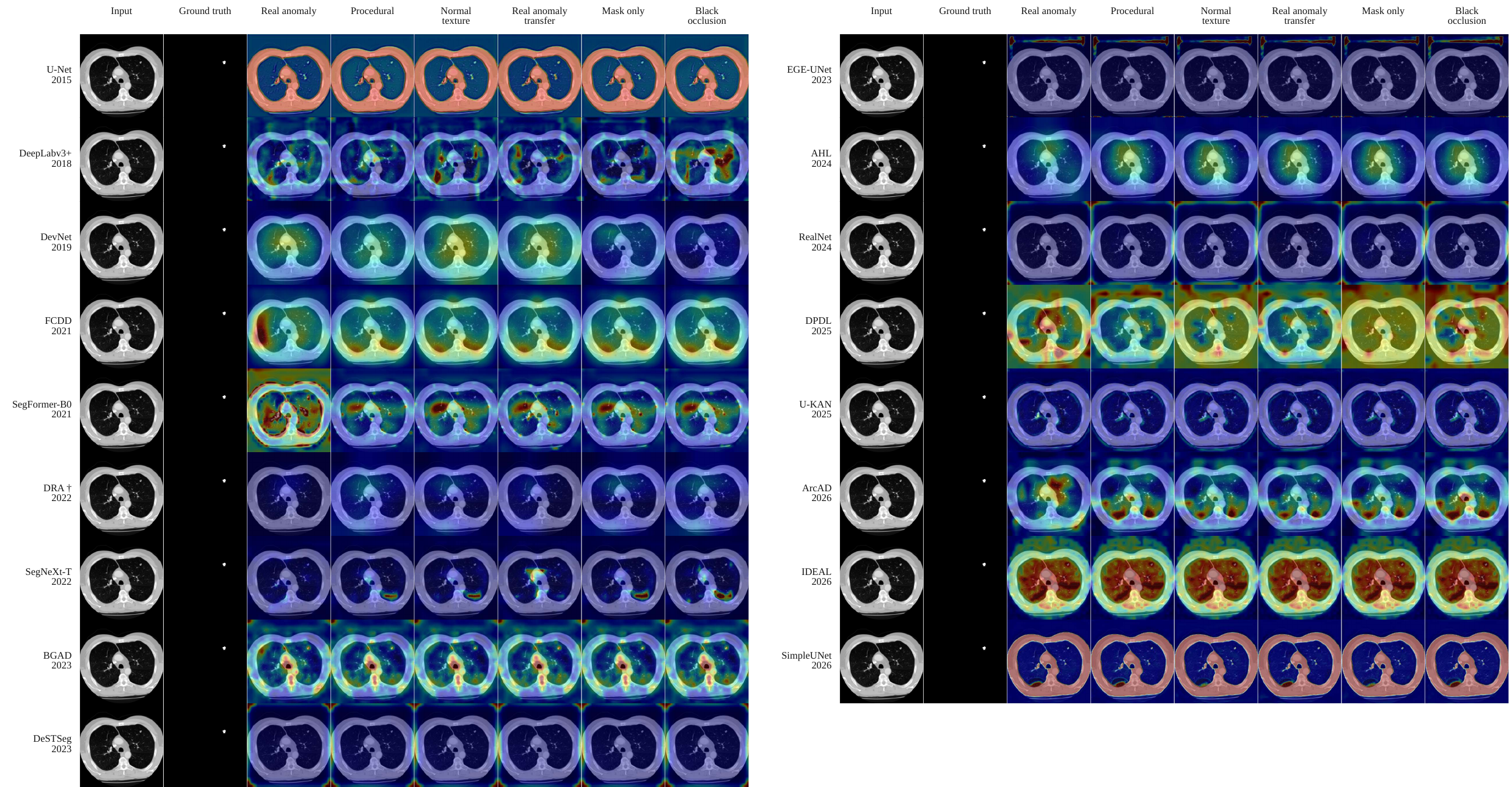}
  \caption{LIDC-IDRI lung CT. The columns show the real test image, its ground-truth mask, and the six anomaly conditions. Rows give the method and publication year.}
  \label{fig:gallery-lidc}
\end{figure}%
\begin{figure}[p]
  \centering
  \includegraphics[width=.96\linewidth,height=.47\textheight,keepaspectratio]{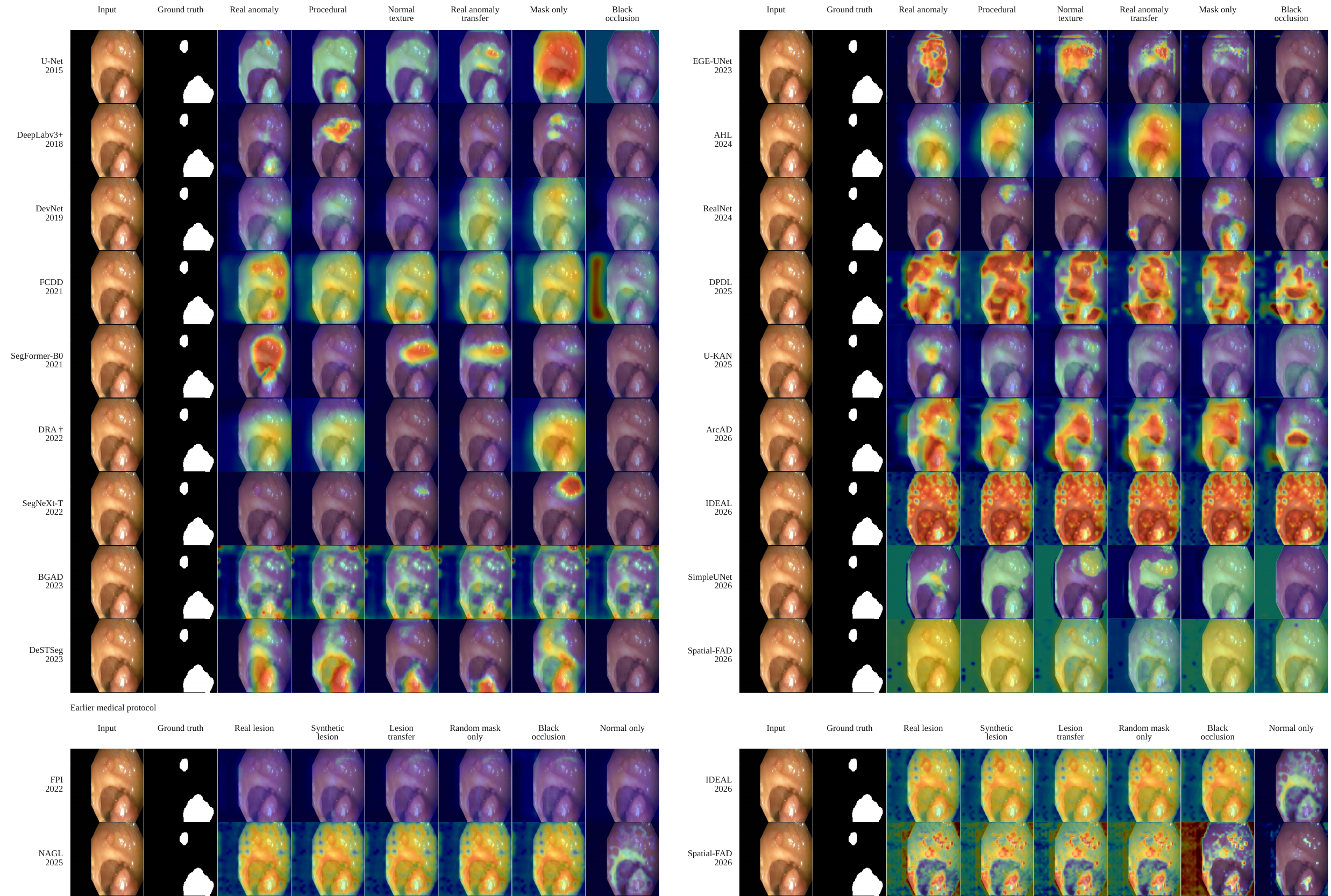}
  \caption{PolypGen endoscopy. The columns show the real test image, its ground-truth mask, and the six anomaly conditions. Rows give the method and publication year. The lower block records the earlier medical reference protocol.}
  \label{fig:gallery-endoscopy}
\end{figure}%
\end{document}